\RequirePackage{xfp}
\documentclass[10pt,twocolumn,letterpaper]{article}

\usepackage[pagenumbers]{paperstyle}

\ifdefined\pdfsuppressptexinfo\pdfsuppressptexinfo=-1\fi
\ifdefined\pdfinfoomitdate\pdfinfoomitdate=1\fi
\ifdefined\pdftrailerid\pdftrailerid{}\fi
\usepackage{graphicx}
\usepackage{amsmath}
\usepackage{amssymb}
\usepackage{booktabs}
\usepackage{multirow}
\usepackage{pifont}
\usepackage{microtype}
\newif\ifegotrain \egotraintrue
\newcommand{\smbar}{\rule{0.12em}{0.58em}}
\DeclareRobustCommand{\smPause}{\hspace{0.05em}\smbar\hspace{0.1em}\smbar\hspace{0.05em}}
\definecolor{smIdC}{HTML}{000000}  %
\definecolor{smFzC}{HTML}{0072B2}  %
\definecolor{smRvC}{HTML}{D55E00}  %
\definecolor{smPpC}{HTML}{CC79A7}  %
\definecolor{smFrC}{HTML}{56B4E9}  %
\definecolor{smRfC}{HTML}{009E73}  %
\definecolor{smSlC}{HTML}{E69F00}  %
\definecolor{smSpC}{HTML}{B8A000}  %
\DeclareRobustCommand{\smId}{\textcolor{smIdC}{\ensuremath{\blacktriangleright}}}                              %
\DeclareRobustCommand{\smFz}{\textcolor{smFzC}{\smPause}}                                                      %
\DeclareRobustCommand{\smRv}{\textcolor{smRvC}{\ensuremath{\blacktriangleleft}}}                               %
\DeclareRobustCommand{\smPp}{\textcolor{smPpC}{\ensuremath{\blacktriangleright\mkern-4mu\blacktriangleleft}}}  %
\DeclareRobustCommand{\smFr}{\textcolor{smFrC}{\smPause\hspace{0.02em}\ensuremath{\blacktriangleright}}}       %
\DeclareRobustCommand{\smRf}{\textcolor{smRfC}{\ensuremath{\blacktriangleright}\smPause}}       %
\DeclareRobustCommand{\smSl}{\textcolor{smSlC}{\ensuremath{\vartriangleright}}}                                %
\DeclareRobustCommand{\smSp}{\textcolor{smSpC}{\ensuremath{\blacktriangleright\mkern-4mu\blacktriangleright}}} %
\newcommand{\smsep}{\hspace{0.26em}}
\newcommand{\smSix}{\smId\smsep\smFz\smsep\smRv\smsep\smPp\smsep\smFr\smsep\smRf}
\newcommand{\smAll}{\smSix\smsep\smSl\smsep\smSp}
\providecommand{\egorow}{}\renewcommand{\egorow}{}
\ifegotrain\renewcommand{\egorow}{Ego-Exo4D~\cite{grauman2024egoexo4d} & \cmark & \cmark & \smAll & \R{r0001} & \R{r0002} \\}\fi
\newcommand{\cmark}{\ding{51}}
\newcommand{\xmark}{\ding{55}}
\newcommand{\camtime}{Cam$\times$Time\xspace}
\newcommand{\Bsrc}{B^{\text{src}}}  %
\newcommand{\Btgt}{B^{\text{tgt}}}  %

\makeatletter
\newcommand{\setR}[3]{\expandafter\def\csname R@#1\endcsname{\R@fmt{#2}{#3}}}
\newcommand{\R@fmt}[2]{#2}
\newcommand{\R}[1]{\ifcsname R@#1\endcsname\csname R@#1\endcsname\else{\color{red}\textbf{??}\texttt{\detokenize{#1}}}\fi}
\makeatother
\usepackage{colortbl}
\definecolor{rkfirst}{rgb}{1,0.70,0.70}
\definecolor{rksecond}{rgb}{1,0.85,0.70}
\definecolor{rkthird}{rgb}{1,1,0.70}
\makeatletter
\let\R@plain\R
\newcommand{\setRk}[3]{\expandafter\def\csname rk@#1@#2\endcsname{#3}}
\newcommand{\R@ranked}[1]{\ifcsname rk@\rk@ctx @#1\endcsname\edef\rk@c{rk\csname rk@\rk@ctx @#1\endcsname}\expandafter\cellcolor\expandafter{\rk@c}\ifdefstring{\rk@c}{rkfirst}{{\bfseries\boldmath\R@plain{#1}}}{\R@plain{#1}}\else\R@plain{#1}\fi}
\newcommand{\rankctx}[1]{\def\rk@ctx{#1}\let\R\R@ranked}
\newcommand{\R@boldbest}[1]{\ifcsname rk@\rk@ctx @#1\endcsname\edef\rk@c{rk\csname rk@\rk@ctx @#1\endcsname}\ifdefstring{\rk@c}{rkfirst}{{\bfseries\boldmath\R@plain{#1}}}{\R@plain{#1}}\else\R@plain{#1}\fi}
\newcommand{\boldctx}[1]{\def\rk@ctx{#1}\let\R\R@boldbest}

\makeatother
\makeatletter
\definecolor{hmblue}{rgb}{0.08,0.27,0.62}
\newcommand{\setHm}[3]{\expandafter\def\csname hm@#1@#2\endcsname{#3}}
\newcommand{\R@heat}[1]{\ifcsname hm@\rk@ctx @#1\endcsname\edef\hm@v{\csname hm@\rk@ctx @#1\endcsname}\edef\hm@c{hmblue!\fpeval{round(\hm@v*50/58)}}\expandafter\cellcolor\expandafter{\hm@c}\ifcsname rk@\rk@ctx @#1\endcsname{\bfseries\boldmath\R@plain{#1}}\else\R@plain{#1}\fi\else\R@plain{#1}\fi}
\newcommand{\heatctx}[1]{\def\rk@ctx{#1}\let\R\R@heat}
\def\hm@edgefix#1{\ifx\CT@cell@color\relax\gdef\CT@cell@color{#1\global\let\CT@cell@color\relax}\else\expandafter\gdef\expandafter\CT@cell@color\expandafter{\CT@cell@color#1\global\let\CT@cell@color\relax}\fi}
\newcolumntype{B}{l<{\hm@edgefix{\@tempdimb\z@}}}
\newcolumntype{E}{c<{\hm@edgefix{\@tempdimc\z@}}}
\makeatother
\makeatletter
\newcommand{\dbetter}[1]{{\color[rgb]{0.0,0.45,0.15}#1}}
\newcommand{\dworse}[1]{{\color[rgb]{0.72,0.08,0.08}#1}}
\newcommand{\dnoise}[1]{{\color[gray]{0.55}#1}}
\newcommand{\tabnoise}[1]{\in@{+}{#1}\ifin@{\color{red!60!black}$\approx$}\else\in@{-}{#1}\ifin@{\color{green!55!black}$\approx$}\else{\color[gray]{0.55}$\approx$}\fi\fi}%
\makeatother
\usepackage{tikz}   %

\renewcommand{\dbltopfraction}{0.9}\renewcommand{\dblfloatpagefraction}{0.8}

\newcommand{\copymark}{$^{c}$}\newcommand{\vmark}{$^{v}$}

\makeatletter
\renewcommand\paragraph{\@startsection{paragraph}{4}{\z@}{1ex \@plus .3ex \@minus .2ex}{-1em}{\normalfont\normalsize\bfseries}}
\makeatother

\AtEndPreamble{%
  \crefname{section}{Sec.}{Secs.}\crefname{subsection}{Sec.}{Secs.}\crefname{subsubsection}{Sec.}{Secs.}%
  \crefname{figure}{Fig.}{Figs.}\crefname{table}{Tab.}{Tabs.}\crefname{equation}{Eq.}{Eqs.}%
}

\AtEndPreamble{\crefrangelabelformat{figure}{#3#1#4--#5#2#6}}

\definecolor{linkblue}{rgb}{0.21,0.49,0.74}
\usepackage[pagebackref,breaklinks,colorlinks,allcolors=linkblue]{hyperref}
\setR{r0568}{final}{0.994}
\setR{r0570}{final}{0.728}
\setR{r0569}{final}{4.12}
\setR{r0571}{final}{13.19}
\setR{r0572}{final}{0.997}
\setR{r0574}{final}{0.907}
\setR{r0573}{final}{2.64}
\setR{r0575}{final}{13.35}
\setR{r0576}{final}{0.992}
\setR{r0578}{final}{0.929}
\setR{r0577}{final}{2.38}
\setR{r0579}{final}{12.91}
\setR{r0580}{final}{0.994}
\setR{r0582}{final}{0.901}
\setR{r0581}{final}{2.23}
\setR{r0583}{final}{12.96}
\setR{r0564}{final}{0.839}
\setR{r0566}{final}{0.977}
\setR{r0565}{final}{2.91}
\setR{r0567}{final}{13.60}
\setR{r0540}{final}{0.177}
\setR{r0543}{final}{0.159}
\setR{r0541}{final}{0.132}
\setR{r0542}{final}{0.221}
\setR{r0539}{final}{0.105}
\setR{r0525}{final}{12}
\setR{r0527}{final}{23}
\setR{r0524}{final}{37}
\setR{r0526}{final}{30}
\setR{r0560}{final}{0.157}
\setR{r0563}{final}{0.141}
\setR{r0561}{final}{0.119}
\setR{r0562}{final}{0.193}
\setR{r0559}{final}{0.093}
\setR{r0555}{final}{0.151}
\setR{r0558}{final}{0.136}
\setR{r0556}{final}{0.115}
\setR{r0557}{final}{0.185}
\setR{r0554}{final}{0.091}
\setR{r0545}{final}{0.166}
\setR{r0548}{final}{0.160}
\setR{r0546}{final}{0.133}
\setR{r0547}{final}{0.228}
\setR{r0544}{final}{0.111}
\setR{r0535}{final}{0.185}
\setR{r0538}{final}{0.172}
\setR{r0536}{final}{0.147}
\setR{r0537}{final}{0.236}
\setR{r0534}{final}{0.120}
\setR{r0530}{final}{0.415}
\setR{r0533}{final}{0.316}
\setR{r0531}{final}{0.197}
\setR{r0532}{final}{0.371}
\setR{r0529}{final}{0.280}
\setR{r0550}{final}{0.167}
\setR{r0553}{final}{0.151}
\setR{r0551}{final}{0.122}
\setR{r0552}{final}{0.211}
\setR{r0549}{final}{0.105}
\setR{r0658}{final}{62}
\setR{r0236}{final}{0.072}
\setR{r0235}{final}{27.84}
\setR{r0231}{final}{27.97}
\setR{r0233}{final}{26.99}
\setR{r0230}{final}{0.069}
\setR{r0229}{final}{28.16}
\setR{r0225}{final}{29.12}
\setR{r0227}{final}{27.80}
\setR{r0212}{pub}{0.309}
\setR{r0211}{pub}{17.69}
\setR{r0207}{pub}{18.32}
\setR{r0209}{pub}{17.57}
\setR{r0218}{pub}{0.201}
\setR{r0217}{pub}{21.97}
\setR{r0213}{pub}{21.39}
\setR{r0215}{pub}{20.53}
\setR{r0206}{pub}{0.504}
\setR{r0205}{pub}{14.88}
\setR{r0201}{pub}{14.68}
\setR{r0203}{pub}{14.11}
\setR{r0663}{final}{25\%}
\setR{r0001}{final}{1{,}043}
\setR{r0002}{final}{2.5\%}
\setR{r0008}{final}{25{,}816}
\setR{r0009}{final}{25\%}
\setR{r0004}{final}{79{,}670}
\setR{r0003}{final}{10{,}000}
\setR{r0005}{final}{62.5\%}
\setR{r0006}{final}{8{,}854}
\setR{r0007}{final}{10\%}
\setR{r0659}{final}{24}
\setR{r0237}{final}{12}
\setR{r0282}{pub}{0.532}
\setR{r0281}{pub}{0.464}
\setR{r0285}{pub}{13.31}
\setR{r0283}{pub}{0.520}
\setR{r0286}{pub}{12.91}
\setR{r0284}{pub}{0.366}
\setR{r0290}{pub}{0.465}
\setR{r0289}{pub}{0.379}
\setR{r0293}{pub}{14.03}
\setR{r0291}{pub}{0.507}
\setR{r0294}{pub}{13.20}
\setR{r0292}{pub}{0.348}
\setR{r0266}{pub}{0.509}
\setR{r0265}{pub}{0.435}
\setR{r0269}{pub}{13.22}
\setR{r0267}{pub}{0.484}
\setR{r0270}{pub}{12.68}
\setR{r0268}{pub}{0.326}
\setR{r0306}{final}{0.383}
\setR{r0305}{final}{0.324}
\setR{r0309}{final}{15.15}
\setR{r0307}{final}{0.526}
\setR{r0310}{final}{14.59}
\setR{r0308}{final}{0.374}
\setR{r0298}{final}{0.341}
\setR{r0297}{final}{0.289}
\setR{r0301}{final}{15.81}
\setR{r0299}{final}{0.549}
\setR{r0302}{final}{14.73}
\setR{r0300}{final}{0.401}
\setR{r0242}{pub}{0.689}
\setR{r0241}{pub}{0.628}
\setR{r0245}{pub}{10.34}
\setR{r0243}{pub}{0.478}
\setR{r0246}{pub}{10.56}
\setR{r0244}{pub}{0.326}
\setR{r0250}{pub}{0.631}
\setR{r0249}{pub}{0.569}
\setR{r0253}{pub}{11.56}
\setR{r0251}{pub}{0.438}
\setR{r0254}{pub}{11.14}
\setR{r0252}{pub}{0.288}
\setR{r0258}{pub}{0.535}
\setR{r0257}{pub}{0.484}
\setR{r0261}{pub}{12.84}
\setR{r0259}{pub}{0.487}
\setR{r0262}{pub}{12.46}
\setR{r0260}{pub}{0.328}
\setR{r0193}{final}{102}
\setR{r0523}{final}{0.081\,s}
\setR{r0522}{final}{23.3\,s}
\setR{r0115}{final}{0.551}
\setR{r0114}{final}{12.46}
\setR{r0103}{final}{0.276}
\setR{r0102}{final}{18.50}
\setR{r0109}{final}{0.254}
\setR{r0108}{final}{17.00}
\setR{r0111}{final}{0.307}
\setR{r0110}{final}{16.58}
\setR{r0107}{final}{0.554}
\setR{r0106}{final}{12.20}
\setR{r0105}{final}{0.272}
\setR{r0104}{final}{18.42}
\setR{r0059}{final}{0.673}
\setR{r0058}{final}{12.39}
\setR{r0047}{final}{0.402}
\setR{r0046}{final}{16.82}
\setR{r0053}{final}{0.497}
\setR{r0052}{final}{14.90}
\setR{r0055}{final}{0.456}
\setR{r0054}{final}{15.43}
\setR{r0051}{final}{0.664}
\setR{r0050}{final}{11.98}
\setR{r0049}{final}{0.370}
\setR{r0048}{final}{17.30}
\setR{r0021}{final}{0.619}
\setR{r0020}{final}{12.14}
\setR{r0011}{final}{0.391}
\setR{r0010}{final}{18.35}
\setR{r0017}{final}{0.523}
\setR{r0016}{final}{13.79}
\setR{r0019}{final}{0.519}
\setR{r0018}{final}{13.89}
\setR{r0015}{final}{0.652}
\setR{r0014}{final}{10.98}
\setR{r0013}{final}{0.393}
\setR{r0012}{final}{18.21}
\setR{r0186}{final}{21.9°}
\setR{r0185}{final}{59}
\setR{r0657}{final}{8}
\setR{r0187}{final}{69}
\setR{r0087}{final}{0.624}
\setR{r0086}{final}{13.28}
\setR{r0075}{final}{0.322}
\setR{r0074}{final}{18.67}
\setR{r0081}{final}{0.402}
\setR{r0080}{final}{15.90}
\setR{r0083}{final}{0.412}
\setR{r0082}{final}{15.37}
\setR{r0079}{final}{0.629}
\setR{r0078}{final}{12.35}
\setR{r0077}{final}{0.332}
\setR{r0076}{final}{18.48}
\setR{r0129}{final}{0.562}
\setR{r0128}{final}{13.33}
\setR{r0117}{final}{0.253}
\setR{r0116}{final}{20.40}
\setR{r0123}{final}{0.237}
\setR{r0122}{final}{18.45}
\setR{r0125}{final}{0.235}
\setR{r0124}{final}{18.30}
\setR{r0121}{final}{0.555}
\setR{r0120}{final}{12.92}
\setR{r0119}{final}{0.254}
\setR{r0118}{final}{20.22}
\setR{r0073}{final}{0.611\copymark{}}
\setR{r0072}{final}{12.78\copymark{}}
\setR{r0061}{final}{0.299}
\setR{r0060}{final}{17.50}
\setR{r0067}{final}{0.454}
\setR{r0066}{final}{14.39}
\setR{r0069}{final}{0.513\copymark{}}
\setR{r0068}{final}{13.90\copymark{}}
\setR{r0065}{final}{0.610}
\setR{r0064}{final}{12.08}
\setR{r0063}{final}{0.310}
\setR{r0062}{final}{17.21}
\setR{r0101}{final}{0.583}
\setR{r0100}{final}{13.08}
\setR{r0089}{final}{0.329}
\setR{r0088}{final}{18.90}
\setR{r0095}{final}{0.318}
\setR{r0094}{final}{17.15}
\setR{r0097}{final}{0.286}
\setR{r0096}{final}{17.52}
\setR{r0093}{final}{0.606}
\setR{r0092}{final}{11.96}
\setR{r0091}{final}{0.302}
\setR{r0090}{final}{18.95}
\setR{r0171}{final}{0.487}
\setR{r0170}{final}{14.22}
\setR{r0159}{final}{0.226}
\setR{r0158}{final}{21.11}
\setR{r0165}{final}{0.150}
\setR{r0164}{final}{20.55}
\setR{r0167}{final}{0.151}
\setR{r0166}{final}{20.54}
\setR{r0163}{final}{0.444}
\setR{r0162}{final}{13.93}
\setR{r0161}{final}{0.221}
\setR{r0160}{final}{20.96}
\setR{r0157}{final}{0.475}
\setR{r0156}{final}{14.30}
\setR{r0145}{final}{0.216}
\setR{r0144}{final}{21.62}
\setR{r0151}{final}{0.140}
\setR{r0150}{final}{21.04}
\setR{r0153}{final}{0.136}
\setR{r0152}{final}{21.36}
\setR{r0149}{final}{0.438}
\setR{r0148}{final}{14.00}
\setR{r0147}{final}{0.210}
\setR{r0146}{final}{21.50}
\setR{r0143}{final}{0.505}
\setR{r0142}{final}{14.03}
\setR{r0131}{final}{0.265}
\setR{r0130}{final}{19.47}
\setR{r0137}{final}{0.165}
\setR{r0136}{final}{20.44}
\setR{r0139}{final}{0.177}
\setR{r0138}{final}{20.21}
\setR{r0135}{final}{0.499}
\setR{r0134}{final}{13.59}
\setR{r0133}{final}{0.258}
\setR{r0132}{final}{19.39}
\setR{r0023}{final}{0.451}
\setR{r0022}{final}{14.36}
\setR{r0029}{final}{0.367}
\setR{r0028}{final}{12.98}
\setR{r0031}{final}{0.346}
\setR{r0030}{final}{13.05}
\setR{r0027}{final}{0.755}
\setR{r0026}{final}{9.43}
\setR{r0025}{final}{0.451}
\setR{r0024}{final}{13.98}
\setR{r0045}{final}{0.627}
\setR{r0044}{final}{12.74}
\setR{r0033}{final}{0.425}
\setR{r0032}{final}{15.74}
\setR{r0039}{final}{0.516}
\setR{r0038}{final}{13.86}
\setR{r0041}{final}{0.508}
\setR{r0040}{final}{14.06}
\setR{r0037}{final}{0.610}
\setR{r0036}{final}{11.71}
\setR{r0035}{final}{0.429}
\setR{r0034}{final}{15.68}
\setR{r0189}{final}{21--42°, 1.2--2.9\,m}
\setR{r0188}{final}{37}
\setR{r0661}{final}{3{,}350 GB300 GPU-hours}
\setR{r0177}{final}{${\sim}$7B}
\setR{r0179}{final}{80 B200 GPUs}
\setR{r0178}{final}{20k}
\setR{r0174}{final}{20k}
\setR{r0173}{final}{${\sim}$31B}
\setR{r0190}{final}{54}
\setR{r0191}{final}{63}
\setR{r0113}{final}{0.284}
\setR{r0112}{final}{16.54}
\setR{r0057}{final}{0.608}
\setR{r0056}{final}{13.31}
\setR{r0192}{final}{220}
\setR{r0085}{final}{0.502}
\setR{r0084}{final}{13.86}
\setR{r0127}{final}{0.400}
\setR{r0126}{final}{14.02}
\setR{r0071}{final}{0.561\copymark{}}
\setR{r0070}{final}{12.29\copymark{}}
\setR{r0099}{final}{0.338}
\setR{r0098}{final}{15.25}
\setR{r0169}{final}{0.145}
\setR{r0168}{final}{18.92}
\setR{r0155}{final}{0.142}
\setR{r0154}{final}{18.90}
\setR{r0141}{final}{0.226}
\setR{r0140}{final}{17.15}
\setR{r0043}{final}{0.458}
\setR{r0042}{final}{13.88}
\setR{r0593}{final}{195 of 220}
\setR{r0240}{final}{$+13.6$}
\setR{r0239}{final}{$+19.5$}
\setR{r0238}{final}{$+15.5$}
\setR{r0323}{final}{60.17}
\setR{r0324}{final}{0.688}
\setR{r0321}{final}{6.78}
\setR{r0322}{final}{2.650}
\setR{r0327}{final}{52.10}
\setR{r0328}{final}{0.694}
\setR{r0325}{final}{6.10}
\setR{r0326}{final}{2.949}
\setR{r0339}{final}{39.23}
\setR{r0340}{final}{0.718}
\setR{r0337}{final}{3.27}
\setR{r0338}{final}{2.261}
\setR{r0335}{final}{30.87}
\setR{r0336}{final}{0.717}
\setR{r0333}{final}{2.69}
\setR{r0334}{final}{1.950}
\setR{r0331}{pub}{46.04}
\setR{r0332}{pub}{0.716}
\setR{r0329}{pub}{4.17}
\setR{r0330}{pub}{4.573}
\setRk{tab:telemain}{r0169}{second}
\setRk{tab:telemain}{r0168}{second}
\setRk{tab:telemain}{r0155}{first}
\setRk{tab:telemain}{r0154}{first}
\setRk{tab:telemain}{r0141}{third}
\setRk{tab:telemain}{r0140}{third}
\setR{r0195}{final}{27.33}
\setR{r0197}{final}{18.15}
\setR{r0199}{final}{17.78}
\setR{r0200}{final}{0.334}
\setR{r0528}{final}{28}
\setR{r0172}{final}{64B}
\setR{r0176}{final}{16B}
\setR{r0303}{final}{0.381}
\setR{r0304}{final}{14.13}
\setR{r0311}{final}{0.391}
\setR{r0312}{final}{13.93}
\setR{r0279}{final}{0.437}
\setR{r0280}{final}{13.07}
\setR{r0255}{final}{0.495}
\setR{r0256}{final}{12.67}
\setR{r0287}{final}{0.494}
\setR{r0288}{final}{13.55}
\setR{r0295}{final}{0.448}
\setR{r0296}{final}{13.31}
\setR{r0263}{final}{0.436}
\setR{r0264}{final}{13.20}
\setR{r0313}{final}{0.294}
\setR{r0317}{final}{16.03}
\setR{r0319}{final}{0.406}
\setR{r0320}{final}{14.07}
\setR{r0247}{final}{0.628}
\setR{r0248}{final}{10.34}
\setR{r0271}{final}{0.435}
\setR{r0272}{final}{13.22}
\setHm{tab:stpbenchmain}{r0201}{0}
\setHm{tab:stpbenchmain}{r0207}{0}
\setHm{tab:stpbenchmain}{r0195}{37}
\setHm{tab:stpbenchmain}{r0213}{0}
\setHm{tab:stpbenchmain}{r0219}{12}
\setHm{tab:stpbenchmain}{r0225}{58}
\setRk{tab:stpbenchmain}{r0225}{first}
\setHm{tab:stpbenchmain}{r0231}{44}
\setHm{tab:stpbenchmain}{r0202}{0}
\setHm{tab:stpbenchmain}{r0208}{0}
\setHm{tab:stpbenchmain}{r0196}{1}
\setHm{tab:stpbenchmain}{r0214}{0}
\setHm{tab:stpbenchmain}{r0220}{5}
\setHm{tab:stpbenchmain}{r0226}{58}
\setRk{tab:stpbenchmain}{r0226}{first}
\setHm{tab:stpbenchmain}{r0232}{53}
\setHm{tab:stpbenchmain}{r0203}{0}
\setHm{tab:stpbenchmain}{r0209}{0}
\setHm{tab:stpbenchmain}{r0197}{0}
\setHm{tab:stpbenchmain}{r0215}{5}
\setHm{tab:stpbenchmain}{r0221}{5}
\setHm{tab:stpbenchmain}{r0227}{58}
\setRk{tab:stpbenchmain}{r0227}{first}
\setHm{tab:stpbenchmain}{r0233}{50}
\setHm{tab:stpbenchmain}{r0204}{0}
\setHm{tab:stpbenchmain}{r0210}{0}
\setHm{tab:stpbenchmain}{r0198}{0}
\setHm{tab:stpbenchmain}{r0216}{6}
\setHm{tab:stpbenchmain}{r0222}{4}
\setHm{tab:stpbenchmain}{r0228}{58}
\setRk{tab:stpbenchmain}{r0228}{first}
\setHm{tab:stpbenchmain}{r0234}{56}
\setHm{tab:stpbenchmain}{r0205}{0}
\setHm{tab:stpbenchmain}{r0211}{0}
\setHm{tab:stpbenchmain}{r0199}{0}
\setHm{tab:stpbenchmain}{r0217}{12}
\setHm{tab:stpbenchmain}{r0223}{18}
\setHm{tab:stpbenchmain}{r0229}{58}
\setRk{tab:stpbenchmain}{r0229}{first}
\setHm{tab:stpbenchmain}{r0235}{55}
\setHm{tab:stpbenchmain}{r0206}{0}
\setHm{tab:stpbenchmain}{r0212}{0}
\setHm{tab:stpbenchmain}{r0200}{0}
\setHm{tab:stpbenchmain}{r0218}{15}
\setHm{tab:stpbenchmain}{r0224}{18}
\setHm{tab:stpbenchmain}{r0230}{58}
\setRk{tab:stpbenchmain}{r0230}{first}
\setHm{tab:stpbenchmain}{r0236}{57}
\setHm{tab:dycmain}{r0241}{0}
\setHm{tab:dycmain}{r0249}{0}
\setHm{tab:dycmain}{r0257}{0}
\setHm{tab:dycmain}{r0265}{0}
\setHm{tab:dycmain}{r0273}{3}
\setHm{tab:dycmain}{r0281}{0}
\setHm{tab:dycmain}{r0289}{11}
\setHm{tab:dycmain}{r0297}{58}
\setRk{tab:dycmain}{r0297}{first}
\setHm{tab:dycmain}{r0305}{36}
\setHm{tab:dycmain}{r0313}{55}
\setHm{tab:dycmain}{r0242}{0}
\setHm{tab:dycmain}{r0250}{0}
\setHm{tab:dycmain}{r0258}{0}
\setHm{tab:dycmain}{r0266}{0}
\setHm{tab:dycmain}{r0274}{4}
\setHm{tab:dycmain}{r0282}{0}
\setHm{tab:dycmain}{r0290}{6}
\setHm{tab:dycmain}{r0298}{58}
\setRk{tab:dycmain}{r0298}{first}
\setHm{tab:dycmain}{r0306}{36}
\setHm{tab:dycmain}{r0314}{55}
\setHm{tab:dycmain}{r0243}{0}
\setHm{tab:dycmain}{r0251}{0}
\setHm{tab:dycmain}{r0259}{0}
\setHm{tab:dycmain}{r0267}{0}
\setHm{tab:dycmain}{r0275}{0}
\setHm{tab:dycmain}{r0283}{10}
\setHm{tab:dycmain}{r0291}{2}
\setHm{tab:dycmain}{r0299}{45}
\setHm{tab:dycmain}{r0307}{15}
\setHm{tab:dycmain}{r0315}{58}
\setRk{tab:dycmain}{r0315}{first}
\setHm{tab:dycmain}{r0244}{0}
\setHm{tab:dycmain}{r0252}{0}
\setHm{tab:dycmain}{r0260}{0}
\setHm{tab:dycmain}{r0268}{0}
\setHm{tab:dycmain}{r0276}{1}
\setHm{tab:dycmain}{r0284}{8}
\setHm{tab:dycmain}{r0292}{0}
\setHm{tab:dycmain}{r0300}{51}
\setHm{tab:dycmain}{r0308}{15}
\setHm{tab:dycmain}{r0316}{58}
\setRk{tab:dycmain}{r0316}{first}
\setHm{tab:dycmain}{r0245}{0}
\setHm{tab:dycmain}{r0253}{0}
\setHm{tab:dycmain}{r0261}{0}
\setHm{tab:dycmain}{r0269}{0}
\setHm{tab:dycmain}{r0277}{0}
\setHm{tab:dycmain}{r0285}{0}
\setHm{tab:dycmain}{r0293}{6}
\setHm{tab:dycmain}{r0301}{50}
\setHm{tab:dycmain}{r0309}{30}
\setHm{tab:dycmain}{r0317}{58}
\setRk{tab:dycmain}{r0317}{first}
\setHm{tab:dycmain}{r0246}{0}
\setHm{tab:dycmain}{r0254}{0}
\setHm{tab:dycmain}{r0262}{0}
\setHm{tab:dycmain}{r0270}{0}
\setHm{tab:dycmain}{r0278}{0}
\setHm{tab:dycmain}{r0286}{0}
\setHm{tab:dycmain}{r0294}{2}
\setHm{tab:dycmain}{r0302}{34}
\setHm{tab:dycmain}{r0310}{30}
\setHm{tab:dycmain}{r0318}{58}
\setRk{tab:dycmain}{r0318}{first}
\setHm{tab:dycmain}{r0247}{0}
\setHm{tab:dycmain}{r0255}{0}
\setHm{tab:dycmain}{r0263}{0}
\setHm{tab:dycmain}{r0271}{0}
\setHm{tab:dycmain}{r0279}{0}
\setHm{tab:dycmain}{r0287}{0}
\setHm{tab:dycmain}{r0295}{0}
\setHm{tab:dycmain}{r0303}{58}
\setRk{tab:dycmain}{r0303}{first}
\setHm{tab:dycmain}{r0311}{42}
\setHm{tab:dycmain}{r0319}{21}
\setHm{tab:dycmain}{r0248}{0}
\setHm{tab:dycmain}{r0256}{0}
\setHm{tab:dycmain}{r0264}{0}
\setHm{tab:dycmain}{r0272}{0}
\setHm{tab:dycmain}{r0280}{0}
\setHm{tab:dycmain}{r0288}{10}
\setHm{tab:dycmain}{r0296}{1}
\setHm{tab:dycmain}{r0304}{58}
\setRk{tab:dycmain}{r0304}{first}
\setHm{tab:dycmain}{r0312}{38}
\setHm{tab:dycmain}{r0320}{52}
\setHm{tab:v4dmain}{r0321}{0}
\setHm{tab:v4dmain}{r0325}{3}
\setHm{tab:v4dmain}{r0329}{27}
\setHm{tab:v4dmain}{r0333}{58}
\setRk{tab:v4dmain}{r0333}{first}
\setHm{tab:v4dmain}{r0337}{45}
\setHm{tab:v4dmain}{r0322}{34}
\setHm{tab:v4dmain}{r0326}{26}
\setHm{tab:v4dmain}{r0330}{0}
\setHm{tab:v4dmain}{r0334}{58}
\setRk{tab:v4dmain}{r0334}{first}
\setHm{tab:v4dmain}{r0338}{47}
\setHm{tab:v4dmain}{r0323}{0}
\setHm{tab:v4dmain}{r0327}{6}
\setHm{tab:v4dmain}{r0331}{17}
\setHm{tab:v4dmain}{r0335}{58}
\setRk{tab:v4dmain}{r0335}{first}
\setHm{tab:v4dmain}{r0339}{33}
\setHm{tab:v4dmain}{r0324}{0}
\setHm{tab:v4dmain}{r0328}{4}
\setHm{tab:v4dmain}{r0332}{52}
\setHm{tab:v4dmain}{r0336}{55}
\setHm{tab:v4dmain}{r0340}{58}
\setRk{tab:v4dmain}{r0340}{first}
\setHm{tab:gt}{r0032}{0}
\setHm{tab:gt}{r0046}{0}
\setHm{tab:gt}{r0060}{0}
\setHm{tab:gt}{r0074}{0}
\setHm{tab:gt}{r0088}{0}
\setHm{tab:gt}{r0102}{0}
\setHm{tab:gt}{r0116}{21}
\setHm{tab:gt}{r0130}{4}
\setHm{tab:gt}{r0144}{58}
\setRk{tab:gt}{r0144}{first}
\setHm{tab:gt}{r0158}{41}
\setHm{tab:gt}{r0033}{0}
\setHm{tab:gt}{r0047}{0}
\setHm{tab:gt}{r0061}{0}
\setHm{tab:gt}{r0075}{0}
\setHm{tab:gt}{r0089}{0}
\setHm{tab:gt}{r0103}{0}
\setHm{tab:gt}{r0117}{11}
\setHm{tab:gt}{r0131}{3}
\setHm{tab:gt}{r0145}{58}
\setRk{tab:gt}{r0145}{first}
\setHm{tab:gt}{r0159}{43}
\setHm{tab:gt}{r0034}{0}
\setHm{tab:gt}{r0048}{0}
\setHm{tab:gt}{r0062}{0}
\setHm{tab:gt}{r0076}{0}
\setHm{tab:gt}{r0090}{0}
\setHm{tab:gt}{r0104}{0}
\setHm{tab:gt}{r0118}{18}
\setHm{tab:gt}{r0132}{3}
\setHm{tab:gt}{r0146}{58}
\setRk{tab:gt}{r0146}{first}
\setHm{tab:gt}{r0160}{39}
\setHm{tab:gt}{r0035}{0}
\setHm{tab:gt}{r0049}{0}
\setHm{tab:gt}{r0063}{0}
\setHm{tab:gt}{r0077}{0}
\setHm{tab:gt}{r0091}{0}
\setHm{tab:gt}{r0105}{0}
\setHm{tab:gt}{r0119}{7}
\setHm{tab:gt}{r0133}{5}
\setHm{tab:gt}{r0147}{58}
\setRk{tab:gt}{r0147}{first}
\setHm{tab:gt}{r0161}{42}
\setHm{tab:gt}{r0036}{0}
\setHm{tab:gt}{r0050}{0}
\setHm{tab:gt}{r0064}{0}
\setHm{tab:gt}{r0078}{0}
\setHm{tab:gt}{r0092}{0}
\setHm{tab:gt}{r0106}{0}
\setHm{tab:gt}{r0120}{10}
\setHm{tab:gt}{r0134}{36}
\setHm{tab:gt}{r0148}{58}
\setRk{tab:gt}{r0148}{first}
\setHm{tab:gt}{r0162}{54}
\setHm{tab:gt}{r0037}{0}
\setHm{tab:gt}{r0051}{0}
\setHm{tab:gt}{r0065}{0}
\setHm{tab:gt}{r0079}{0}
\setHm{tab:gt}{r0093}{0}
\setHm{tab:gt}{r0107}{0}
\setHm{tab:gt}{r0121}{0}
\setHm{tab:gt}{r0135}{17}
\setHm{tab:gt}{r0149}{58}
\setRk{tab:gt}{r0149}{first}
\setHm{tab:gt}{r0163}{53}
\setHm{tab:gt}{r0038}{0}
\setHm{tab:gt}{r0052}{0}
\setHm{tab:gt}{r0066}{0}
\setHm{tab:gt}{r0080}{0}
\setHm{tab:gt}{r0094}{0}
\setHm{tab:gt}{r0108}{0}
\setHm{tab:gt}{r0122}{9}
\setHm{tab:gt}{r0136}{44}
\setHm{tab:gt}{r0150}{58}
\setRk{tab:gt}{r0150}{first}
\setHm{tab:gt}{r0164}{46}
\setHm{tab:gt}{r0039}{0}
\setHm{tab:gt}{r0053}{0}
\setHm{tab:gt}{r0067}{0}
\setHm{tab:gt}{r0081}{0}
\setHm{tab:gt}{r0095}{0}
\setHm{tab:gt}{r0109}{0}
\setHm{tab:gt}{r0123}{2}
\setHm{tab:gt}{r0137}{38}
\setHm{tab:gt}{r0151}{58}
\setRk{tab:gt}{r0151}{first}
\setHm{tab:gt}{r0165}{50}
\setHm{tab:gt}{r0040}{0}
\setHm{tab:gt}{r0054}{0}
\setHm{tab:gt}{r0068}{0}
\setHm{tab:gt}{r0082}{0}
\setHm{tab:gt}{r0096}{0}
\setHm{tab:gt}{r0110}{0}
\setHm{tab:gt}{r0124}{4}
\setHm{tab:gt}{r0138}{32}
\setHm{tab:gt}{r0152}{58}
\setRk{tab:gt}{r0152}{first}
\setHm{tab:gt}{r0166}{39}
\setHm{tab:gt}{r0041}{0}
\setHm{tab:gt}{r0055}{0}
\setHm{tab:gt}{r0069}{0}
\setHm{tab:gt}{r0083}{0}
\setHm{tab:gt}{r0097}{0}
\setHm{tab:gt}{r0111}{0}
\setHm{tab:gt}{r0125}{9}
\setHm{tab:gt}{r0139}{34}
\setHm{tab:gt}{r0153}{58}
\setRk{tab:gt}{r0153}{first}
\setHm{tab:gt}{r0167}{48}
\setHm{tab:gt}{r0042}{0}
\setHm{tab:gt}{r0056}{0}
\setHm{tab:gt}{r0070}{0}
\setHm{tab:gt}{r0084}{0}
\setHm{tab:gt}{r0098}{0}
\setHm{tab:gt}{r0112}{10}
\setHm{tab:gt}{r0126}{0}
\setHm{tab:gt}{r0140}{19}
\setHm{tab:gt}{r0154}{57}
\setHm{tab:gt}{r0168}{58}
\setRk{tab:gt}{r0168}{first}
\setHm{tab:gt}{r0043}{0}
\setHm{tab:gt}{r0057}{0}
\setHm{tab:gt}{r0071}{0}
\setHm{tab:gt}{r0085}{0}
\setHm{tab:gt}{r0099}{0}
\setHm{tab:gt}{r0113}{6}
\setHm{tab:gt}{r0127}{0}
\setHm{tab:gt}{r0141}{22}
\setHm{tab:gt}{r0155}{58}
\setRk{tab:gt}{r0155}{first}
\setHm{tab:gt}{r0169}{56}
\setHm{tab:gt}{r0044}{0}
\setHm{tab:gt}{r0058}{0}
\setHm{tab:gt}{r0072}{0}
\setHm{tab:gt}{r0086}{0}
\setHm{tab:gt}{r0100}{0}
\setHm{tab:gt}{r0114}{0}
\setHm{tab:gt}{r0128}{0}
\setHm{tab:gt}{r0142}{34}
\setHm{tab:gt}{r0156}{58}
\setRk{tab:gt}{r0156}{first}
\setHm{tab:gt}{r0170}{50}
\setHm{tab:gt}{r0045}{0}
\setHm{tab:gt}{r0059}{0}
\setHm{tab:gt}{r0073}{0}
\setHm{tab:gt}{r0087}{0}
\setHm{tab:gt}{r0101}{0}
\setHm{tab:gt}{r0115}{2}
\setHm{tab:gt}{r0129}{0}
\setHm{tab:gt}{r0143}{28}
\setHm{tab:gt}{r0157}{58}
\setRk{tab:gt}{r0157}{first}
\setHm{tab:gt}{r0171}{45}
\setHm{tab:appsmainA}{r0529}{0}
\setHm{tab:appsmainA}{r0534}{0}
\setHm{tab:appsmainA}{r0539}{7}
\setHm{tab:appsmainA}{r0544}{0}
\setHm{tab:appsmainA}{r0549}{7}
\setHm{tab:appsmainA}{r0554}{58}
\setRk{tab:appsmainA}{r0554}{first}
\setHm{tab:appsmainA}{r0559}{48}
\setHm{tab:appsmainA}{r0530}{0}
\setHm{tab:appsmainA}{r0535}{0}
\setHm{tab:appsmainA}{r0540}{0}
\setHm{tab:appsmainA}{r0545}{13}
\setHm{tab:appsmainA}{r0550}{11}
\setHm{tab:appsmainA}{r0555}{58}
\setRk{tab:appsmainA}{r0555}{first}
\setHm{tab:appsmainA}{r0560}{37}
\setHm{tab:appsmainA}{r0531}{0}
\setHm{tab:appsmainA}{r0536}{0}
\setHm{tab:appsmainA}{r0546}{0}
\setHm{tab:appsmainA}{r0551}{25}
\setHm{tab:appsmainA}{r0556}{58}
\setRk{tab:appsmainA}{r0556}{first}
\setHm{tab:appsmainA}{r0561}{38}
\setHm{tab:appsmainA}{r0532}{0}
\setHm{tab:appsmainA}{r0537}{0}
\setHm{tab:appsmainA}{r0542}{3}
\setHm{tab:appsmainA}{r0547}{0}
\setHm{tab:appsmainA}{r0552}{12}
\setHm{tab:appsmainA}{r0557}{58}
\setRk{tab:appsmainA}{r0557}{first}
\setHm{tab:appsmainA}{r0562}{41}
\setHm{tab:appsmainA}{r0533}{0}
\setHm{tab:appsmainA}{r0538}{0}
\setHm{tab:appsmainA}{r0548}{0}
\setHm{tab:appsmainA}{r0553}{11}
\setHm{tab:appsmainA}{r0558}{58}
\setRk{tab:appsmainA}{r0558}{first}
\setHm{tab:appsmainA}{r0563}{39}
\setHm{tab:appsmainA}{r0541}{0}
\setHm{tab:appsmainA}{r0543}{0}
\setHm{tab:stabmain}{r0564}{0}
\setHm{tab:stabmain}{r0568}{56}
\setHm{tab:stabmain}{r0572}{58}
\setRk{tab:stabmain}{r0572}{first}
\setHm{tab:stabmain}{r0576}{55}
\setHm{tab:stabmain}{r0580}{56}
\setHm{tab:stabmain}{r0565}{27}
\setHm{tab:stabmain}{r0569}{0}
\setHm{tab:stabmain}{r0573}{38}
\setHm{tab:stabmain}{r0577}{50}
\setHm{tab:stabmain}{r0581}{58}
\setRk{tab:stabmain}{r0581}{first}
\setHm{tab:stabmain}{r0566}{58}
\setRk{tab:stabmain}{r0566}{first}
\setHm{tab:stabmain}{r0570}{0}
\setHm{tab:stabmain}{r0574}{33}
\setHm{tab:stabmain}{r0578}{40}
\setHm{tab:stabmain}{r0582}{31}
\setHm{tab:stabmain}{r0567}{0}
\setHm{tab:stabmain}{r0571}{24}
\setHm{tab:stabmain}{r0575}{10}
\setHm{tab:stabmain}{r0579}{58}
\setRk{tab:stabmain}{r0579}{first}
\setHm{tab:stabmain}{r0583}{51}
\setHm{tab:benchmarks}{r0246}{0}
\setHm{tab:benchmarks}{r0254}{0}
\setHm{tab:benchmarks}{r0262}{0}
\setHm{tab:benchmarks}{r0286}{0}
\setHm{tab:benchmarks}{r0270}{0}
\setHm{tab:benchmarks}{r0294}{3}
\setHm{tab:benchmarks}{r0302}{58}
\setRk{tab:benchmarks}{r0302}{first}
\setHm{tab:benchmarks}{r0310}{51}
\setHm{tab:benchmarks}{r0244}{0}
\setHm{tab:benchmarks}{r0252}{0}
\setHm{tab:benchmarks}{r0260}{0}
\setHm{tab:benchmarks}{r0284}{2}
\setHm{tab:benchmarks}{r0268}{0}
\setHm{tab:benchmarks}{r0292}{0}
\setHm{tab:benchmarks}{r0300}{58}
\setRk{tab:benchmarks}{r0300}{first}
\setHm{tab:benchmarks}{r0308}{9}
\setHm{tab:benchmarks}{r0242}{0}
\setHm{tab:benchmarks}{r0250}{0}
\setHm{tab:benchmarks}{r0258}{0}
\setHm{tab:benchmarks}{r0282}{0}
\setHm{tab:benchmarks}{r0266}{0}
\setHm{tab:benchmarks}{r0290}{6}
\setHm{tab:benchmarks}{r0298}{58}
\setRk{tab:benchmarks}{r0298}{first}
\setHm{tab:benchmarks}{r0306}{36}
\setHm{tab:benchmarks}{r0245}{0}
\setHm{tab:benchmarks}{r0253}{0}
\setHm{tab:benchmarks}{r0261}{0}
\setHm{tab:benchmarks}{r0285}{0}
\setHm{tab:benchmarks}{r0269}{0}
\setHm{tab:benchmarks}{r0293}{7}
\setHm{tab:benchmarks}{r0301}{58}
\setRk{tab:benchmarks}{r0301}{first}
\setHm{tab:benchmarks}{r0309}{34}
\setHm{tab:benchmarks}{r0243}{0}
\setHm{tab:benchmarks}{r0251}{0}
\setHm{tab:benchmarks}{r0259}{0}
\setHm{tab:benchmarks}{r0283}{8}
\setHm{tab:benchmarks}{r0267}{0}
\setHm{tab:benchmarks}{r0291}{0}
\setHm{tab:benchmarks}{r0299}{58}
\setRk{tab:benchmarks}{r0299}{first}
\setHm{tab:benchmarks}{r0307}{15}
\setHm{tab:benchmarks}{r0241}{0}
\setHm{tab:benchmarks}{r0249}{0}
\setHm{tab:benchmarks}{r0257}{0}
\setHm{tab:benchmarks}{r0281}{0}
\setHm{tab:benchmarks}{r0265}{0}
\setHm{tab:benchmarks}{r0289}{11}
\setHm{tab:benchmarks}{r0297}{58}
\setRk{tab:benchmarks}{r0297}{first}
\setHm{tab:benchmarks}{r0305}{36}
\setHm{tab:dycscenes}{r0242}{0}
\setHm{tab:dycscenes}{r0250}{0}
\setHm{tab:dycscenes}{r0258}{0}
\setHm{tab:dycscenes}{r0282}{0}
\setHm{tab:dycscenes}{r0266}{2}
\setHm{tab:dycscenes}{r0290}{10}
\setHm{tab:dycscenes}{r0298}{58}
\setRk{tab:dycscenes}{r0298}{first}
\setHm{tab:dycscenes}{r0306}{38}
\setHm{tab:dycscenes}{r0246}{0}
\setHm{tab:dycscenes}{r0254}{0}
\setHm{tab:dycscenes}{r0262}{0}
\setHm{tab:dycscenes}{r0286}{0}
\setHm{tab:dycscenes}{r0270}{0}
\setHm{tab:dycscenes}{r0294}{3}
\setHm{tab:dycscenes}{r0302}{58}
\setRk{tab:dycscenes}{r0302}{first}
\setHm{tab:dycscenes}{r0310}{51}
\setHm{tab:gtee4d}{r0058}{0}
\setHm{tab:gtee4d}{r0044}{0}
\setHm{tab:gtee4d}{r0072}{0}
\setHm{tab:gtee4d}{r0114}{0}
\setHm{tab:gtee4d}{r0100}{0}
\setHm{tab:gtee4d}{r0086}{0}
\setHm{tab:gtee4d}{r0128}{0}
\setHm{tab:gtee4d}{r0142}{34}
\setHm{tab:gtee4d}{r0156}{58}
\setRk{tab:gtee4d}{r0156}{first}
\setHm{tab:gtee4d}{r0170}{50}
\setHm{tab:gtee4d}{r0059}{0}
\setHm{tab:gtee4d}{r0045}{0}
\setHm{tab:gtee4d}{r0073}{0}
\setHm{tab:gtee4d}{r0115}{2}
\setHm{tab:gtee4d}{r0101}{0}
\setHm{tab:gtee4d}{r0087}{0}
\setHm{tab:gtee4d}{r0129}{0}
\setHm{tab:gtee4d}{r0143}{28}
\setHm{tab:gtee4d}{r0157}{58}
\setRk{tab:gtee4d}{r0157}{first}
\setHm{tab:gtee4d}{r0171}{45}
\setHm{tab:gtn3dv}{r0038}{0}
\setHm{tab:gtn3dv}{r0066}{0}
\setHm{tab:gtn3dv}{r0052}{0}
\setHm{tab:gtn3dv}{r0080}{0}
\setHm{tab:gtn3dv}{r0108}{0}
\setHm{tab:gtn3dv}{r0094}{0}
\setHm{tab:gtn3dv}{r0122}{0}
\setHm{tab:gtn3dv}{r0136}{37}
\setHm{tab:gtn3dv}{r0150}{58}
\setRk{tab:gtn3dv}{r0150}{first}
\setHm{tab:gtn3dv}{r0164}{40}
\setHm{tab:gtn3dv}{r0039}{0}
\setHm{tab:gtn3dv}{r0067}{0}
\setHm{tab:gtn3dv}{r0053}{0}
\setHm{tab:gtn3dv}{r0081}{0}
\setHm{tab:gtn3dv}{r0109}{0}
\setHm{tab:gtn3dv}{r0095}{0}
\setHm{tab:gtn3dv}{r0123}{0}
\setHm{tab:gtn3dv}{r0137}{28}
\setHm{tab:gtn3dv}{r0151}{58}
\setRk{tab:gtn3dv}{r0151}{first}
\setHm{tab:gtn3dv}{r0165}{45}
\setHm{tab:gtn3dv}{r0040}{0}
\setHm{tab:gtn3dv}{r0068}{0}
\setHm{tab:gtn3dv}{r0054}{0}
\setHm{tab:gtn3dv}{r0082}{0}
\setHm{tab:gtn3dv}{r0110}{0}
\setHm{tab:gtn3dv}{r0096}{0}
\setHm{tab:gtn3dv}{r0124}{0}
\setHm{tab:gtn3dv}{r0138}{26}
\setHm{tab:gtn3dv}{r0152}{58}
\setRk{tab:gtn3dv}{r0152}{first}
\setHm{tab:gtn3dv}{r0166}{34}
\setHm{tab:gtn3dv}{r0041}{0}
\setHm{tab:gtn3dv}{r0069}{0}
\setHm{tab:gtn3dv}{r0055}{0}
\setHm{tab:gtn3dv}{r0083}{0}
\setHm{tab:gtn3dv}{r0111}{0}
\setHm{tab:gtn3dv}{r0097}{0}
\setHm{tab:gtn3dv}{r0125}{0}
\setHm{tab:gtn3dv}{r0139}{23}
\setHm{tab:gtn3dv}{r0153}{58}
\setRk{tab:gtn3dv}{r0153}{first}
\setHm{tab:gtn3dv}{r0167}{44}
\setHm{tab:renvsrel}{r0032}{0}
\setHm{tab:renvsrel}{r0046}{0}
\setHm{tab:renvsrel}{r0060}{0}
\setHm{tab:renvsrel}{r0074}{0}
\setHm{tab:renvsrel}{r0088}{0}
\setHm{tab:renvsrel}{r0102}{0}
\setHm{tab:renvsrel}{r0116}{17}
\setHm{tab:renvsrel}{r0130}{3}
\setHm{tab:renvsrel}{r0144}{46}
\setHm{tab:renvsrel}{r0158}{32}
\setHm{tab:renvsrel}{r0033}{0}
\setHm{tab:renvsrel}{r0047}{0}
\setHm{tab:renvsrel}{r0061}{0}
\setHm{tab:renvsrel}{r0075}{0}
\setHm{tab:renvsrel}{r0089}{0}
\setHm{tab:renvsrel}{r0103}{0}
\setHm{tab:renvsrel}{r0117}{11}
\setHm{tab:renvsrel}{r0131}{3}
\setHm{tab:renvsrel}{r0145}{58}
\setRk{tab:renvsrel}{r0145}{first}
\setHm{tab:renvsrel}{r0159}{43}
\setHm{tab:renvsrel}{r0034}{0}
\setHm{tab:renvsrel}{r0048}{0}
\setHm{tab:renvsrel}{r0062}{0}
\setHm{tab:renvsrel}{r0076}{0}
\setHm{tab:renvsrel}{r0090}{0}
\setHm{tab:renvsrel}{r0104}{0}
\setHm{tab:renvsrel}{r0118}{15}
\setHm{tab:renvsrel}{r0132}{2}
\setHm{tab:renvsrel}{r0146}{47}
\setHm{tab:renvsrel}{r0160}{32}
\setHm{tab:renvsrel}{r0035}{0}
\setHm{tab:renvsrel}{r0049}{0}
\setHm{tab:renvsrel}{r0063}{0}
\setHm{tab:renvsrel}{r0077}{0}
\setHm{tab:renvsrel}{r0091}{0}
\setHm{tab:renvsrel}{r0105}{0}
\setHm{tab:renvsrel}{r0119}{7}
\setHm{tab:renvsrel}{r0133}{5}
\setHm{tab:renvsrel}{r0147}{58}
\setRk{tab:renvsrel}{r0147}{first}
\setHm{tab:renvsrel}{r0161}{42}
\setHm{tab:renvsrel}{r0036}{0}
\setHm{tab:renvsrel}{r0050}{0}
\setHm{tab:renvsrel}{r0064}{0}
\setHm{tab:renvsrel}{r0078}{0}
\setHm{tab:renvsrel}{r0092}{0}
\setHm{tab:renvsrel}{r0106}{0}
\setHm{tab:renvsrel}{r0120}{10}
\setHm{tab:renvsrel}{r0134}{36}
\setHm{tab:renvsrel}{r0148}{58}
\setRk{tab:renvsrel}{r0148}{first}
\setHm{tab:renvsrel}{r0162}{54}
\setHm{tab:renvsrel}{r0037}{0}
\setHm{tab:renvsrel}{r0051}{0}
\setHm{tab:renvsrel}{r0065}{0}
\setHm{tab:renvsrel}{r0079}{0}
\setHm{tab:renvsrel}{r0093}{0}
\setHm{tab:renvsrel}{r0107}{0}
\setHm{tab:renvsrel}{r0121}{0}
\setHm{tab:renvsrel}{r0135}{17}
\setHm{tab:renvsrel}{r0149}{58}
\setRk{tab:renvsrel}{r0149}{first}
\setHm{tab:renvsrel}{r0163}{53}
\setHm{tab:renvsrel}{r0038}{0}
\setHm{tab:renvsrel}{r0052}{0}
\setHm{tab:renvsrel}{r0066}{0}
\setHm{tab:renvsrel}{r0080}{0}
\setHm{tab:renvsrel}{r0094}{0}
\setHm{tab:renvsrel}{r0108}{0}
\setHm{tab:renvsrel}{r0122}{9}
\setHm{tab:renvsrel}{r0136}{44}
\setHm{tab:renvsrel}{r0150}{58}
\setRk{tab:renvsrel}{r0150}{first}
\setHm{tab:renvsrel}{r0164}{46}
\setHm{tab:renvsrel}{r0039}{0}
\setHm{tab:renvsrel}{r0053}{0}
\setHm{tab:renvsrel}{r0067}{0}
\setHm{tab:renvsrel}{r0081}{0}
\setHm{tab:renvsrel}{r0095}{0}
\setHm{tab:renvsrel}{r0109}{0}
\setHm{tab:renvsrel}{r0123}{2}
\setHm{tab:renvsrel}{r0137}{38}
\setHm{tab:renvsrel}{r0151}{58}
\setRk{tab:renvsrel}{r0151}{first}
\setHm{tab:renvsrel}{r0165}{50}
\setHm{tab:renvsrel}{r0040}{0}
\setHm{tab:renvsrel}{r0054}{0}
\setHm{tab:renvsrel}{r0068}{0}
\setHm{tab:renvsrel}{r0082}{0}
\setHm{tab:renvsrel}{r0096}{0}
\setHm{tab:renvsrel}{r0110}{0}
\setHm{tab:renvsrel}{r0124}{4}
\setHm{tab:renvsrel}{r0138}{32}
\setHm{tab:renvsrel}{r0152}{58}
\setRk{tab:renvsrel}{r0152}{first}
\setHm{tab:renvsrel}{r0166}{39}
\setHm{tab:renvsrel}{r0041}{0}
\setHm{tab:renvsrel}{r0055}{0}
\setHm{tab:renvsrel}{r0069}{0}
\setHm{tab:renvsrel}{r0083}{0}
\setHm{tab:renvsrel}{r0097}{0}
\setHm{tab:renvsrel}{r0111}{0}
\setHm{tab:renvsrel}{r0125}{9}
\setHm{tab:renvsrel}{r0139}{34}
\setHm{tab:renvsrel}{r0153}{58}
\setRk{tab:renvsrel}{r0153}{first}
\setHm{tab:renvsrel}{r0167}{48}
\setHm{tab:renvsreltele}{r0126}{0}
\setHm{tab:renvsreltele}{r0098}{5}
\setHm{tab:renvsreltele}{r0140}{26}
\setHm{tab:renvsreltele}{r0154}{55}
\setHm{tab:renvsreltele}{r0168}{56}
\setHm{tab:renvsreltele}{r0127}{0}
\setHm{tab:renvsreltele}{r0099}{5}
\setHm{tab:renvsreltele}{r0141}{30}
\setHm{tab:renvsreltele}{r0155}{58}
\setRk{tab:renvsreltele}{r0155}{first}
\setHm{tab:renvsreltele}{r0169}{57}
\setHm{tab:stpbench}{r0201}{0}
\setHm{tab:stpbench}{r0207}{6}
\setHm{tab:stpbench}{r0213}{16}
\setHm{tab:stpbench}{r0225}{58}
\setRk{tab:stpbench}{r0225}{first}
\setHm{tab:stpbench}{r0231}{50}
\setHm{tab:stpbench}{r0203}{0}
\setHm{tab:stpbench}{r0209}{6}
\setHm{tab:stpbench}{r0215}{16}
\setHm{tab:stpbench}{r0227}{58}
\setRk{tab:stpbench}{r0227}{first}
\setHm{tab:stpbench}{r0233}{52}
\setHm{tab:stpbench}{r0205}{0}
\setHm{tab:stpbench}{r0211}{4}
\setHm{tab:stpbench}{r0217}{20}
\setHm{tab:stpbench}{r0229}{58}
\setRk{tab:stpbench}{r0229}{first}
\setHm{tab:stpbench}{r0235}{56}
\setHm{tab:stpbench}{r0206}{0}
\setHm{tab:stpbench}{r0212}{15}
\setHm{tab:stpbench}{r0218}{31}
\setHm{tab:stpbench}{r0230}{58}
\setRk{tab:stpbench}{r0230}{first}
\setHm{tab:stpbench}{r0236}{57}
\setHm{tab:tmmall}{r0240}{0}
\setHm{tab:tmmall}{r0239}{58}
\setRk{tab:tmmall}{r0239}{first}
\setHm{tab:tmmall}{r0238}{58}
\setRk{tab:tmmall}{r0238}{first}
\setHm{tab:vista4d}{r0323}{0}
\setHm{tab:vista4d}{r0327}{6}
\setHm{tab:vista4d}{r0331}{17}
\setHm{tab:vista4d}{r0335}{58}
\setRk{tab:vista4d}{r0335}{first}
\setHm{tab:vista4d}{r0339}{33}
\setHm{tab:vista4d}{r0322}{34}
\setHm{tab:vista4d}{r0326}{26}
\setHm{tab:vista4d}{r0330}{0}
\setHm{tab:vista4d}{r0334}{58}
\setRk{tab:vista4d}{r0334}{first}
\setHm{tab:vista4d}{r0338}{47}
\setHm{tab:vista4d}{r0321}{0}
\setHm{tab:vista4d}{r0325}{3}
\setHm{tab:vista4d}{r0329}{27}
\setHm{tab:vista4d}{r0333}{58}
\setRk{tab:vista4d}{r0333}{first}
\setHm{tab:vista4d}{r0337}{45}
\setHm{tab:vista4d}{r0324}{0}
\setHm{tab:vista4d}{r0328}{0}
\setHm{tab:vista4d}{r0332}{50}
\setHm{tab:vista4d}{r0336}{54}
\setHm{tab:vista4d}{r0340}{58}
\setRk{tab:vista4d}{r0340}{first}
\setR{r0314}{final}{0.346}
\setR{r0315}{final}{0.557}
\setR{r0316}{final}{0.405}
\setR{r0318}{final}{15.43}
\setHm{tab:apps}{r0539}{7}
\setHm{tab:apps}{r0544}{0}
\setHm{tab:apps}{r0549}{7}
\setHm{tab:apps}{r0529}{0}
\setHm{tab:apps}{r0534}{0}
\setHm{tab:apps}{r0554}{58}
\setRk{tab:apps}{r0554}{first}
\setHm{tab:apps}{r0559}{48}
\setHm{tab:apps}{r0540}{0}
\setHm{tab:apps}{r0545}{13}
\setHm{tab:apps}{r0550}{11}
\setHm{tab:apps}{r0530}{0}
\setHm{tab:apps}{r0535}{0}
\setHm{tab:apps}{r0555}{58}
\setRk{tab:apps}{r0555}{first}
\setHm{tab:apps}{r0560}{37}
\setHm{tab:apps}{r0546}{14}
\setHm{tab:apps}{r0551}{38}
\setHm{tab:apps}{r0531}{0}
\setHm{tab:apps}{r0536}{0}
\setHm{tab:apps}{r0556}{58}
\setRk{tab:apps}{r0556}{first}
\setHm{tab:apps}{r0561}{46}
\setHm{tab:apps}{r0542}{3}
\setHm{tab:apps}{r0547}{0}
\setHm{tab:apps}{r0552}{12}
\setHm{tab:apps}{r0532}{0}
\setHm{tab:apps}{r0537}{0}
\setHm{tab:apps}{r0557}{58}
\setRk{tab:apps}{r0557}{first}
\setHm{tab:apps}{r0562}{41}
\setHm{tab:apps}{r0564}{0}
\setHm{tab:apps}{r0568}{56}
\setHm{tab:apps}{r0572}{58}
\setRk{tab:apps}{r0572}{first}
\setHm{tab:apps}{r0576}{55}
\setHm{tab:apps}{r0580}{56}
\setHm{tab:apps}{r0565}{21}
\setHm{tab:apps}{r0569}{0}
\setHm{tab:apps}{r0573}{29}
\setHm{tab:apps}{r0577}{38}
\setHm{tab:apps}{r0581}{44}
\setHm{tab:apps}{r0566}{58}
\setRk{tab:apps}{r0566}{first}
\setHm{tab:apps}{r0570}{0}
\setHm{tab:apps}{r0574}{33}
\setHm{tab:apps}{r0578}{40}
\setHm{tab:apps}{r0582}{31}
\setHm{tab:apps}{r0567}{0}
\setHm{tab:apps}{r0571}{21}
\setHm{tab:apps}{r0575}{9}
\setHm{tab:apps}{r0579}{50}
\setHm{tab:apps}{r0583}{44}
\setR{r0518}{final}{\dworse{$+14.3\%$}}
\setR{r0519}{final}{\dworse{$+9.9\%$}}
\setR{r0521}{final}{\dworse{$+45.8\%$}}
\setR{r0520}{final}{\dworse{$+8.0\%$}}
\setR{r0273}{final}{0.412}
\setR{r0274}{final}{0.476}
\setR{r0275}{final}{0.500}
\setR{r0276}{final}{0.353}
\setR{r0277}{final}{13.37}
\setR{r0278}{final}{12.82}
\setR{r0219}{final}{24.51}
\setR{r0221}{final}{20.39}
\setR{r0223}{final}{22.93}
\setR{r0224}{final}{0.187}
\setR{r0202}{pub}{0.529}
\setR{r0204}{pub}{0.550}
\setR{r0208}{pub}{0.297}
\setR{r0210}{pub}{0.316}
\setR{r0214}{pub}{0.242}
\setR{r0216}{pub}{0.250}
\setR{r0226}{final}{0.070}
\setR{r0228}{final}{0.073}
\setR{r0232}{final}{0.078}
\setR{r0234}{final}{0.077}
\setR{r0220}{final}{0.202}
\setR{r0222}{final}{0.263}
\setR{r0196}{final}{0.227}
\setR{r0198}{final}{0.325}
\setR{r0194}{final}{$+1.75$\,dB}
\setR{r0181}{final}{213}
\setR{r0182}{final}{38}
\setR{r0183}{final}{64}
\setR{r0184}{final}{15}
\setR{r0175}{final}{42}
\setR{r0180}{final}{20}
\setR{r0341}{final}{0.234}
\setR{r0342}{final}{0.221}
\setR{r0343}{final}{0.449}
\setR{r0344}{final}{0.490}
\setR{r0345}{final}{0.159}
\setR{r0346}{final}{0.154}
\setR{r0347}{final}{0.587}
\setR{r0348}{final}{5.29}
\setR{r0349}{final}{13.40\,dB}
\setR{r0359}{final}{\dbetter{$+15.6\%$}}
\setR{r0357}{final}{\dbetter{$-6.7\%$}}
\setR{r0350}{final}{\dnoise{$\approx$}}
\setR{r0351}{final}{\dbetter{$-7.2\%$}}
\setR{r0352}{final}{\dnoise{$\approx$}}
\setR{r0353}{final}{\dnoise{$\approx$}}
\setR{r0354}{final}{\dbetter{$-5.5\%$}}
\setR{r0355}{final}{\dbetter{$-5.3\%$}}
\setR{r0356}{final}{\dnoise{$\approx$}}
\setR{r0358}{final}{\dbetter{$-38.2\%$}}
\setR{r0369}{final}{\dbetter{$+19.3\%$}}
\setR{r0367}{final}{\dbetter{$-11.2\%$}}
\setR{r0360}{final}{\dnoise{$\approx$}}
\setR{r0361}{final}{\dnoise{$\approx$}}
\setR{r0362}{final}{\dbetter{$-3.0\%$}}
\setR{r0363}{final}{\dbetter{$-2.5\%$}}
\setR{r0364}{final}{\dbetter{$-7.0\%$}}
\setR{r0365}{final}{\dnoise{$\approx$}}
\setR{r0366}{final}{\dnoise{$\approx$}}
\setR{r0368}{final}{\dbetter{$-35.4\%$}}
\setR{r0379}{final}{\dbetter{$+8.8\%$}}
\setR{r0377}{final}{\dworse{$+25.3\%$}}
\setR{r0370}{final}{\dworse{$+13.1\%$}}
\setR{r0371}{final}{\dworse{$+9.9\%$}}
\setR{r0372}{final}{\dworse{$+20.2\%$}}
\setR{r0373}{final}{\dworse{$+15.5\%$}}
\setR{r0374}{final}{\dworse{$+36.1\%$}}
\setR{r0375}{final}{\dworse{$+51.5\%$}}
\setR{r0376}{final}{\dworse{$+6.7\%$}}
\setR{r0378}{final}{\dworse{$+421.3\%$}}
\setR{r0389}{final}{\dworse{$-26.4\%$}}
\setR{r0387}{final}{\dnoise{$\approx$}}
\setR{r0380}{final}{\dworse{$+5.7\%$}}
\setR{r0381}{final}{\dnoise{$\approx$}}
\setR{r0382}{final}{\dnoise{$\approx$}}
\setR{r0383}{final}{\dnoise{$\approx$}}
\setR{r0384}{final}{\dnoise{$\approx$}}
\setR{r0385}{final}{\dworse{$+11.0\%$}}
\setR{r0386}{final}{\dnoise{$\approx$}}
\setR{r0388}{final}{\dnoise{$\approx$}}
\setR{r0399}{final}{\dnoise{$\approx$}}
\setR{r0397}{final}{\dbetter{$-7.2\%$}}
\setR{r0390}{final}{\dnoise{$\approx$}}
\setR{r0391}{final}{\dnoise{$\approx$}}
\setR{r0392}{final}{\dnoise{$\approx$}}
\setR{r0393}{final}{\dworse{$+4.1\%$}}
\setR{r0394}{final}{\dnoise{$\approx$}}
\setR{r0395}{final}{\dnoise{$\approx$}}
\setR{r0396}{final}{\dnoise{$\approx$}}
\setR{r0398}{final}{\dnoise{$\approx$}}
\setR{r0409}{final}{\dnoise{$\approx$}}
\setR{r0407}{final}{\dnoise{$\approx$}}
\setR{r0400}{final}{\dnoise{$\approx$}}
\setR{r0401}{final}{\dnoise{$\approx$}}
\setR{r0402}{final}{\dnoise{$\approx$}}
\setR{r0403}{final}{\dnoise{$\approx$}}
\setR{r0404}{final}{\dworse{$+9.8\%$}}
\setR{r0405}{final}{\dnoise{$\approx$}}
\setR{r0406}{final}{\dnoise{$\approx$}}
\setR{r0408}{final}{\dnoise{$\approx$}}
\setR{r0419}{final}{\dworse{$-15.0\%$}}
\setR{r0417}{final}{\dnoise{$\approx$}}
\setR{r0410}{final}{\dnoise{$\approx$}}
\setR{r0411}{final}{\dnoise{$\approx$}}
\setR{r0412}{final}{\dnoise{$\approx$}}
\setR{r0413}{final}{\dnoise{$\approx$}}
\setR{r0414}{final}{\dnoise{$\approx$}}
\setR{r0415}{final}{\dnoise{$\approx$}}
\setR{r0416}{final}{\dnoise{$\approx$}}
\setR{r0418}{final}{\dnoise{$\approx$}}
\setR{r0429}{final}{\dworse{$-61.2\%$}}
\setR{r0427}{final}{\dnoise{$\approx$}}
\setR{r0420}{final}{\dworse{$+14.3\%$}}
\setR{r0421}{final}{\dworse{$+9.9\%$}}
\setR{r0422}{final}{\dnoise{$\approx$}}
\setR{r0423}{final}{\dnoise{$\approx$}}
\setR{r0424}{final}{\dnoise{$\approx$}}
\setR{r0425}{final}{\dworse{$+255.4\%$}}
\setR{r0426}{final}{\dnoise{$\approx$}}
\setR{r0428}{final}{\dnoise{$\approx$}}
\setR{r0439}{final}{\dnoise{$\approx$}}
\setR{r0437}{final}{\dnoise{$\approx$}}
\setR{r0430}{final}{\dnoise{$\approx$}}
\setR{r0431}{final}{\dnoise{$\approx$}}
\setR{r0432}{final}{\dworse{$+8.0\%$}}
\setR{r0433}{final}{\dnoise{$\approx$}}
\setR{r0434}{final}{\dnoise{$\approx$}}
\setR{r0435}{final}{\dworse{$+45.8\%$}}
\setR{r0436}{final}{\dnoise{$\approx$}}
\setR{r0438}{final}{\dnoise{$\approx$}}
\setR{r0449}{final}{\dnoise{$\approx$}}
\setR{r0447}{final}{\dworse{$+6.8\%$}}
\setR{r0440}{final}{\dnoise{$\approx$}}
\setR{r0441}{final}{\dnoise{$\approx$}}
\setR{r0442}{final}{\dworse{$+9.0\%$}}
\setR{r0443}{final}{\dworse{$+2.6\%$}}
\setR{r0444}{final}{\dnoise{$\approx$}}
\setR{r0445}{final}{\dworse{$+52.1\%$}}
\setR{r0446}{final}{\dworse{$+4.5\%$}}
\setR{r0448}{final}{\dnoise{$\approx$}}
\setR{r0459}{final}{\dbetter{$+10.3\%$}}
\setR{r0457}{final}{\dnoise{$\approx$}}
\setR{r0450}{final}{\dnoise{$\approx$}}
\setR{r0451}{final}{\dnoise{$\approx$}}
\setR{r0452}{final}{\dnoise{$\approx$}}
\setR{r0453}{final}{\dbetter{$-2.2\%$}}
\setR{r0454}{final}{\dbetter{$-5.8\%$}}
\setR{r0455}{final}{\dnoise{$\approx$}}
\setR{r0456}{final}{\dnoise{$\approx$}}
\setR{r0458}{final}{\dbetter{$-31.7\%$}}
\setR{r0460}{final}{0.226}
\setR{r0461}{final}{0.220}
\setR{r0462}{final}{0.446}
\setR{r0463}{final}{0.486}
\setR{r0464}{final}{0.150}
\setR{r0465}{final}{0.146}
\setR{r0466}{final}{0.589}
\setR{r0467}{final}{3.27}
\setR{r0468}{final}{15.48\,dB}
\setR{r0478}{final}{\dbetter{$+10.2\%$}}
\setR{r0476}{final}{\dnoise{$\approx$}}
\setR{r0469}{final}{\dnoise{$\approx$}}
\setR{r0470}{final}{\dnoise{$\approx$}}
\setR{r0471}{final}{\dnoise{$\approx$}}
\setR{r0472}{final}{\dbetter{$-2.8\%$}}
\setR{r0473}{final}{\dbetter{$-6.5\%$}}
\setR{r0474}{final}{\dnoise{$\approx$}}
\setR{r0475}{final}{\dbetter{$-2.8\%$}}
\setR{r0477}{final}{\dnoise{$\approx$}}
\setR{r0488}{final}{\dnoise{$\approx$}}
\setR{r0486}{final}{\dnoise{$\approx$}}
\setR{r0479}{final}{\dnoise{$\approx$}}
\setR{r0480}{final}{\dnoise{$\approx$}}
\setR{r0481}{final}{\dnoise{$\approx$}}
\setR{r0482}{final}{\dbetter{$-2.5\%$}}
\setR{r0483}{final}{\dnoise{$\approx$}}
\setR{r0484}{final}{\dnoise{$\approx$}}
\setR{r0485}{final}{\dnoise{$\approx$}}
\setR{r0487}{final}{\dnoise{$\approx$}}
\setR{r0489}{final}{0.222}
\setR{r0490}{final}{0.216}
\setR{r0491}{final}{0.447}
\setR{r0492}{final}{0.476}
\setR{r0493}{final}{0.143}
\setR{r0494}{final}{0.148}
\setR{r0495}{final}{0.580}
\setR{r0496}{final}{3.37}
\setR{r0497}{final}{16.44\,dB}
\setR{r0507}{final}{\dnoise{$\approx$}}
\setR{r0505}{final}{\dnoise{$\approx$}}
\setR{r0498}{final}{\dnoise{$\approx$}}
\setR{r0499}{final}{\dnoise{$\approx$}}
\setR{r0500}{final}{\dnoise{$\approx$}}
\setR{r0501}{final}{\dnoise{$\approx$}}
\setR{r0502}{final}{\dnoise{$\approx$}}
\setR{r0503}{final}{\dnoise{$\approx$}}
\setR{r0504}{final}{\dnoise{$\approx$}}
\setR{r0506}{final}{\dnoise{$\approx$}}
\setR{r0517}{final}{\dnoise{$\approx$}}
\setR{r0515}{final}{\dworse{$+10.7\%$}}
\setR{r0508}{final}{\dnoise{$\approx$}}
\setR{r0509}{final}{\dnoise{$\approx$}}
\setR{r0510}{final}{\dbetter{$-3.8\%$}}
\setR{r0511}{final}{\dnoise{$\approx$}}
\setR{r0512}{final}{\dnoise{$\approx$}}
\setR{r0513}{final}{\dnoise{$\approx$}}
\setR{r0514}{final}{\dnoise{$\approx$}}
\setR{r0516}{final}{\dnoise{$\approx$}}

\newif\ifsuppappendix \suppappendixfalse
\newcommand{\suppname}{\ifsuppappendix appendix\else supplement\fi\xspace}
\newcommand{\mainname}{main text\xspace}
\newcommand{\maintab}[2]{\cref{#1}}
\newcommand{\mainfig}[2]{\cref{#1}}
\newcommand{\mainsec}[2]{\cref{#1}}

\title{Spacetimer: Space-Time Video Reshooting from Correspondence Alone}

\author{Denis Rozumny\quad Christian Richardt\quad Romain Prévost\\
Marco Dal Farra\quad Peter Kontschieder\\[4pt]
Meta Reality Labs\\[8pt]
{\normalsize Project page, code and models: \url{https://facebookresearch.github.io/spacetimer}}}

\begin{document}

\twocolumn[{%
\renewcommand\twocolumn[1][]{#1}%
\maketitle
\vspace{-1.6em}
\begin{center}
\captionsetup{type=figure}%
\includegraphics[width=\textwidth]{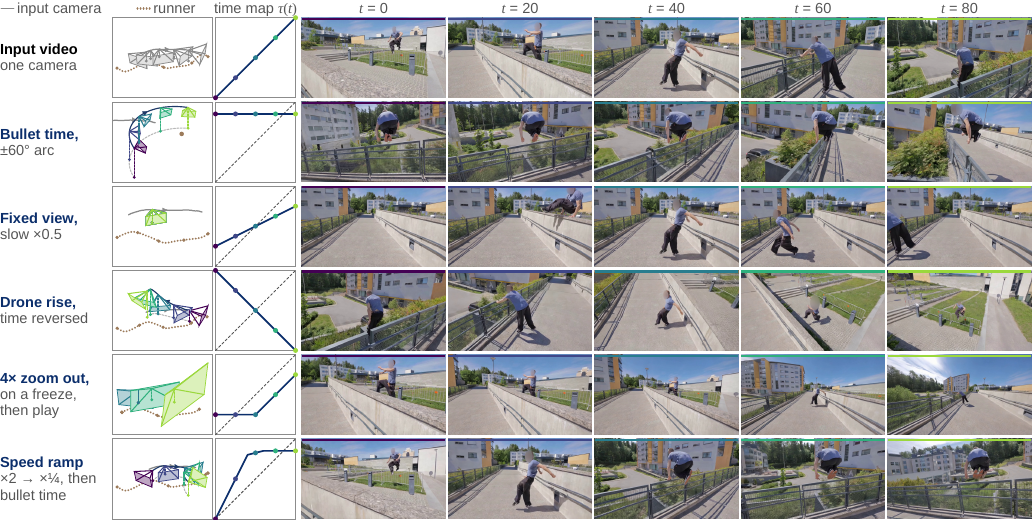}\\[-2pt]
\caption{\textbf{One input video, new camera paths at any instant.}
  Five reshoots of one monocular input video, each a single generation of Spacetimer.
  Each row shows the requested camera path (frustums at the frames shown) and time map (source frame $\tau$ at output frame $t$).
  Faces are blurred throughout the paper for privacy.}
\label{fig:teaser}
\end{center}
\vspace{0.6em}
}]

\begin{abstract}
Video models can reshoot a video along a new camera path, but each output frame still shows the same instant as its input frame.
We introduce Spacetimer, which follows a new camera path and a time map (the source instant each output frame shows), enabling bullet time, slow motion, reversal and other video effects.
Training it needs videos of the same scene from another camera at other instants, which a monocular video cannot provide.
We create them from ordinary monocular videos: two moving crops act as synchronized cameras, and reading one crop at other instants gives real-footage examples.
Smaller-scale multi-view video, re-indexed in time the same way, adds parallax.
The model gets no explicit camera or time inputs: an anchor video of the requested frames sets the time, and its token positions, computed from estimated depth, set the camera.
On held-out synthetic and real multi-view ground truth, Spacetimer matches or exceeds every published method.
Without retraining, it converts video to stereo better than all compared methods, and stabilizes handheld video with less jitter than full-frame stabilizers.
\end{abstract}
\section{Introduction}
\label{sec:intro}

Bullet time freezes a moment while the camera rotates around it; a replay slows a jump while the camera dollies past; an effect reverses a splash and lets the action resume.
Each of these shots controls camera and time at once.
Video models can now reshoot a video along a new camera path~\cite{bai2025recammaster,yu2025trajectorycrafter,paliwal2026reshoot}, but time still runs as recorded.
We ask for both from one monocular video: a new camera path and a \emph{time map} $\tau(t)$, the source instant that output frame $t$ shows (examples in \cref{fig:teaser}).

The main obstacle is supervision.
A monocular video shows each instant from a single viewpoint, and capturing more viewpoints takes synchronized camera rigs.
The closest space-time models, SpaceTimePilot~\cite{huang2026spacetimepilot} and BulletTime~\cite{wang2026bullettime}, therefore learn only from synthetic renderings, so their camera and time encodings inherit the synthetic-to-real gap.
Methods built on a 4D reconstruction~\cite{yang2026neoverse} interpolate it in time and inherit its artifacts.
Retiming the video with the time map first and then reshooting it with a camera-only model breaks under frozen time: the camera-only model sees only the frames the time map keeps (in a freeze, a single one), so it must invent what other frames show (as in \cref{fig:timemapcmp}).

\begin{figure*}[t]
\centering
\includegraphics[width=\textwidth]{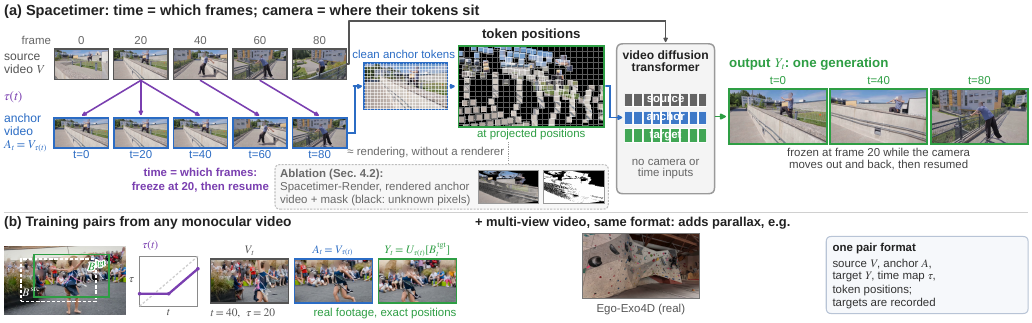}
\caption{\textbf{Overview.}
(a) The time map $\tau(t)$ picks the source frames of the anchor video $A_t=V_{\tau(t)}$ (here: freeze, then resume); depth and the requested camera place each anchor token where its content lands, leaving holes elsewhere.
(b) Two moving crops of one monocular video act as synchronized cameras: reading the target crop at frames $\tau(t)$ gives real target footage with exact token positions; multi-view video adds parallax that monocular crops lack.}
\label{fig:recipe}
\end{figure*}

Our key insight is that two moving crops of one monocular video behave like two synchronized cameras~\cite{paliwal2026reshoot}, so re-indexing one crop in time gives exact space-time supervision from ordinary videos.
Reading the target crop at frames $\tau(t)$ instead of $t$ turns any video into a space-time pair with a real-footage target and exact correspondences, for any of our time maps, without 4D capture or rendering (\cref{fig:recipe}b).
These crops carry no parallax, so we train on them together with multi-view video, re-indexed in time in the same way~(\cref{tab:data}).
Trained on monocular crops alone, the model is less accurate on every ground-truth benchmark because it has no knowledge of parallax.
Without monocular crops, it is less accurate on real videos (\cref{sec:ablations}) because of a domain gap and the shortage of multi-view training data.

We introduce Spacetimer, a video model, trained on these pairs, that receives the request as an anchor video.
For each output frame $t$, the anchor video shows source frame $\tau(t)$, and each of its tokens sits at the rotary position~\cite{su2024roformer,wang2024qwen2vl} where its content lands in the target view: frame choice sets the time, and token positions set the camera.
Crop pairs and multi-view video both yield such anchor videos and token positions, so one model trains on both without explicit camera or time inputs.
Correspondence positional encodings~\cite{bai2026pefield,bai2026pefield4d,xu2026ucm} place tokens this way from estimated depth; we extend them to time maps and train with exact positions from crop pairs.
Prior space-time work reports only synthetic ground truth or reference-free scores~\cite{huang2026spacetimepilot,wang2026bullettime}; we also test on held-out real multi-view ground truth.

\noindent Our contributions are:
\begin{itemize}
\item \textbf{Space-time supervision from re-indexed views.}
Re-indexing synchronized views in time gives space-time pairs: crop pairs turn any video into pairs with real-footage targets and exact token positions, and multi-view video adds parallax (\cref{sec:pairs}).
\item \textbf{Space-time token anchoring.}
An anchor video placed by token positions sets time and camera without rendering or explicit camera and time inputs.
Compared with rendering the anchor video into the target view (render anchoring), it is on par on standard benchmarks, more robust to noisy and estimated depth (\cref{sec:ablations}), and requires no rendering.
\item \textbf{State-of-the-art results.}
Spacetimer matches or exceeds every published method on held-out synthetic and real multi-view ground truth, and outperforms all published results on DyCheck and on SpaceTimePilot's benchmark under the same protocols.
Without retraining, it also stabilizes video and converts it to stereo (\cref{sec:exp}).
\end{itemize}
\section{Related Work}
\label{sec:related}

\paragraph{Camera control and reshooting.}
Video diffusion models control the camera through pose matrices~\cite{wang2024motionctrl}, Plücker embeddings~\cite{he2025cameractrl,bahmani2025ac3d,zhou2025seva}, point-cloud renderings~\cite{yu2024viewcrafter,ren2025gen3c} or attention along pixel trajectories~\cite{xiao2025trajattn}.
Reshooting re-renders a recorded video along a new camera path, conditioned on camera parameters and trained on synchronized multi-camera video~\cite{vanhoorick2024gcd,bai2025recammaster,park2026redirector}, optionally with monocular and static multi-view video~\cite{vanhoorick2026anyview}, or warps latents with the target rotation~\cite{kim2026infcam}.
Render-anchored methods complete or follow a rendering of a 4D point cloud or mesh~\cite{zhang2025recapture,yu2025trajectorycrafter,chen2026depthdirector,hu2025ex4d,lin2026vista4d,mao2026manifold4d,liu2026mocam,yin2026camdirector} or condition on 4D reconstructions or their latents~\cite{lan2026holo4d,xie2026lavr}.
Others learn from monocular video, with masked or simulated anchors~\cite{wang2026epic,hu2025ex4d,xu2026ucm,yang2026neoverse}, self-supervised inpainting~\cite{chen2025cognvs}, correspondence guidance~\cite{cai2026scaling4d} or, closest to our supervision, crop pairs anchored by a forward-warped frame, plus synthetic multi-view pairs~\cite{paliwal2026reshoot}.
We instead re-index such crop pairs in time and pass correspondence only as token positions.

\paragraph{Space-time control.}
CAT4D~\cite{wu2025cat4d} and 4DiM~\cite{watson2025fourdim} generate views at any pose and time from explicit inputs, BTimer~\cite{liang2024btimer} and BulletGen~\cite{rozumnyi2026bulletgen} use bullet time for 4D reconstruction, and others generate synchronized view--time grids~\cite{wang2025fourrealvideov2,yao2025sv4d2,park2025zero4d}.
SpaceTimePilot~\cite{huang2026spacetimepilot} and BulletTime~\cite{wang2026bullettime} re-render a video from camera matrices and time encodings learned on synthetic renderings, OmniView~\cite{fan2025omniview} from Plücker rays and temporal positions; SpaceTimePilot's time re-indexing of multi-view frames is closest to our pairs.
Reconstruct-then-render methods retime a 4D scene optimized per video~\cite{li2021nsff,attal2021torf,li2023dynibar,attal2023hyperreel,wu2024fourdgs,wang2025shapeofmotion,lei2025mosca}, possibly with video diffusion~\cite{nazarczuk2025vidar,zhu2026worldfrommotion}, and need accurate cameras and depth~\cite{li2025megasam}.
Since they rely on multi-view cues that casual monocular videos rarely contain~\cite{gao2022dycheck}, we compare only with feed-forward models, such as NeoVerse~\cite{yang2026neoverse}.
Frame interpolation~\cite{niklaus2020softsplat,reda2022film,huang2022rife}, camera--scene motion decoupling~\cite{sun2025dimensionx} and playback speed~\cite{wu2026seeingfastslow} each concern one aspect of time; concurrent work retimes objects and camera separately from explicit space-time correspondences~\cite{corrretime2026}, retimes whole scenes~\cite{zhang2026fourlc,fl4n2026,song2026worldinworld} or edits speed and dynamics~\cite{timeeditable2026,yuan2026reimagine}.
Our crop targets are real footage; the anchor video sets the time without camera matrices, rays, time encodings or 4D reconstruction.

\paragraph{Positions for geometry and correspondence.}
Camera encodings in attention pass camera parameters to multi-view transformers~\cite{miyato2024gta,li2025prope,wu2026rayrope} and camera-controlled video models~\cite{li2026rerope,jin2026crepe,park2026redirector}, as do BulletTime's 4D rotary positions.
Correspondence encodings instead give clean source tokens the positions of their projections in the target view~\cite{bai2026pefield,bai2026pefield4d,xu2026ucm}, and other work sets rotary positions for appended, warped or flow-shifted tokens~\cite{sierpinskicam2026,wang2026warpashistory,gokmen2025ropecraft}.
We extend such positions to time maps through the anchor video.
\section{Spacetimer}
\label{sec:method}
Let $V=(V_0,\dots,V_{T-1})$ be a source video.
A space-time request has two parts: a time map $\tau:\{0,\dots,T-1\} \to [0, T\!-\!1]$ and relative camera poses $(\Delta_t)_t$.
Output frame $Y_t$ should show the scene at source time $\tau(t)$, seen from the source camera at that instant, moved by the relative pose $\Delta_t$.
For example, $\tau(t)=t$ is plain reshooting, $\tau(t)=T\!-\!1\!-\!t$ plays the video backward, $\tau(t)=t_0$ freezes instant $t_0$ (bullet time if the camera moves), and $\Delta_t=\mathrm{id}$ only retimes the video; we call $(V_{\tau(t)})_t$ the \emph{retimed video}.
With $\tau(t)=t$, a fixed sideways camera offset makes Spacetimer fill the disocclusions of the input view forward-warped to the other eye, giving a stereo pair, and a smoothed camera rotation stabilizes the video (\cref{sec:apps}).

\subsection{Token anchoring}
\label{sec:conditioning}
The network receives three inputs: the source video, the retimed video placed in the target view as an anchor video (\cref{fig:recipe}a) and a caption of the source video.
It never receives camera matrices, intrinsics, rays, timestamps or time embeddings.
We build on Cosmos~3~\cite{nvidia2026cosmosthree}, a latent video diffusion transformer that processes several videos (\emph{items}) in one sequence with full self-attention: here, the noisy target and the clean source and anchor videos.
After the VAE, each video of $T=81$ frames at 832$\times$480 becomes 21 latent frames of 15$\times$26 tokens, each covering 32$\times$32 pixels.
Every token carries a rotary position for its latent frame, row and column.

\paragraph{Why two conditioning videos?}
Moving the source tokens to where their content lands would handle the camera, but not time.
A freeze shows one source frame at many output times, each from a different camera, while other time maps skip frames.
A source token would thus need a varying number of target positions.
We therefore use the retimed video as an anchor video, $A_t=V_{\tau(t)}$, and move its tokens instead.
The time map decides \emph{which} frames the anchor video shows, and the camera path decides \emph{where} their tokens go.
The source video keeps its natural positions, so the model can still use content visible only at other moments.
Without it, accuracy drops on five of the ten benchmarks in \cref{tab:recipeabl}.

\paragraph{Positions from correspondences.}
Each anchor-video token $i$ in latent frame $k$ keeps its features; only its spatial position $\mathbf{p}_{k,i}$ (row and column) changes, to where its content lands in latent frame $k$ of the target:
\begin{equation}
\mathbf{p}_{k,i}=\begin{cases}(\phi_k(\mathbf{u}_i)-16)/32, & \text{$i$ visible at $k$,}\\ (-1000,\,-1000), & \text{otherwise,}\end{cases}
\label{eq:anchor}
\end{equation}
where $\phi_k$ maps anchor pixels to their projections in latent frame $k$ of the target and $\mathbf{u}_i$ is the token center in pixels, so a token that does not move keeps its integer grid position.
Positions can be fractional.
Temporal positions and all positions of the source and target items stay as in the base model, so only the anchor's spatial positions are new, which eases fine-tuning.
Given depth and cameras, $\phi_k$ lifts each token to 3D, moves it by $\Delta_k$ and projects it into the target; for crop pairs, $\phi_k$ is an exact image shift (\cref{eq:cropmap}).
The target camera may also zoom (\cref{fig:teaser}), since its intrinsics are used only in this projection.
A token is visible if it lands inside the target frame and no nearer token lands in the same cell.
Invisible tokens are not dropped but placed far outside the token grid, so attention can still use their content although their positions match no target location.
Because positions act only through their differences, anchor tokens end up close to the target tokens where their content lands, and training teaches the model to attend to them.
The network therefore sees the camera only as positions, with no learned camera embedding.

\paragraph{Relation to prior conditioning.}
Correspondence positional encodings~\cite{bai2026pefield,bai2026pefield4d,xu2026ucm} also place reference tokens at their projections in the target view, but they rely on estimated geometry, do not retime and, for video, let each target frame attend only to the tokens warped into it.
Our anchor video handles time maps, keeps all items under full self-attention and gets exact labels from crop pairs.
Prior reshooting work~\cite{paliwal2026reshoot,yu2025trajectorycrafter} instead uses \emph{render anchoring}: each anchor frame is rendered into the target camera, and the model is conditioned on this rendering.
It enters along channels~\cite{paliwal2026reshoot} or, in our variant Spacetimer-Render (\cref{fig:recipe}a, inset), as two extra items (rendered frames and masks), four videos in total instead of our three.
Render anchoring needs no camera or time inputs either, so our space-time pairs can train both; \cref{sec:ablations} compares them.
The two use geometry differently: a rendering commits to warped pixels, whereas token anchoring moves tokens and leaves their content intact.

\subsection{Space-time pairs}
\label{sec:pairs}
Token anchoring needs training pairs with exact targets and known correspondences, for arbitrary time maps and camera paths.
Synchronized views of a scene provide both, and two crops of one monocular video are such views.
All training datasets therefore share one pair format: source, anchor and target videos of $T$ frames, a caption, the time map, the cameras and per-token positions.
Given synchronized views $U^c$, a source camera $a$ and a target camera $b(t)$, a pair is
\begin{equation}
V_t = U^a_t \text{,} \qquad
A_t = U^a_{\tau(t)} \text{,} \qquad
Y_t = U^{b(t)}_{\tau(t)} \text{.}
\label{eq:pairformat}
\end{equation}
The model sees camera $a$ in natural time and must generate camera $b(t)$ at the remapped times.
The anchor frame $A_t$ shows the same instant as $Y_t$, but from camera $a$, so the two differ only in the camera.
All time maps index recorded or rendered frames; no target frame is interpolated.

\paragraph{Crop pairs from monocular video.}
Let $U$ be one of \R{r0003} licensed stock videos at full resolution, and let $U_t[B]$ be frame $t$ cropped to the box $B$ and resized to the model resolution.
Two smooth random-walk crop paths through one video act as a pair of synchronized virtual cameras~\cite{paliwal2026reshoot} (\cref{fig:recipe}b).
We use them as the cameras of \cref{eq:pairformat}, $U^a_t=U_t[\Bsrc_t]$ and $U^b_t=U_t[\Btgt_t]$, but read the target crop at the remapped times: $Y_t=U_{\tau(t)}[\Btgt_t]$ and $A_t=U_{\tau(t)}[\Bsrc_{\tau(t)}]$.
Every target pixel is then real footage, for any time map that indexes frames of $U$: freezes (bullet time when the crop moves), reversal, speed-up and the others in \cref{tab:data}.
For slow motion by $\times\frac12$, the source shows every second frame of $U$, while the target and anchor show every frame, so $\tau$ takes fractional values in source frames.

Because both crops look at the same frame $U_{\tau(t)}$, an anchor pixel at crop position $\mathbf{x}$ appears in the target at
\begin{equation}
\mathbf{x}+\rho\,\big(\mathbf{o}(\Bsrc_{\tau(t)})-\mathbf{o}(\Btgt_t)\big)\text{,}
\label{eq:cropmap}
\end{equation}
where $\mathbf{o}(\cdot)$ is the box origin in the full frame and $\rho$ the scale from crop to model resolution (both boxes have the same fixed size).
This shift is exactly the correspondence $\phi_k$ of \cref{eq:anchor}, evaluated per latent frame, so crop pairs give exact position labels without depth or tracking.
They teach the time map and camera motion in the image plane, \ie shifts without zoom, but no parallax.

\paragraph{Multi-view pairs.}
\label{sec:recipe}
Synchronized multi-view datasets (\cref{tab:data}) add what crop pairs lack, again with exact targets: parallax and large viewpoint changes, in which much of the anchor frame leaves the target view.
We use the best available depth: exact depth on Syn4D, otherwise estimated depth, \eg from VGGT-$\Omega$~\cite{wang2026vggtomega}.

\begin{table}[t]
\renewcommand{\arraystretch}{0.85}%
\centering\footnotesize
\setlength{\tabcolsep}{1.4pt}
\caption{\textbf{Training datasets}.
We train on real and synthetic, monocular and multi-view data; only the multi-view data have parallax.
Batch: fixed share of every training batch.
Time maps: \smId~identity, \smFz~freeze, \smRv~reversal, \smPp~ping-pong, \smFr~freeze-then-resume, \smRf~resume-then-freeze, \smSl~slow motion, \smSp~speed-up.
MultiCamVideo clips are only $T$ frames long, too short for slow motion or speed-up.
}
\label{tab:data}
\begin{tabular*}{\linewidth}{@{\extracolsep{\fill}}lcclrr@{}}
\toprule
Dataset & Real & Parallax & Time maps & Pairs & Batch \\
\midrule
Monocular crops & \cmark & \xmark & \smAll & \R{r0004} & \R{r0005} \\
Syn4D~\cite{jiang2026syn4d} & \xmark & \cmark & \smAll & \R{r0006} & \R{r0007} \\
MultiCamVideo~\cite{bai2025recammaster} & \xmark & \cmark & \smSix & \R{r0008} & \R{r0009} \\
\egorow
\bottomrule
\end{tabular*}
\end{table}

\subsection{Training and inference}
\begin{table*}[t]
\renewcommand{\arraystretch}{0.85}%
\renewcommand{\copymark}{}%
\centering\footnotesize
\caption{\textbf{Evaluation on held-out multi-view scenes}.
(a)~\camtime~\cite{huang2026spacetimepilot}, (b)~Syn4D~\cite{jiang2026syn4d}, (c)~N3DV~\cite{li2022n3dv}, (d)~NVIDIA Dynamic Scenes~\cite{yoon2020nvidia} with a moving source camera, (e)~Ego-Exo4D~\cite{grauman2024egoexo4d}.
In all tables and figures, darker blue marks better values, the best value is bold, and $^{\diamond}$ marks methods given only the retimed input.
Request as: how the requested camera path and time map reach the method.
}
\label{tab:gt}\heatctx{tab:gt}
\setlength{\tabcolsep}{2.2pt}
\resizebox{\ifdim\width>\textwidth\textwidth\else\width\fi}{!}{%
\begin{tabular}{@{}llcccccccccccccE@{}}
\toprule
& & \multicolumn{6}{c}{Synthetic} & \multicolumn{8}{c}{Real} \\
\cmidrule(lr){3-8}\cmidrule(l){9-16}
& & \multicolumn{2}{c}{(a) \camtime frozen} & \multicolumn{2}{c}{(a) \camtime time maps} & \multicolumn{2}{c}{(b) Syn4D frozen} & \multicolumn{2}{c}{(c) N3DV frozen} & \multicolumn{2}{c}{(c) N3DV time maps} & \multicolumn{2}{c}{(d) NVIDIA moving cam.} & \multicolumn{2}{c}{(e) Ego-Exo4D frozen} \\
\cmidrule(lr){3-4}\cmidrule(lr){5-6}\cmidrule(lr){7-8}\cmidrule(lr){9-10}\cmidrule(lr){11-12}\cmidrule(lr){13-14}\cmidrule(l){15-16}
Method & Request as & PSNR$\uparrow$ & LPIPS$\downarrow$ & PSNR$\uparrow$ & LPIPS$\downarrow$ & PSNR$\uparrow$ & LPIPS$\downarrow$ & PSNR$\uparrow$ & LPIPS$\downarrow$ & PSNR$\uparrow$ & LPIPS$\downarrow$ & PSNR$\uparrow$ & LPIPS$\downarrow$ & PSNR$\uparrow$ & LPIPS$\downarrow$ \\
\midrule
Retimed video & N/A & \R{r0010} & \R{r0011} & \R{r0012} & \R{r0013} & \R{r0014} & \R{r0015} & \R{r0016} & \R{r0017} & \R{r0018} & \R{r0019} & N/A & N/A & \R{r0020} & \R{r0021} \\
Depth rendering & render & \R{r0022} & \R{r0023} & \R{r0024} & \R{r0025} & \R{r0026} & \R{r0027} & \R{r0028} & \R{r0029} & \R{r0030} & \R{r0031} & N/A & N/A & N/A & N/A \\
SpaceTimePilot~\cite{huang2026spacetimepilot} & camera + time & \R{r0032} & \R{r0033} & \R{r0034} & \R{r0035} & \R{r0036} & \R{r0037} & \R{r0038} & \R{r0039} & \R{r0040} & \R{r0041} & \R{r0042} & \R{r0043} & \R{r0044} & \R{r0045} \\
BulletTime~\cite{wang2026bullettime} & camera + time & \R{r0046} & \R{r0047} & \R{r0048} & \R{r0049} & \R{r0050} & \R{r0051} & \R{r0052} & \R{r0053} & \R{r0054} & \R{r0055} & \R{r0056} & \R{r0057} & \R{r0058} & \R{r0059} \\
InfCam$^{\diamond}$~\cite{kim2026infcam} & camera & \R{r0060} & \R{r0061} & \R{r0062} & \R{r0063} & \R{r0064} & \R{r0065} & \R{r0066} & \R{r0067} & \R{r0068} & \R{r0069} & \R{r0070} & \R{r0071} & \R{r0072} & \R{r0073} \\
EX-4D$^{\diamond}$~\cite{hu2025ex4d} & render & \R{r0074} & \R{r0075} & \R{r0076} & \R{r0077} & \R{r0078} & \R{r0079} & \R{r0080} & \R{r0081} & \R{r0082} & \R{r0083} & \R{r0084} & \R{r0085} & \R{r0086} & \R{r0087} \\
NeoVerse~\cite{yang2026neoverse} & render + camera & \R{r0088} & \R{r0089} & \R{r0090} & \R{r0091} & \R{r0092} & \R{r0093} & \R{r0094} & \R{r0095} & \R{r0096} & \R{r0097} & \R{r0098} & \R{r0099} & \R{r0100} & \R{r0101} \\
4LC~\cite{zhang2026fourlc} & camera + time & \R{r0102} & \R{r0103} & \R{r0104} & \R{r0105} & \R{r0106} & \R{r0107} & \R{r0108} & \R{r0109} & \R{r0110} & \R{r0111} & \R{r0112} & \R{r0113} & \R{r0114} & \R{r0115} \\
Holo4D$^{\diamond}$~\cite{lan2026holo4d} & 4D + camera & \R{r0116} & \R{r0117} & \R{r0118} & \R{r0119} & \R{r0120} & \R{r0121} & \R{r0122} & \R{r0123} & \R{r0124} & \R{r0125} & \R{r0126} & \R{r0127} & \R{r0128} & \R{r0129} \\
Reshoot-Anything$^{\diamond}$~\cite{paliwal2026reshoot} & render & \R{r0130} & \R{r0131} & \R{r0132} & \R{r0133} & \R{r0134} & \R{r0135} & \R{r0136} & \R{r0137} & \R{r0138} & \R{r0139} & \R{r0140} & \R{r0141} & \R{r0142} & \R{r0143} \\
\midrule
Spacetimer (ours) & token positions & \R{r0144} & \R{r0145} & \R{r0146} & \R{r0147} & \R{r0148} & \R{r0149} & \R{r0150} & \R{r0151} & \R{r0152} & \R{r0153} & \R{r0154} & \R{r0155} & \R{r0156} & \R{r0157} \\
Spacetimer-Nano (ours) & token positions & \R{r0158} & \R{r0159} & \R{r0160} & \R{r0161} & \R{r0162} & \R{r0163} & \R{r0164} & \R{r0165} & \R{r0166} & \R{r0167} & \R{r0168} & \R{r0169} & \R{r0170} & \R{r0171} \\
\bottomrule
\end{tabular}}
\end{table*}
\begin{figure*}[t]
\centering
\includegraphics[width=\textwidth]{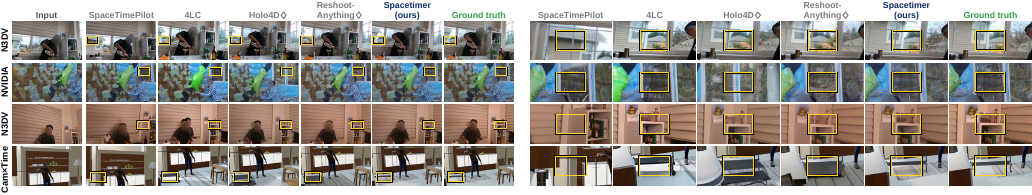}
\vspace{-1.5em}
\caption{\textbf{Spacetimer on held-out ground truth}: yellow boxes, enlarged on the right, mark where it improves over the best shown baseline.}
\label{fig:gt}

\end{figure*}
\label{sec:impl}
We fine-tune a Cosmos~3~\cite{nvidia2026cosmosthree} checkpoint with a flow-matching objective~\cite{lipman2023flowmatching,liu2023rectifiedflow} on the target tokens, without using its camera conditioning.
Positions are exact for crop pairs and Syn4D and estimated for the other multi-view datasets, so the model already sees imperfect positions during training, as it will at inference.
At inference, we build the anchor video from the time map and compute its positions (\cref{eq:anchor}) from the requested poses $\Delta_t$ and estimated depth.
This depth comes from one reconstruction of the source frames~\cite{wang2026vggtomega}, brought to metric scale by monocular metric depth~\cite{keetha2026mapanything} or, when the source camera moves with known poses, by a photometric fit between source frames.
No input depends on the target.
For fractional $\tau(t)$, the anchor shows real in-between frames in training, so at inference we interpolate the input with RIFE~\cite{huang2022rife} first (\cref{fig:teaser}).
\section{Experiments}
\label{sec:exp}

\paragraph{Models and implementation.}
We train Spacetimer on the Cosmos~3~\cite{nvidia2026cosmosthree} Super backbone (\R{r0172} parameters, \R{r0173} trainable), on all datasets of \cref{sec:recipe} for \R{r0174} steps with 40 clips per step on 80 GB300 GPUs (about \R{r0175}\,h).
Spacetimer-Nano uses the same recipe on the Nano backbone (\R{r0176} parameters, \R{r0177} trainable), trained for \R{r0178} steps on \R{r0179} (about \R{r0180}\,h); matched controls and most ablations use this size.
Sampling one 480p clip with 30 steps and classifier-free guidance (CFG)~\cite{ho2022cfg} at a guidance scale of 6 takes \R{r0181}\,s for Spacetimer on one B200 GPU and \R{r0182}\,s on eight with CFG and context parallelism, and \R{r0183}\,s and \R{r0184}\,s, respectively, for Spacetimer-Nano.

\paragraph{Benchmarks and metrics.}
We evaluate space-time reshooting against held-out multi-view ground truth, on SpaceTimePilot's protocol and on real DAVIS videos~\cite{ponttuset2017davis} (\cref{sec:spacetime}), and camera-only reshooting on established benchmarks (\cref{tab:dycmain,tab:v4dmain}).
Against ground truth, we use each benchmark's published protocol and scorer where one exists, and otherwise PSNR and LPIPS~\cite{zhang2018lpips} at a common 480p framing, masked to co-visible pixels (mPSNR and mLPIPS) where defined.
Because PSNR penalizes plausible content in regions the source never shows and rewards blur, we report LPIPS alongside it and, without ground truth, no-reference measures, defined where they are used.
Differences carry 95\% confidence intervals from a paired bootstrap clustered by scene, with each test case averaged over up to five sampling seeds (since many compared methods, including ours, are generative).
For ablations (\cref{tab:recipeabl}), the intervals also include the variation between three trainings of the base model; ``on par'' means not significantly different (95\% interval includes zero).

\paragraph{Baselines.}
Besides published numbers, we run released models: SpaceTimePilot~\cite{huang2026spacetimepilot}, BulletTime~\cite{wang2026bullettime} and 4LC~\cite{zhang2026fourlc} (camera and time inputs), NeoVerse~\cite{yang2026neoverse} and camera-only models.
Camera-only models cannot change time, so we give them only the retimed video (marked by $^{\diamond}$): Reshoot-Anything~\cite{paliwal2026reshoot}, Holo4D~\cite{lan2026holo4d}, Vista4D~\cite{lin2026vista4d}, TrajectoryCrafter~\cite{yu2025trajectorycrafter}, EX-4D~\cite{hu2025ex4d}, ReCamMaster~\cite{bai2025recammaster} and InfCam~\cite{kim2026infcam}; unlike ours, they never see the frames the time map skips.
Their generators have 1.3B to 14B active parameters, fewer than our models (\R{r0176} and \R{r0172}); Spacetimer-Nano, close in size to the largest baselines, also beats every baseline in \cref{tab:gt}, so our gains do not rest on model size.
We run each released model with its released code and weights on the same test cases as ours, and mark these runs ($^\dagger$) only in tables that also quote published numbers.

\subsection{Space-time reshooting}
\label{sec:spacetime}

\paragraph{Test sets.}
\camtime~\cite{huang2026spacetimepilot} renders every rig camera at every instant, so it has ground truth for any camera--time request.
Its \R{r0185} frozen-time test cases freeze source frame 40 while the camera moves to a rig camera up to \R{r0186} away, holds it and returns; its \R{r0187} time-map test cases follow the same paths with reversal, slow motion, freeze-then-resume, ping-pong and, as a control, the identity map.
Positions and renderings use one reconstruction of the source frames, brought to metric scale from the source frames alone unless noted.
On Syn4D~\cite{jiang2026syn4d} (\R{r0188} test cases), the source camera moves, and at a frozen instant the requested camera moves to a distant rig camera (\R{r0189}); we score frame 40, where it reaches that camera.

On the static real rig of N3DV~\cite{li2022n3dv}, the held-out camera is 5--21° from the source camera, and every method that uses depth gets a scale fitted to a third rig camera, never a target view.
N3DV has \R{r0190} frozen-time test cases on six scenes, scored at frame 40, and \R{r0191} time-map test cases that hold the held-out camera throughout.
On \camtime and N3DV, the time maps are reversal, slow motion by $\times$0.5, freeze-then-resume (frozen at a random source frame until a random output frame, then natural speed), ping-pong (forward then back, or back then forward, around a random turning frame) and the identity map as a control, in equal numbers.
NVIDIA Dynamic Scenes~\cite{yoon2020nvidia} has a moving source camera: its standard monocular video cycles through the 12 rig cameras; it gives \R{r0192} test cases of frozen instants seen from the 11 other rig cameras.
Ego-Exo4D gives \R{r0193} frozen-time test cases between static cameras of held-out recordings, and the ablations add the wider camera changes of AnyViewBench's Ego-Exo4D split~\cite{vanhoorick2026anyview}.

\paragraph{Held-out ground truth.}
Spacetimer and Spacetimer-Nano have better scores than every compared method in every column of \cref{tab:gt} (examples in \cref{fig:gt}), with Spacetimer-Nano slightly behind Spacetimer on most datasets.
On \camtime, Spacetimer is on average more accurate than every released baseline, in frozen time and on time maps.
In frozen time, its lead is significant against all of them except Holo4D; on time maps, the lead is significant against all other methods.
On Syn4D, Spacetimer is significantly more accurate than every released baseline at the held-out camera.
On N3DV, it is more accurate than Reshoot-Anything, the strongest baseline there, both at the held-out camera and on time maps.
With the moving source camera (\cref{tab:gt}d), where the input video passes through the target cameras only at other instants, Spacetimer is more accurate than Reshoot-Anything (\R{r0194}); every other released model trails by more, including those given the whole input.
On Ego-Exo4D (\cref{tab:gt}e), Spacetimer is on par with Reshoot-Anything in PSNR, with significantly lower LPIPS.

\begin{figure}[t]
\centering
\includegraphics[width=\columnwidth]{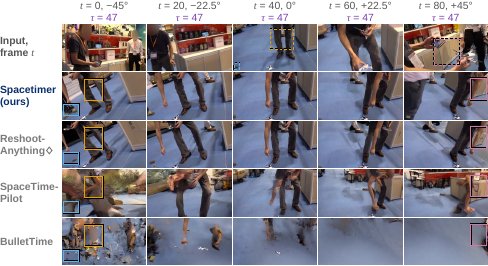}
\caption{\textbf{Bullet time on a real video} (DAVIS drone, frozen at frame 47).
Spacetimer sees the whole source video, Reshoot-Anything$^{\diamond}$~\cite{paliwal2026reshoot} only frame 47 (retimed video).
In the boxes, Spacetimer matches what other input frames show (dashed), whereas Reshoot-Anything$^{\diamond}$ invents content.}
\label{fig:timemapcmp}
\end{figure}

\begin{table}[t]
\renewcommand{\arraystretch}{0.85}%
\centering\footnotesize
\setlength{\tabcolsep}{0.994pt}
\caption{\textbf{Retiming on the \camtime protocol}~\cite{huang2026spacetimepilot}: the camera follows the source path while time is remapped (direction: forward and backward; speed: slow motion; bullet time).
$^{\dagger}$Our re-run.}
\label{tab:stpbenchmain}\heatctx{tab:stpbenchmain}
\begin{tabular}{@{}lcccccE@{}}
\toprule
 & \multicolumn{2}{c}{Direction} & \multicolumn{2}{c}{Speed} & \multicolumn{2}{c}{Bullet time} \\
\cmidrule(lr){2-3}\cmidrule(lr){4-5}\cmidrule(l){6-7}
Method & PSNR$\uparrow$ & LPIPS$\downarrow$ & PSNR$\uparrow$ & LPIPS$\downarrow$ & PSNR$\uparrow$ & LPIPS$\downarrow$ \\
\midrule
Retimed video & \R{r0195} & \R{r0196} & \R{r0197} & \R{r0198} & \R{r0199} & \R{r0200} \\
TrajectoryCrafter$^{\diamond}$~\cite{yu2025trajectorycrafter} & \R{r0201} & \R{r0202} & \R{r0203} & \R{r0204} & \R{r0205} & \R{r0206} \\
ReCamMaster~\cite{bai2025recammaster,huang2026spacetimepilot} & \R{r0207} & \R{r0208} & \R{r0209} & \R{r0210} & \R{r0211} & \R{r0212} \\
SpaceTimePilot~\cite{huang2026spacetimepilot} & \R{r0213} & \R{r0214} & \R{r0215} & \R{r0216} & \R{r0217} & \R{r0218} \\
SpaceTimePilot$^{\dagger}$~\cite{huang2026spacetimepilot} & \R{r0219} & \R{r0220} & \R{r0221} & \R{r0222} & \R{r0223} & \R{r0224} \\
\midrule
Spacetimer (ours) & \R{r0225} & \R{r0226} & \R{r0227} & \R{r0228} & \R{r0229} & \R{r0230} \\
Spacetimer-Nano (ours) & \R{r0231} & \R{r0232} & \R{r0233} & \R{r0234} & \R{r0235} & \R{r0236} \\
\bottomrule
\end{tabular}
\end{table}
\paragraph{Retiming.}
On SpaceTimePilot's own \camtime protocol~\cite{huang2026spacetimepilot}, which retimes 32 held-out scenes under the source cameras, Spacetimer leads SpaceTimePilot and every published row in every column of \cref{tab:stpbenchmain}.
The retimed video, which only repeats source frames, already beats several baselines in PSNR on \camtime (\cref{tab:gt}a) and in direction PSNR on SpaceTimePilot's protocol (\cref{tab:stpbenchmain}), so pixel metrics reward staying near the input view.
First interpolating the input with RIFE~\cite{huang2022rife} removes the steps that slow motion beyond the source frame rate otherwise shows.

\paragraph{Real videos.}
\label{sec:wild}
\Cref{fig:timemapcmp} shows bullet time on a real video.
For a quantitative test on real videos, we use \R{r0237} DAVIS videos, which have no ground truth for new viewpoints.
The requested camera starts and ends at the source pose (frames 0 and 80) and orbits by $\pm$30° in between, so at these two frames the correct output is source frame $\tau(t)$.
There, the \emph{time margin} measures how much closer, in PSNR, the output is to source frame $\tau(t)$ than to source frame $t$, which a model that ignores the time map would show.
It reflects how clearly a model shows the requested instant, not image quality, which the ground-truth benchmarks measure.
The seven time maps are freezes at frames 10, 40 and 70, slow motion by $\times$0.5, reversal, freeze-then-resume ($\tau(t)=20$ up to $t=40$, then $t-20$) and ping-pong ($\tau(t)=20+\min(t,80-t)$).
Across the seven time maps, Spacetimer's time margin is \R{r0238} to \R{r0239}\,dB, larger than that of every released model with time inputs, whose margins reach at most \R{r0240}\,dB (\cref{tab:recipeabl} gives the mean over the maps for ablations).

\begin{table}[t]
\renewcommand{\arraystretch}{0.85}%
\centering\footnotesize
\setlength{\tabcolsep}{3pt}
\caption{\textbf{DyCheck iPhone}~\cite{gao2022dycheck} (held-out static cameras, $\tau=\mathrm{id}$), with Holo4D's benchmark split and scorer.
Right: methods re-run with MapAnything~\cite{keetha2026mapanything} depth at the source-only scale.
$^{\dagger}$Our re-run.}
\label{tab:dycmain}\heatctx{tab:dycmain}
\resizebox{\ifdim\width>\linewidth\linewidth\else\width\fi}{!}{%
\begin{tabular}{@{}lcccccccE@{}}
\toprule
 & \multicolumn{6}{c}{VGGT-$\Omega$ depth (Holo4D's protocol)} & \multicolumn{2}{c}{MapAnything depth} \\
\cmidrule(lr){2-7}\cmidrule(l){8-9}
Method & mLPIPS$\downarrow$ & LPIPS$\downarrow$ & mSSIM$\uparrow$ & SSIM$\uparrow$ & mPSNR$\uparrow$ & PSNR$\uparrow$ & mLPIPS$\downarrow$ & mPSNR$\uparrow$ \\
\midrule
ReCamMaster~\cite{bai2025recammaster} & \R{r0241} & \R{r0242} & \R{r0243} & \R{r0244} & \R{r0245} & \R{r0246} & \R{r0247} & \R{r0248} \\
TrajectoryCrafter~\cite{yu2025trajectorycrafter} & \R{r0249} & \R{r0250} & \R{r0251} & \R{r0252} & \R{r0253} & \R{r0254} & \R{r0255} & \R{r0256} \\
Vista4D~\cite{lin2026vista4d} & \R{r0257} & \R{r0258} & \R{r0259} & \R{r0260} & \R{r0261} & \R{r0262} & \R{r0263} & \R{r0264} \\
Holo4D, 4RC~\cite{lan2026holo4d} & \R{r0265} & \R{r0266} & \R{r0267} & \R{r0268} & \R{r0269} & \R{r0270} & \R{r0271} & \R{r0272} \\
NeoVerse$^{\dagger}$~\cite{yang2026neoverse} & \R{r0273} & \R{r0274} & \R{r0275} & \R{r0276} & \R{r0277} & \R{r0278} & \R{r0279} & \R{r0280} \\
EX-4D~\cite{hu2025ex4d} & \R{r0281} & \R{r0282} & \R{r0283} & \R{r0284} & \R{r0285} & \R{r0286} & \R{r0287} & \R{r0288} \\
Holo4D, VGGT-$\Omega$~\cite{lan2026holo4d} & \R{r0289} & \R{r0290} & \R{r0291} & \R{r0292} & \R{r0293} & \R{r0294} & \R{r0295} & \R{r0296} \\
\midrule
Spacetimer & \R{r0297} & \R{r0298} & \R{r0299} & \R{r0300} & \R{r0301} & \R{r0302} & \R{r0303} & \R{r0304} \\
Spacetimer-Nano & \R{r0305} & \R{r0306} & \R{r0307} & \R{r0308} & \R{r0309} & \R{r0310} & \R{r0311} & \R{r0312} \\
Spacetimer-Render & \R{r0313} & \R{r0314} & \R{r0315} & \R{r0316} & \R{r0317} & \R{r0318} & \R{r0319} & \R{r0320} \\
\bottomrule
\end{tabular}}
\end{table}

\begin{table}[t]
\renewcommand{\arraystretch}{0.85}%
\centering\footnotesize
\setlength{\tabcolsep}{7.36pt}
\caption{\textbf{Vista4D-Eval}~\cite{lin2026vista4d}: camera accuracy of the output with $\pi^3$~\cite{wang2025pi3} after a similarity fit (rotation error in degrees, squared translation error) and VGGT-$\Omega$ (absolute trajectory error $\times10^2$), and VBench~\cite{huang2024vbench} imaging quality.
The other methods receive the target cameras; ours only positions from the benchmark's reconstruction.
$^{\dagger}$Our re-run.}
\label{tab:v4dmain}\heatctx{tab:v4dmain}
\scriptsize
\begin{tabular}{@{}lcccE@{}}
\toprule
Method & \shortstack{Rotation\\error$\downarrow$} & \shortstack{Translation\\error$\downarrow$} & \shortstack{Trajectory\\error$\downarrow$} & \shortstack{Imaging\\quality$\uparrow$} \\
\midrule
Holo4D, 4RC$^{\dagger}$~\cite{lan2026holo4d} & \R{r0321} & \R{r0322} & \R{r0323} & \R{r0324} \\
Holo4D, VGGT-$\Omega^{\dagger}$~\cite{lan2026holo4d} & \R{r0325} & \R{r0326} & \R{r0327} & \R{r0328} \\
Vista4D~\cite{lin2026vista4d} & \R{r0329} & \R{r0330} & \R{r0331} & \R{r0332} \\
\midrule
Spacetimer (ours) & \R{r0333} & \R{r0334} & \R{r0335} & \R{r0336} \\
Spacetimer-Nano (ours) & \R{r0337} & \R{r0338} & \R{r0339} & \R{r0340} \\
\bottomrule
\end{tabular}
\end{table}
\paragraph{Reshooting without retiming.}
With the identity time map, reshooting changes only the camera; we evaluate this case on established benchmarks (\cref{tab:dycmain,tab:v4dmain}), quoting published numbers only under the same protocol and code unless marked.
On DyCheck under Holo4D's protocol~\cite{lan2026holo4d}, Spacetimer is more accurate than every baseline in \cref{tab:dycmain} in all six metrics.
With per-frame MapAnything depth, Spacetimer still has the lowest mLPIPS of the depth-using methods (\cref{tab:dycmain}, right).
Vista4D-Eval~\cite{lin2026vista4d} tests how closely the output follows the requested camera on 110 test cases: it estimates the cameras of each output video, compares them with the requested ones (rotation, translation and trajectory error) and rates imaging quality with VBench~\cite{huang2024vbench}.
The other methods receive the requested cameras directly, whereas Spacetimer gets only token positions computed from the benchmark's reconstruction.
Still, it follows the requested cameras more closely than Vista4D and Holo4D in all three errors (rotation error \R{r0333}° against \R{r0329}° for Vista4D), at slightly better imaging quality, and so does Spacetimer-Nano.
Manifold4D~\cite{mao2026manifold4d} uses its own protocol (reconstruction, translation error, test set) and has not released outputs, so it is not scored here.
\subsection{Ablations}
\label{sec:ablations}
\begin{table*}[t]
\centering\renewcommand{\copymark}{}\renewcommand{\vmark}{}\footnotesize
\caption{\textbf{Ablations of our recipe}, in blocks of one model size and training length.
Each shaded row gives absolute values, the rows below it the change against it in \%; green / red: significantly better / worse, counting the variation between trainings; $\approx$: not significant.
}
\label{tab:recipeabl}
\setlength{\tabcolsep}{2.2pt}\renewcommand{\arraystretch}{0.85}
\resizebox{\ifdim\width>\textwidth\textwidth\else\width\fi}{!}{%
\begin{tabular}{@{}BcccccccccE@{}}
\toprule
 & \multicolumn{3}{c}{Synthetic ground truth} & \multicolumn{5}{c}{Real ground truth} & \multicolumn{2}{c}{Real videos, no ground truth} \\
\cmidrule(lr){2-4}\cmidrule(lr){5-9}\cmidrule(lr){10-11}
Variant (LPIPS$\downarrow$, \% change) & \shortstack{\camtime\\frozen} & \shortstack{\camtime\\time maps} & \shortstack{Syn4D\\frozen} & Ego-Exo4D & N3DV & \shortstack{NVIDIA\\moving cam.} & \shortstack{AnyView-\\Bench} & \shortstack{DyCheck\\(est.~depth)} & \shortstack{Vista4D-Eval\\(rot.~err.)} & \shortstack{DAVIS (time\\margin$\uparrow$)} \\
\midrule
\rowcolor{gray!12} \textbf{Nano, 5k steps}, token anchoring (base; mean over 3 runs) & \R{r0341} & \R{r0342} & \R{r0343} & \R{r0344} & \R{r0345} & \R{r0346} & \R{r0347} & $0.419$ & \R{r0348}° & \R{r0349} \\
\quad \emph{Training length:} 20k steps (Spacetimer-Nano) & \R{r0350} & \R{r0351} & \R{r0352} & \R{r0353} & \R{r0354} & \R{r0355} & \R{r0356} & \R{r0357} & \R{r0358} & \R{r0359} \\
\quad \emph{Model size:} Super size, 5k steps & \R{r0360} & \R{r0361} & \R{r0362} & \R{r0363} & \R{r0364} & \R{r0365} & \R{r0366} & \R{r0367} & \R{r0368} & \R{r0369} \\
\quad \emph{Data:} monocular crops only & \R{r0370} & \R{r0371} & \R{r0372} & \R{r0373} & \R{r0374} & \R{r0375} & \R{r0376} & \R{r0377} & \R{r0378} & \R{r0379} \\
\quad without monocular crops & \R{r0380} & \R{r0381} & \R{r0382} & \R{r0383} & \R{r0384} & \R{r0385} & \R{r0386} & \R{r0387} & \R{r0388} & \R{r0389} \\
\quad without Ego-Exo4D & \R{r0390} & \R{r0391} & \R{r0392} & \R{r0393} & \R{r0394} & \R{r0395} & \R{r0396} & \R{r0397} & \R{r0398} & \R{r0399} \\
\quad \emph{Correspondences:} multi-view positions from monocular depth & \R{r0400} & \R{r0401} & \R{r0402} & \R{r0403} & \R{r0404} & \R{r0405} & \R{r0406} & \R{r0407} & \R{r0408} & \R{r0409} \\
\quad tracker labels from one repeated frame, as in Reshoot-Anything~\cite{paliwal2026reshoot} & \R{r0410} & \R{r0411} & \R{r0412} & \R{r0413} & \R{r0414} & \R{r0415} & \R{r0416} & \R{r0417} & \R{r0418} & \R{r0419} \\
\quad \emph{Time supervision:} identity time maps only & \R{r0420} & \R{r0421} & \R{r0422} & \R{r0423} & \R{r0424} & \R{r0425} & \R{r0426} & \R{r0427} & \R{r0428} & \R{r0429} \\
\quad identity time maps only, given only the retimed input & \R{r0430} & \R{r0431} & \R{r0432} & \R{r0433} & \R{r0434} & \R{r0435} & \R{r0436} & \R{r0437} & \R{r0438} & \R{r0439} \\
\quad without the source video (anchor video only) & \R{r0440} & \R{r0441} & \R{r0442} & \R{r0443} & \R{r0444} & \R{r0445} & \R{r0446} & \R{r0447} & \R{r0448} & \R{r0449} \\
\quad render anchoring (needs a renderer) & \R{r0450} & \R{r0451} & \R{r0452} & \R{r0453} & \R{r0454} & \R{r0455} & \R{r0456} & \R{r0457} & \R{r0458} & \R{r0459} \\
\midrule
\rowcolor{gray!12} \textbf{Nano, 20k steps}, token anchoring (Spacetimer-Nano) & \R{r0460} & \R{r0461} & \R{r0462} & \R{r0463} & \R{r0464} & \R{r0465} & \R{r0466} & $0.391$ & \R{r0467}° & \R{r0468} \\
\quad Super size, 20k steps (Spacetimer) & \R{r0469} & \R{r0470} & \R{r0471} & \R{r0472} & \R{r0473} & \R{r0474} & \R{r0475} & \R{r0476} & \R{r0477} & \R{r0478} \\
\quad render anchoring (Spacetimer-Render-Nano; needs a renderer) & \R{r0479} & \R{r0480} & \R{r0481} & \R{r0482} & \R{r0483} & \R{r0484} & \R{r0485} & \R{r0486} & \R{r0487} & \R{r0488} \\
\midrule
\rowcolor{gray!12} \textbf{Super, 10k steps}, token anchoring & \R{r0489} & \R{r0490} & \R{r0491} & \R{r0492} & \R{r0493} & \R{r0494} & \R{r0495} & $0.367$ & \R{r0496}° & \R{r0497} \\
\quad 20k steps (Spacetimer) & \R{r0498} & \R{r0499} & \R{r0500} & \R{r0501} & \R{r0502} & \R{r0503} & \R{r0504} & \R{r0505} & \R{r0506} & \R{r0507} \\
\quad render anchoring (Spacetimer-Render; needs a renderer) & \R{r0508} & \R{r0509} & \R{r0510} & \R{r0511} & \R{r0512} & \R{r0513} & \R{r0514} & \R{r0515} & \R{r0516} & \R{r0517} \\
\bottomrule
\end{tabular}}
\end{table*}
\begin{figure}[t]
\centering
\includegraphics[width=\columnwidth]{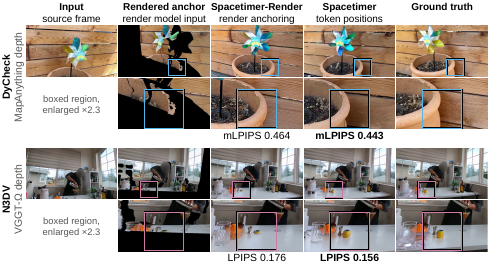}
\caption{\textbf{Spacetimer recovers from reconstruction errors that Spacetimer-Render copies.}
Both models receive the same reconstruction, Spacetimer as token positions and Spacetimer-Render as a rendered anchor.
Where the rendered anchor misplaces the pot rim and the yellow cup on the counter, Spacetimer matches the ground truth, whereas Spacetimer-Render follows the anchor.}
\label{fig:warpfail}
\end{figure}

\begin{figure}[t]
\centering
\includegraphics[width=\columnwidth]{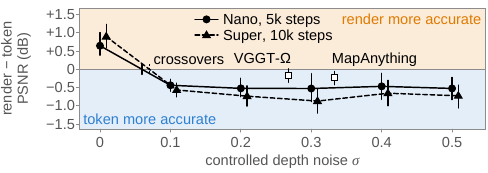}
\caption{\textbf{Token positions are more robust to depth error}: render anchoring is more accurate only with near-exact depth (controlled depth noise $\sigma$ on Syn4D~\cite{jiang2026syn4d}).
Hollow squares: estimated depth (VGGT-$\Omega$~\cite{wang2026vggtomega}, MapAnything~\cite{keetha2026mapanything}) at its measured log-depth error.}
\label{fig:depthdep}
\end{figure}

{\renewcommand{\dbetter}[1]{#1}\renewcommand{\dworse}[1]{#1}\renewcommand{\dnoise}[1]{#1}%
We train the Nano 5k base model three times and add the variance between these trainings to the bootstrap variance of each change; a change in \cref{tab:recipeabl} is significant if its 95\% interval excludes zero under our estimate of the variance (the 20k-step and Super-size blocks reuse the Nano 5k estimate).

\paragraph{Data and correspondences.}
Monocular crops alone are significantly worse on every ground-truth benchmark in \cref{tab:recipeabl}, most in LPIPS on N3DV and the NVIDIA moving-camera test, so the parallax of the multi-view data is essential.
Without our only real-world multi-view training dataset, Ego-Exo4D, accuracy slightly drops on Ego-Exo4D, improves on DyCheck and stays on par on all other datasets.
MultiCamVideo positions from monocular depth instead of a reconstruction reduce accuracy on N3DV.
Replacing our exact crop labels with tracker labels from one repeated frame, as in Reshoot-Anything, makes results on real videos worse.
Without crops on monocular videos, the NVIDIA moving-camera test gets worse and real videos lose much of their time margin.

\paragraph{Time supervision.}
With identity time maps only, \camtime accuracy drops (LPIPS \R{r0518} frozen, \R{r0519} time maps), as does accuracy on the NVIDIA moving-camera test.
Given only the retimed video, like a camera-only model, the same model remains less accurate than the base in frozen time on Syn4D and the NVIDIA moving-camera test (LPIPS \R{r0520} and \R{r0521}), so retiming first does not replace time-map training.
Without the source video (anchor video only), accuracy drops on Syn4D, Ego-Exo4D, the NVIDIA moving-camera test, AnyViewBench~\cite{vanhoorick2026anyview} and DyCheck with estimated depth.

\paragraph{Model size and training length.}
At Nano size, training for 20k instead of 5k steps improves most benchmarks; at Super size, 20k instead of 10k steps changes none significantly.
At 20k steps, Super is better than Nano on four benchmarks and on par on the rest (\cref{tab:recipeabl}).

\paragraph{Why token anchoring?}
We also train render anchoring, the conditioning of prior reshooting work, on the same data and geometry (Spacetimer-Render; \cref{fig:recipe}a, inset).
At Nano size and 5k steps, it is better on four of the ten benchmarks in \cref{tab:recipeabl}; after 20k steps or at Super size, the two are mostly on par.
A rendering already shows the anchor content in the target view, so the model mainly has to complete it, much like inpainting, whereas token positions are a new input it must first learn to use; this headstart likely explains the early gap.
To compare the two under depth error, we build both from the exact Syn4D depth, corrupted by noise of standard deviation $\sigma$ in log depth (\cref{fig:depthdep}).
Render anchoring is slightly more accurate with near-exact depth, but token positions are more accurate from $\sigma=0.1$ on, at Nano and Super size alike: a rendering puts content where the wrong depth sends it and the model copies it, whereas wrong token positions only change where the model looks, so it can still correct them.
Token positions are also more accurate for our best models with per-frame depth estimates on real videos (\cref{fig:warpfail}; \cref{tab:dycmain}).
We keep token positions: they are on par with render anchoring for our best models, more robust to noisy and estimated depth, and skip the rendering step (\R{r0522} per clip with a PyTorch3D point renderer on one H100 GPU, against \R{r0523} for token positions on one CPU core).}
\subsection{Applications}
\label{sec:apps}
Without retraining, Spacetimer converts video to stereo by filling a warped view, with the lowest LPIPS of all compared methods on all four benchmarks (Spring, KITTI, Stereo4D and Sintel with \R{r0524}, \R{r0525}, \R{r0526} and \R{r0527} clips; \cref{tab:appsmain}).
It also stabilizes handheld video (\R{r0528} clips from DAVIS and Mixkit~\cite{mixkit}; \cref{tab:stabmain}): smoothing only the camera rotation, as gyroscope-based stabilizers do~\cite{karpenko2011gyro}, it leaves less jitter than the full-frame stabilizers FuSta~\cite{liu2021fusta} and DIFRINT~\cite{choi2020difrint}, with comparable geometric distortion, and keeps nearly the whole frame, which a classical stabilizer crops.

\begin{table}[t]
\renewcommand{\arraystretch}{0.85}%
\centering\footnotesize
\setlength{\tabcolsep}{4.910pt}
\caption{\textbf{Stereo conversion without retraining}: LPIPS of the right view against the true one on Spring~\cite{mehl2023spring}, KITTI~\cite{geiger2013kitti}, Stereo4D~\cite{jin2025stereo4d} and Sintel~\cite{butler2012sintel} (estimated depth for every row).
Except for TrajectoryCrafter, the input view is forward-warped into the other eye with estimated depth, and each method fills the disocclusions.}
\label{tab:appsmain}
\heatctx{tab:appsmainA}\begin{tabular}{@{}lccccE@{}}
\toprule
LPIPS$\downarrow$ & Spring & KITTI & Stereo4D & Sintel & Mean \\
\midrule
TrajectoryCrafter~\cite{yu2025trajectorycrafter} & \R{r0529} & \R{r0530} & \R{r0531} & \R{r0532} & \R{r0533} \\
StereoCrafter~\cite{zhao2024stereocrafter} & \R{r0534} & \R{r0535} & \R{r0536} & \R{r0537} & \R{r0538} \\
M2SVid~\cite{shvetsova2026m2svid} & \R{r0539} & \R{r0540} & \R{r0541} & \R{r0542} & \R{r0543} \\
ProPainter~\cite{zhou2023propainter} & \R{r0544} & \R{r0545} & \R{r0546} & \R{r0547} & \R{r0548} \\
Telea inpainting~\cite{telea2004inpainting} & \R{r0549} & \R{r0550} & \R{r0551} & \R{r0552} & \R{r0553} \\
\midrule
Spacetimer (ours) & \R{r0554} & \R{r0555} & \R{r0556} & \R{r0557} & \R{r0558} \\
Spacetimer-Nano (ours) & \R{r0559} & \R{r0560} & \R{r0561} & \R{r0562} & \R{r0563} \\
\bottomrule
\end{tabular}
\end{table}

\begin{table}[t]
\renewcommand{\arraystretch}{0.85}%
\centering\footnotesize
\setlength{\tabcolsep}{4.375pt}
\caption{\textbf{Video stabilization without retraining} on handheld clips from DAVIS~\cite{ponttuset2017davis} and Mixkit~\cite{mixkit}: cropping ratio (share of the frame kept) and minimum distortion (1: none) as defined by Liu et al.~\cite{liu2013bundled}, residual jitter (high-frequency residual of the 2D camera path) and NIQE~\cite{mittal2013niqe} (no-reference image quality metric).
}
\label{tab:stabmain}
\heatctx{tab:stabmain}\begin{tabular}{@{}lcccE@{}}
\toprule
Stabilizer & Cropping$\uparrow$ & Jitter$\downarrow$ & Distortion$\uparrow$ & NIQE$\downarrow$ \\
\midrule
Classical 2D stabilizer~\cite{martius2011vidstab} & \R{r0564} & \R{r0565} & \R{r0566} & \R{r0567} \\
DIFRINT~\cite{choi2020difrint} & \R{r0568} & \R{r0569} & \R{r0570} & \R{r0571} \\
FuSta~\cite{liu2021fusta} & \R{r0572} & \R{r0573} & \R{r0574} & \R{r0575} \\
\midrule
Spacetimer (ours) & \R{r0576} & \R{r0577} & \R{r0578} & \R{r0579} \\
Spacetimer-Nano (ours) & \R{r0580} & \R{r0581} & \R{r0582} & \R{r0583} \\
\bottomrule
\end{tabular}
\end{table}
\subsection{Limitations}
\label{sec:limitations}
Because the model sees the camera only through token positions, it drifts toward the source camera when few anchor tokens land in the target view.
Positions need estimated depth at the scale of the camera poses, and this scale can be off on real captures; they also move each 32$\times$32-pixel token rigidly, so parallax within a token is not modeled.
Each request yields 81 frames at 480p, and slow motion beyond the source frame rate relies on an external frame interpolator.

\section{Conclusion}
\label{sec:limits}
Spacetimer receives no camera or time parameters: an anchor video of the requested frames sets the time, and its token positions set the camera.
Re-indexing synchronized views in time gives it exact supervision and turns crops of ordinary videos into space-time training data, which help on real, in-the-wild videos.
For our best models, token positions match render anchoring, are more robust to noisy and estimated depth, and need no rendering step.
Space-time effects that once took a synchronized camera rig, such as bullet time, now take one monocular video and a single generation.

{
    \small
        \bibliography{main}
}

\clearpage
\setcounter{section}{0}\setcounter{figure}{0}\setcounter{table}{0}\setcounter{footnote}{0}
\renewcommand{\theHfigure}{S\arabic{figure}}\renewcommand{\theHtable}{S\arabic{table}}\renewcommand{\theHsection}{S\arabic{section}}
\renewcommand{\maintab}[2]{Tab.~#2}
\renewcommand{\mainfig}[2]{Fig.~#2}
\renewcommand{\mainsec}[2]{Sec.~#2}
\renewcommand{\suppname}{supplement\xspace}
\renewcommand{\mainname}{main paper\xspace}
\renewcommand{\thefigure}{S\arabic{figure}}\renewcommand{\thetable}{S\arabic{table}}\renewcommand{\thesection}{S\arabic{section}}
\renewcommand{\topfraction}{0.95}\renewcommand{\bottomfraction}{0.9}\renewcommand{\textfraction}{0.05}\renewcommand{\floatpagefraction}{0.75}
\renewcommand{\dbltopfraction}{1.0}\renewcommand{\dblfloatpagefraction}{0.75}\setlength{\dblfloatsep}{4pt plus 2pt minus 2pt}\setlength{\dbltextfloatsep}{6pt plus 2pt minus 2pt}\setlength{\textfloatsep}{10pt plus 2pt minus 4pt}\makeatletter\setlength{\@fptop}{0pt}\setlength{\@dblfptop}{0pt}\setlength{\@fpsep}{12pt plus 2pt}\setlength{\@dblfpsep}{12pt plus 2pt}\makeatother\setcounter{topnumber}{4}\setcounter{bottomnumber}{2}\setcounter{dbltopnumber}{4}\setcounter{totalnumber}{8}
\hyphenation{SpaceTimePilot DyCheck AnyViewBench BulletTime Spacetimer}
\makeatletter
\newsavebox\fit@box\newdimen\fit@wa\newdimen\fit@wb
\newcommand{\fittabular}[2]{{\setlength{\tabcolsep}{0pt}\sbox\fit@box{#2}\global\fit@wa=\wd\fit@box\setlength{\tabcolsep}{10pt}\sbox\fit@box{#2}\global\fit@wb=\wd\fit@box}{\setlength{\tabcolsep}{\dimexpr 10pt*\numexpr\dimexpr#1-\fit@wa\relax\relax/\numexpr\dimexpr\fit@wb-\fit@wa\relax\relax\relax}#2}}
\makeatother
\newcommand{\gcm}{\dbetter{\cmark}}\newcommand{\rxm}{\dworse{\xmark}}
\setR{r0662}{final}{70\%}
\setR{r0584}{final}{47\%}
\setR{r0585}{final}{30\%}
\setR{r0586}{final}{33\%}
\setR{r0587}{final}{33\%}
\setR{r0588}{final}{25\%}
\setR{r0589}{final}{6\%}
\setR{r0590}{final}{52\%}
\setR{r0591}{final}{42\%}
\setR{r0666}{final}{$-$7.2\%}
\setR{r0664}{final}{$-$42°}
\setR{r0665}{final}{$+$40°}
\setR{r0592}{final}{1.77\,dB}
\setR{r0594}{final}{0.5\,dB}
\setR{r0595}{final}{0.88\,dB on Syn4D and 1.77\,dB on NVIDIA}
\setR{r0596}{final}{11°}
\setHm{tab:supp-teleport}{r0140}{19}
\setHm{tab:supp-teleport}{r0126}{0}
\setHm{tab:supp-teleport}{r0098}{0}
\setHm{tab:supp-teleport}{r0056}{0}
\setHm{tab:supp-teleport}{r0084}{0}
\setHm{tab:supp-teleport}{r0070}{0}
\setHm{tab:supp-teleport}{r0042}{0}
\setHm{tab:supp-teleport}{r0112}{10}
\setHm{tab:supp-teleport}{r0154}{57}
\setHm{tab:supp-teleport}{r0168}{58}
\setRk{tab:supp-teleport}{r0168}{first}
\setHm{tab:supp-teleport}{r0141}{22}
\setHm{tab:supp-teleport}{r0127}{0}
\setHm{tab:supp-teleport}{r0099}{0}
\setHm{tab:supp-teleport}{r0057}{0}
\setHm{tab:supp-teleport}{r0085}{0}
\setHm{tab:supp-teleport}{r0071}{0}
\setHm{tab:supp-teleport}{r0043}{0}
\setHm{tab:supp-teleport}{r0113}{6}
\setHm{tab:supp-teleport}{r0155}{58}
\setRk{tab:supp-teleport}{r0155}{first}
\setHm{tab:supp-teleport}{r0169}{56}
\setHm{tab:supp-teleport3}{r0140}{19}
\setHm{tab:supp-teleport3}{r0168}{58}
\setRk{tab:supp-teleport3}{r0168}{first}
\setHm{tab:supp-teleport3}{r0141}{23}
\setHm{tab:supp-teleport3}{r0169}{58}
\setRk{tab:supp-teleport3}{r0169}{first}

\setR{r0601}{final}{31.45}
\setR{r0602}{final}{0.92}
\setR{r0603}{final}{29.88}
\setR{r0604}{final}{32.66}
\setR{r0605}{final}{0.92}
\setR{r0606}{final}{30.95}
\setR{r0607}{final}{29.43}
\setR{r0608}{final}{0.87}
\setR{r0609}{final}{28.85}
\setR{r0610}{final}{29.22}
\setR{r0611}{final}{0.87}
\setR{r0612}{final}{28.14}
\setR{r0613}{final}{27.79}
\setR{r0614}{final}{0.87}
\setR{r0615}{final}{26.91}
\setR{r0616}{final}{26.57}
\setR{r0617}{final}{0.86}
\setR{r0618}{final}{25.60}
\setR{r0619}{final}{29.52}
\setR{r0620}{final}{0.89}
\setR{r0621}{final}{28.39}
\setR{r0597}{final}{26.6}
\setR{r0598}{final}{32.7}
\setR{r0599}{final}{0.6}
\setR{r0600}{final}{1.7}
\setR{r0625}{final}{59}
\setR{r0626}{final}{8}
\setR{r0633}{final}{21.40}
\setR{r0641}{final}{19.85}
\setR{r0649}{final}{18.17}
\setR{r0627}{final}{37}
\setR{r0628}{final}{20}
\setR{r0635}{final}{20.28}
\setR{r0643}{final}{17.90}
\setR{r0651}{final}{17.28}
\setR{r0629}{final}{54}
\setR{r0630}{final}{6}
\setR{r0637}{final}{27.13}
\setR{r0645}{final}{23.27}
\setR{r0653}{final}{22.55}
\setR{r0631}{final}{72}
\setR{r0632}{final}{12}
\setR{r0639}{final}{20.19}
\setR{r0647}{final}{18.65}
\setR{r0655}{final}{15.87}
\setR{r0634}{final}{0.327}
\setR{r0636}{final}{0.256}
\setR{r0638}{final}{0.081}
\setR{r0640}{final}{0.244}
\setR{r0642}{final}{0.337}
\setR{r0644}{final}{0.289}
\setR{r0646}{final}{0.153}
\setR{r0648}{final}{0.260}
\setR{r0650}{final}{0.441}
\setR{r0652}{final}{0.415}
\setR{r0654}{final}{0.207}
\setR{r0656}{final}{0.462}
\setR{r0622}{final}{42 of 46}
\setR{r0623}{final}{44 of 46}
\setR{r0624}{final}{0.6}
\setR{r0660}{final}{about 1{,}600}

\twocolumn[{%
\renewcommand\twocolumn[1][]{#1}%
\maketitlesupplementary
\begin{center}
\captionsetup{type=figure}%
\centering\scriptsize
\setlength{\tabcolsep}{0pt}\renewcommand{\arraystretch}{0.5}
\begin{tabular}{@{}c@{\hspace{4pt}}c@{\hspace{1pt}}c@{\hspace{4pt}}c@{\hspace{1pt}}c@{}}
\multicolumn{5}{@{}l}{\textbf{(a) Time reversed, 60° orbit} (the requested camera orbits from 0° to 60° while $\tau(t)=80-t$; 720p)} \\[1pt]
\includegraphics[width=0.1955\textwidth]{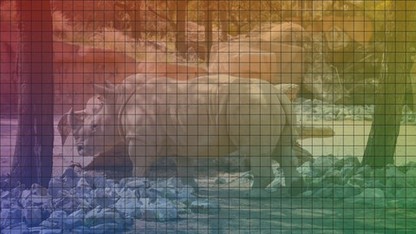} & \includegraphics[width=0.1955\textwidth]{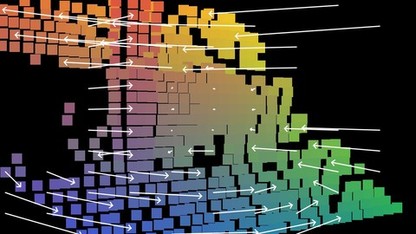} & \includegraphics[width=0.1955\textwidth]{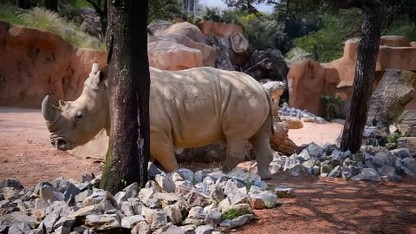} & \includegraphics[width=0.1955\textwidth]{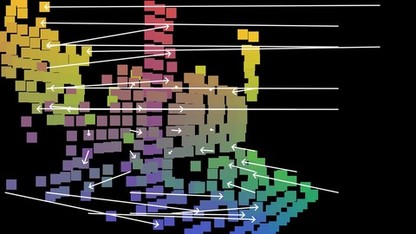} & \includegraphics[width=0.1955\textwidth]{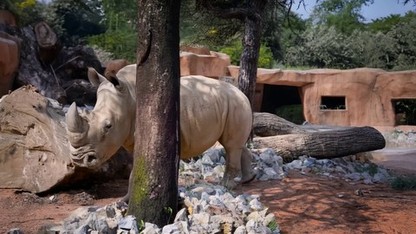} \\
anchor frame 78 ($\tau=2$) & $t=40$: \R{r0584} & Spacetimer, $t=40$ & $t=80$: \R{r0585} & Spacetimer, $t=80$ \\[3pt]
\multicolumn{5}{@{}l}{\textbf{(b) Bullet time, $\pm$60° arc} (the requested camera sweeps from $-$60° to $+$60°; 720p)} \\[1pt]
\includegraphics[width=0.1955\textwidth]{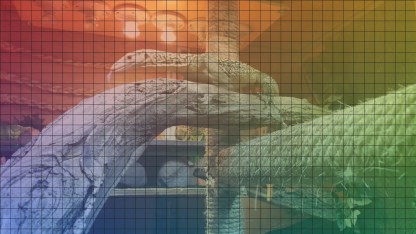} & \includegraphics[width=0.1955\textwidth]{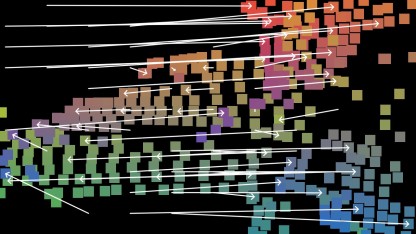} & \includegraphics[width=0.1955\textwidth]{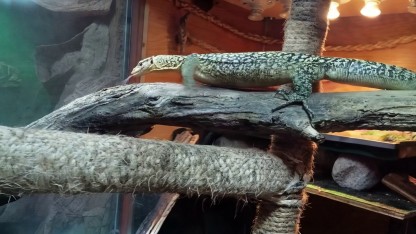} & \includegraphics[width=0.1955\textwidth]{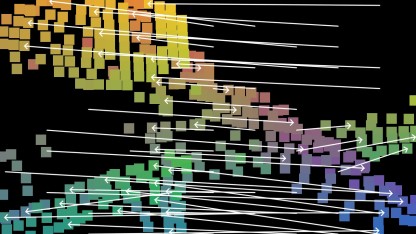} & \includegraphics[width=0.1955\textwidth]{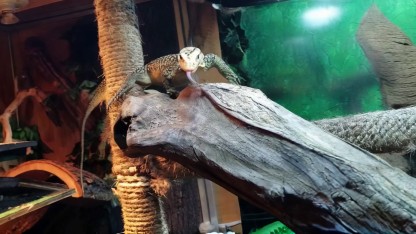} \\
anchor frame & $t=0$: \R{r0586} & Spacetimer, $t=0$ & $t=80$: \R{r0587} & Spacetimer, $t=80$ \\[3pt]
\multicolumn{5}{@{}l}{\textbf{(c) 4$\times$ zoom-out} (on a freeze): up to 16 anchor tokens fall into one cell, and the depth test keeps one} \\[1pt]
\includegraphics[width=0.1955\textwidth]{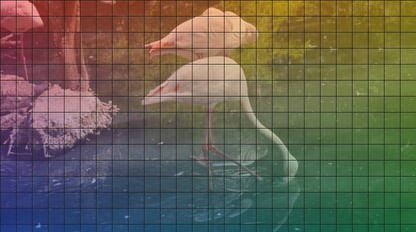} & \includegraphics[width=0.1955\textwidth]{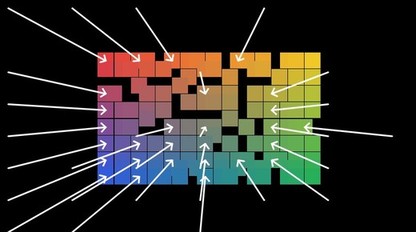} & \includegraphics[width=0.1955\textwidth]{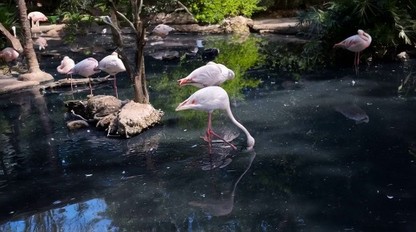} & \includegraphics[width=0.1955\textwidth]{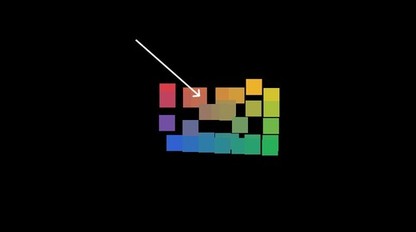} & \includegraphics[width=0.1955\textwidth]{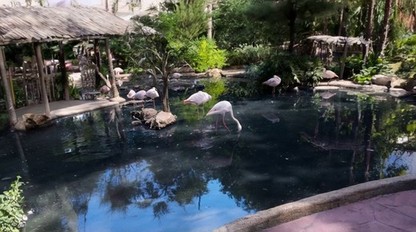} \\
anchor frame & $t=40$: \R{r0588} & Spacetimer, $t=40$ & $t=80$: \R{r0589} & Spacetimer, $t=80$ \\[3pt]
\multicolumn{5}{@{}l}{\textbf{(d) Camera rise} (720p): near tokens move more than far ones} \\[1pt]
\includegraphics[width=0.1955\textwidth]{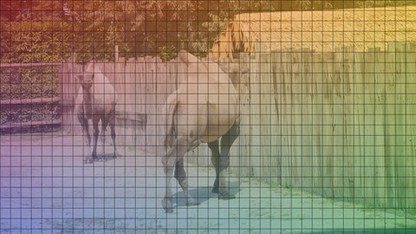} & \includegraphics[width=0.1955\textwidth]{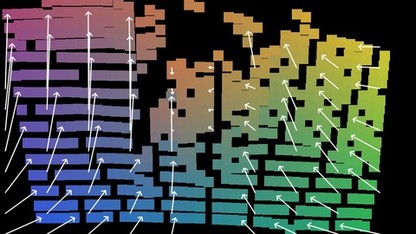} & \includegraphics[width=0.1955\textwidth]{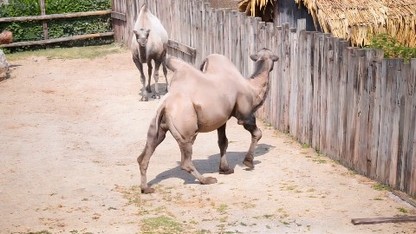} & \includegraphics[width=0.1955\textwidth]{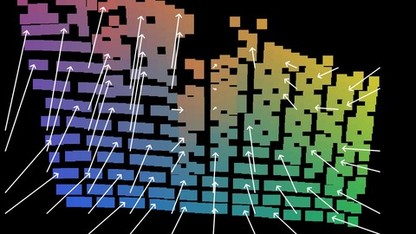} & \includegraphics[width=0.1955\textwidth]{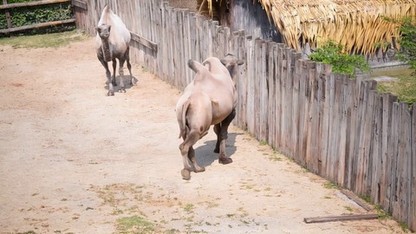} \\
anchor frame & $t=40$: \R{r0590} & Spacetimer, $t=40$ & $t=80$: \R{r0591} & Spacetimer, $t=80$ \\
\end{tabular}
\caption{\textbf{Token positions.} Each 32$\times$32 anchor token is tinted by its row and column (left) and drawn in that color at its target position in the latent frame of output frame $t$, next to Spacetimer's output at that frame.
Black: no token.
Arrows: from a token's grid cell to its target position (one token in eight).
Percentages: share of the frame covered.
When several tokens land in one cell, only the one nearest the camera keeps its position, so the model never receives two visible tokens in one cell.
Content the anchor frame does not show, such as the far side of an object, gets no token.
This lowers the coverage for large view changes (rows a to c).
Spacetimer generates such content or takes it from other source frames that show it.}
\label{fig:supp-tokens}
\end{center}
\vspace{0.6em}
}]

\noindent Numbers without an “S” (e.g. Fig.~3, Tab.~2, Sec.~3.3 and references such as~\cite{ponttuset2017davis}) refer to the main paper.

\section{What the model sees}
\label{sec:supp-tokens}
\looseness=-1 Spacetimer receives three inputs: the source video, an anchor video and a caption.
The anchor video is the retimed video, whose frame $t$ shows source frame $\tau(t)$ of the time map $\tau$.
Estimated depth places each anchor token, one per 32$\times$32 pixels of a latent frame, in the requested camera.
Coverage is the share of the frame that visible tokens fill.
\Cref{fig:supp-tokens} visualizes token positions, \ie where each anchor token lands in the requested view.

\begin{figure}[t]
\centering
\includegraphics[width=\linewidth]{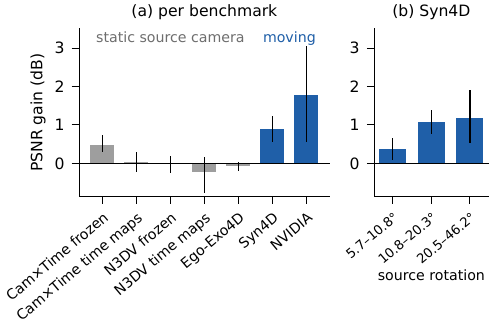}
\caption{\textbf{Spacetimer-Nano gains most over retiming first when the source camera moves}: PSNR gain over the retime-first variant, with 95\% CIs, (a) per benchmark and (b) on Syn4D by source rotation.}
\label{fig:supp-gainmotion}
\end{figure}

\section{Retiming first}
\label{sec:supp-results}

{\renewcommand{\dworse}[1]{#1}\renewcommand{\dbetter}[1]{#1}%
\looseness=-1 Could one simply retime the source video first and then change only the camera?
We test this with a retime-first variant of Spacetimer-Nano: the same size and training length, but trained only on identity time maps ($\tau(t)=t$, no retiming) and given only the retimed video.

\looseness=-1 On NVIDIA with a moving source camera (\maintab{tab:gt}{2d}), Spacetimer-Nano's PSNR is \R{r0592} higher than the retime-first variant's.
It is better in all five scenes (exact sign-flip test over scenes: $p=0.0625$, the lowest possible with five scenes) and on \R{r0593} test cases from these scenes.

\looseness=-1 \maintab{tab:recipeabl}{6} also lists the retime-first variant at 5k steps, but most of its benchmarks cannot show what retiming first costs.
AnyViewBench, DyCheck and Vista4D-Eval use the identity time map, so the retimed video is the source video.
DAVIS scores the time margin, how much closer the output is to source frame $\tau(t)$ than to frame $t$, and the retimed video shows frame $\tau(t)$.
With a static source camera (\camtime frozen and time maps, N3DV, Ego-Exo4D), the retime-first variant matches the 5k-step base model of \maintab{tab:recipeabl}{6} in LPIPS.
With a moving source camera (Syn4D, NVIDIA), it is worse (\mainsec{sec:ablations}{4.2}).
At 20k steps, \cref{fig:supp-gainmotion} shows a similar pattern in PSNR.
Spacetimer-Nano gains at most \R{r0594} with a static source camera, but \R{r0595}, whose source cameras move.
On Syn4D, its gain is larger above about \R{r0596} of source rotation.
}

\section{Comparisons}
\label{sec:supp-comparisons}

\begin{figure*}[t]
\centering
\includegraphics[width=\textwidth]{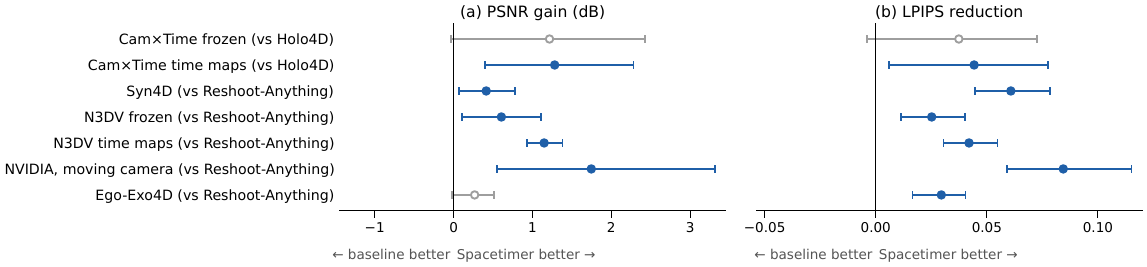}
\caption{\textbf{Spacetimer's lead over the strongest baseline of each column of \maintab{tab:gt}{2}}: mean difference per test case with 95\% CIs from a bootstrap over scenes; hollow: interval includes zero.}
\label{fig:supp-ci}
\end{figure*}

\begin{figure*}[p]
\centering
\includegraphics[width=\textwidth]{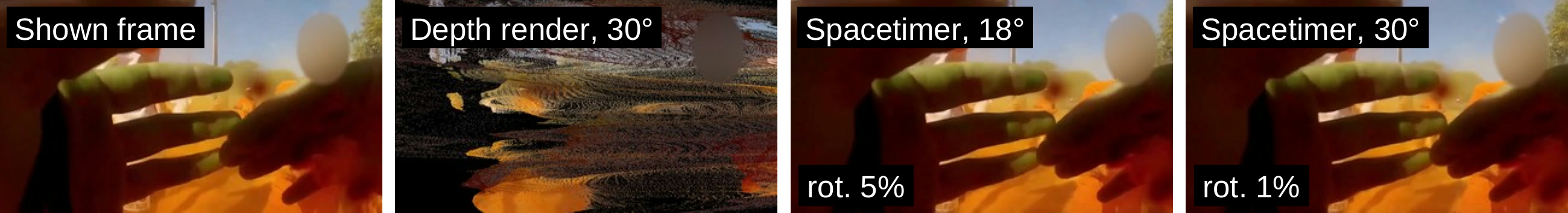}
\caption{\textbf{Failure case}: when objects next to the lens cover most of the frame, few anchor tokens can be placed and the camera turns only about 1\% of the requested 30°.
This is the drift toward the source camera described in \mainsec{sec:limitations}{4.4}.}
\label{fig:supp-failure}
\end{figure*}

\looseness=-1 \Cref{fig:supp-ci} shows confidence intervals for \maintab{tab:gt}{2}.
\Cref{fig:supp-failure} shows a failure case.

\section{Applications}
\label{sec:supp-apps-vis}

\looseness=-1 All applications in this section use Spacetimer without retraining or fine-tuning.
Only the inputs change: camera path and time map, caption or, for the eraser, a masked region.

\paragraph{Cinematic applications.}
\looseness=-1 \Cref{fig:supp-cine} shows the following shots and the video eraser on DAVIS videos.
Most shots keep the original timing and change only the camera path and focal length.

\looseness=-1 A multi-angle edit cuts between a wide, a front and a high camera that all keep the input's timing, then replays the moment in slow motion while the camera circles the subject.
A split screen shows the side and the high camera at once.

\looseness=-1 The other shots are single camera moves.
A step zoom-out widens the view in three steps, with pauses in between.
A hype cam swings fast between short views from all sides and ends close to the subject.
A side view follows the subject for the whole clip.
A top-down view looks down on the subject from high above.
A drone pull-back rises and moves back while keeping the subject in view.
A close-up moves toward the subject and zooms in.
A dolly-out moves straight back to show more of the surroundings.

\paragraph{Video eraser.}
\looseness=-1 Spacetimer can also remove an object.
We black out the object and its shadow in the source and anchor videos inside a smooth ellipse, fitted per frame to the dilated DAVIS mask of the object and its shadow, give the anchor tokens inside it the off-grid position $(-1000,-1000)$ of \cref{sec:supp-impl}, and remove the object from the caption.
When the requested camera leaves the input view, Spacetimer can generate the erased region from its surroundings.
\Cref{fig:supp-cine} (last row) shows a hiker and his long shadow erased.

\paragraph{Stereo conversion.}
\looseness=-1 \Cref{fig:supp-apps} shows stereo conversion with Spacetimer.

\paragraph{Prompt-steered reveals.}
\looseness=-1 A zoom-out reveals content that the input never shows.
In \cref{fig:supp-reveal}, one zoom-out request on a DAVIS video runs with the original caption and with eight captions that each name a place; nothing else changes.
What the camera filmed stays as filmed; the caption controls everything else.
The caption's effect is therefore large for zoom-outs, which generate most of the frame, and small for camera moves that reveal little.

\looseness=-1 \Cref{fig:supp-teleport} shows reveals on three more videos.
Reveals also combine with time maps.

\section{3D consistency of bullet time}
\label{sec:supp-3d}
\looseness=-1 A bullet-time output shows one frozen instant from a moving camera, so one static 3D scene should explain all of its frames.
We test this on six bullet-time generations on DAVIS, with arcs up to $\pm$60°.
For each, we fit a 3D Gaussian scene to its frames, starting from the VGGT-$\Omega$~\cite{wang2026vggtomega} depth of the frozen source frame and from the requested cameras.
The camera of each frame gets a small correction that is optimized together with the scene.
A distant background map models the sky.

\looseness=-1 We hold out every eighth frame from the fit.
For a held-out frame, the camera starts from its neighbor's correction.
With the scene fixed, we then adjust only the camera's position and orientation until its rendering best matches the generated frame.
In \cref{tab:supp-3d}, the held-out renderings reach \R{r0597}--\R{r0598}\,dB PSNR against the generated frames, of which this camera adjustment adds \R{r0599}--\R{r0600}\,dB.
The test thus measures how consistent the generated frames are with each other, not how close they are to the real scene.
\Cref{fig:supp-holo} renders two of these scenes on the camera path and beyond it.
For the motocross request, \cref{fig:supp-holo-cmp} fits the generations of Spacetimer, Reshoot-Anything and Holo4D in the same way and renders all three from one new camera.
\Cref{tab:supp-3d-base} applies the same fit to Spacetimer and these two baselines, the strongest two of \maintab{tab:gt}{2} in PSNR on \camtime, Syn4D and N3DV, for every frozen-time test case of these three benchmarks and for the DAVIS time maps that freeze time (e.g. \cref{fig:supp-timemaps}, top row), but renders the held-out frames from the requested cameras without adjustment, so it also tests whether the frames follow them.
Spacetimer scores best on all four benchmarks, in PSNR and LPIPS.

\begin{table}[t]
\centering\footnotesize
\setlength{\tabcolsep}{2pt}
\caption{\textbf{3D consistency of bullet time}: held-out frames of each generation against a 3D Gaussian scene fitted to its other frames (Spacetimer, 720p).
Adjusted: held-out camera adjusted; Neighbor: with the neighboring frame's camera correction, not adjusted.}
\label{tab:supp-3d}
\begin{tabular*}{\columnwidth}{@{\extracolsep{\fill}}lcccc@{}}
\toprule
 & & \multicolumn{2}{c}{Adjusted} & Neighbor \\
\cmidrule(lr){3-4}\cmidrule(l){5-5}
Generation & Arc & PSNR$\uparrow$ & SSIM$\uparrow$ & PSNR$\uparrow$ \\
\midrule
Flamingo & $\pm$45° & \R{r0601} & \R{r0602} & \R{r0603} \\
Motocross & $\pm$60° & \R{r0604} & \R{r0605} & \R{r0606} \\
Parkour & $\pm$60° & \R{r0607} & \R{r0608} & \R{r0609} \\
Snowboarder & $\pm$45° & \R{r0610} & \R{r0611} & \R{r0612} \\
Monitor lizard & $\pm$60° & \R{r0613} & \R{r0614} & \R{r0615} \\
Horse jump & $\pm$60° & \R{r0616} & \R{r0617} & \R{r0618} \\
\midrule
Mean & & \R{r0619} & \R{r0620} & \R{r0621} \\
\bottomrule
\end{tabular*}
\end{table}

\begin{table*}[t]
\centering\footnotesize
\setlength{\tabcolsep}{4pt}
\caption{\textbf{3D consistency at the requested cameras}: each frozen-time generation is fitted with a 3D Gaussian scene as in \cref{tab:supp-3d}, and its held-out frames are rendered from the requested cameras without the camera adjustment of \cref{tab:supp-3d} and compared with the generated frames, not ground truth (so values are not comparable to \maintab{tab:gt}{2}).
A generation thus scores high only if it is 3D-consistent and follows the requested cameras, so values are lower than in \cref{tab:supp-3d}.
Cells: PSNR$\uparrow$ / LPIPS$\downarrow$; header: test cases / scenes; DAVIS: the time maps that freeze frame 10, 40 or 70.
Spacetimer's PSNR is higher than Reshoot-Anything's in \R{r0622} and than Holo4D's in \R{r0623} scenes; repeating every fit changes each mean PSNR by at most \R{r0624}\,dB.
Bold: best in each column.
$^{\diamond}$: camera-only model given the frozen frame repeated.}
\label{tab:supp-3d-base}
\begin{tabular*}{\textwidth}{@{\extracolsep{\fill}}lcccc@{}}
\toprule
Method & \camtime frozen (\R{r0625} / \R{r0626}) & Syn4D (\R{r0627} / \R{r0628}) & N3DV frozen (\R{r0629} / \R{r0630}) & DAVIS frozen (\R{r0631} / \R{r0632}) \\
\midrule
Spacetimer (ours) & \textbf{\R{r0633}} / \textbf{\R{r0634}} & \textbf{\R{r0635}} / \textbf{\R{r0636}} & \textbf{\R{r0637}} / \textbf{\R{r0638}} & \textbf{\R{r0639}} / \textbf{\R{r0640}} \\
Reshoot-Anything$^{\diamond}$~\cite{paliwal2026reshoot} & \R{r0641} / \R{r0642} & \R{r0643} / \R{r0644} & \R{r0645} / \R{r0646} & \R{r0647} / \R{r0648} \\
Holo4D$^{\diamond}$~\cite{lan2026holo4d} & \R{r0649} / \R{r0650} & \R{r0651} / \R{r0652} & \R{r0653} / \R{r0654} & \R{r0655} / \R{r0656} \\
\bottomrule
\end{tabular*}
\end{table*}

\section{Implementation details}
\label{sec:supp-impl}
\label{sec:supp-bench}

\begin{table*}[t]
\centering\scriptsize
\setlength{\tabcolsep}{4pt}\renewcommand{\arraystretch}{1.0}%
\caption{\textbf{Benchmarks and metrics.}
Syn4D and Ego-Exo4D are also among our training data, but no test case, including AnyViewBench's, shares a Syn4D environment or an Ego-Exo4D capture session with the training data.}
\label{tab:protocols}
\fittabular{\textwidth}{\begin{tabular}{@{}llcccccccl@{}}
\toprule
Benchmark & Test cases & Real & \shortstack{Frozen\\time} & \shortstack{Slow\\motion} & Reversal & \shortstack{Ping-\\pong} & \shortstack{Freeze-then-\\resume} & \shortstack{Identity\\time} & Metrics \\
\midrule
\camtime & \R{r0185} frozen + \R{r0187} time maps (\R{r0657} scenes) & \rxm & \gcm & \gcm & \gcm & \gcm & \gcm & \gcm & PSNR, LPIPS \\
Syn4D & \R{r0188} & \rxm & \gcm & \rxm & \rxm & \rxm & \rxm & \rxm & PSNR, LPIPS \\
N3DV & \R{r0190} frozen + \R{r0191} time maps & \gcm & \gcm & \gcm & \gcm & \gcm & \gcm & \gcm & PSNR, LPIPS \\
NVIDIA, moving camera & \R{r0192} (5 scenes) & \gcm & \gcm & \rxm & \rxm & \rxm & \rxm & \rxm & PSNR, LPIPS \\
Ego-Exo4D & \R{r0193} & \gcm & \gcm & \rxm & \rxm & \rxm & \rxm & \rxm & PSNR, LPIPS \\
\camtime & 32 scenes (SpaceTimePilot's protocol) & \rxm & \gcm & \gcm & \gcm & \rxm & \rxm & \rxm & PSNR, LPIPS (its metrics) \\
DyCheck & 5 scenes & \gcm & \rxm & \rxm & \rxm & \rxm & \rxm & \gcm & PSNR, SSIM, LPIPS (masked + full) \\
Vista4D-Eval & 110 & \gcm & \rxm & \rxm & \rxm & \rxm & \rxm & \gcm & rot., transl., trajectory error; imaging quality \\
AnyViewBench & \R{r0658} episodes & \gcm & \rxm & \rxm & \rxm & \rxm & \rxm & \gcm & LPIPS (its scorer) \\
DAVIS & \R{r0659} per time map (\R{r0237} scenes) & \gcm & \gcm & \gcm & \gcm & \gcm & \gcm & \rxm & time margin \\
\bottomrule
\end{tabular}}
\end{table*}

\paragraph{Training.}
\looseness=-1 Backbones, trainable parameters and training lengths are in \mainsec{sec:exp}{4}.
Videos are encoded with their VAE (81 frames become 21 latent frames) and tokenized at one token per 32$\times$32 pixels, so an 81-frame clip at 480p has 8{,}190 tokens.
We use AdamW with fp32 master weights and a learning rate of $3\times10^{-5}$ that warms up and then decays linearly to zero.
Spacetimer-Nano trains on 10~nodes of 8~B200 GPUs (\R{r0660} B200 GPU-hours), and Spacetimer on 20~nodes of 4~GB300 GPUs (\R{r0661}), both with 2-way context parallelism.

\paragraph{Training pairs.}
\looseness=-1 A monocular pair is two crops of one video.
Shifting a crop window moves the principal point, so the pair has no parallax and all its tokens shift together.
Both crops are about \R{r0662} of the frame width and drift smoothly and independently, at most half a crop apart.
We keep pairs whose crops overlap by \R{r0663} to 90\% on average.
Adding training pairs whose anchor holds the earlier source frame for a fractional $\tau(t)$, as the anchors of the benchmark test cases do, does not change any benchmark significantly.
Captions come from the source clip or the dataset.

\paragraph{Inference.}
\looseness=-1 We reconstruct the source frames and set the metric scale as in \mainsec{sec:impl}{3.3}.
On DyCheck, both depth blocks of \maintab{tab:dycmain}{4} use the photometric fit, with the benchmark's source cameras and without LiDAR or target views.
Each anchor token takes the median depth of its 32$\times$32 footprint and is projected into the requested camera.
Tokens that are hidden by nearer ones, fall outside the view or lack valid depth get one shared off-grid position, $(-1000,-1000)$.
The off-grid position does not alias onto the grid.
Under the rotary embedding of Cosmos~3, its similarity to any grid row is at most 0.48, while any two grid rows have at least 0.73.
Dropping these tokens instead does not change any benchmark significantly.

\looseness=-1 Latent frame $k$ covers output frames $4k-3$ to $4k$.
It takes its positions from anchor frame $4k-2$, projected with the camera at time $4k-1.5$, halfway between the cameras of frames $4k-2$ and $4k-1$ (rotations by slerp, translations and crop boxes linearly).
Latent frame 0 covers frame 0 alone and uses anchor frame 0 with the camera of frame 0.
Training pairs follow the same rule.
Syn4D pairs and the multi-view time-map test cases instead average the positions computed from anchor frames $4k-2$ and $4k-1$.
Camera paths are relative to the source camera at $\tau(t)$ (\mainsec{sec:method}{3}).
A path fixed in the world, as in \crefrange{fig:gal-flamingo}{fig:gal-moto}, is converted to these relative poses frame by frame.

\looseness=-1 Sampling uses the steps and guidance scale of \mainsec{sec:exp}{4}, flow-matching timestep shift 5 (10 for the 720p generations) and only the source clip's caption.
Guidance changes only the text: the unconditional pass replaces the caption with the default negative prompt of Cosmos~3 and keeps the source and anchor videos.

\paragraph{Camera paths and depth corruption.}
\looseness=-1 Orbits in \mbox{\crefrange{fig:gal-flamingo}{fig:gal-moto}} and \mainfig{fig:teaser}{1} turn about a fixed point on the subject.
The DAVIS time-map test cases turn the camera 30° out and back about a point 5\,m in front of the source camera.
The 12 DAVIS videos are bear, bmx-bumps, boxing-fisheye, breakdance, camel, cat-girl, color-run, cows, dance-twirl, dog-gooses, drone and parkour.
In \mainfig{fig:timemapcmp}{4}, the requested camera turns from $-$45° to $+$45° about a point 2\,m in front of the camera of frame 47.
Spacetimer's camera reaches \R{r0664} to \R{r0665} (yaw of the first and last output frames relative to source frame 47, from two-view MapAnything~\cite{keetha2026mapanything} poses).
The depth error of \mainfig{fig:depthdep}{6} multiplies the depth by $\exp(\sigma N)$.
The noise $N$ is spatially smooth and Gaussian, with unit variance and a new draw for each frame.

\paragraph{Metrics (\cref{tab:protocols}).}
\looseness=-1 Scores are averaged over the scored frames and then over test cases.
The bootstrap over scenes redraws the scenes at random with replacement 10{,}000 times from the existing scores, with no new generations, and takes the 2.5th and 97.5th percentiles of the mean difference as the 95\% interval.
On Vista4D-Eval, the translation error is computed after a similarity fit on the source cameras, and the trajectory error (ATE) after a scale fit.

\paragraph{Baselines.}
\looseness=-1 Each released model runs at its native resolution.
TrajectoryCrafter and EX-4D generate 49 frames, and Holo4D, in its VGGT-$\Omega$ and CoWTracker variant, generates every second frame.
NeoVerse is queried at $\tau(t)$, and Reshoot-Anything gets our depth rendering as its anchor.
In \maintab{tab:gt}{2}, the retimed video has no request: it shows the source frames $\tau(t)$ and ignores the camera path.

\looseness=-1 SpaceTimePilot gets OpenCV camera-to-world matrices with metric translations relative to its first source camera, as its validation loader expects.
With this convention it follows the ground-truth path on its own test split.
On our test cases, where the camera moves to other rig cameras, \mbox{SpaceTimePilot}'s outputs stay near the source view.
SpaceTimePilot receives the time map as its per-frame source time index (the frozen frame repeated for freezes).
BulletTime gets the same cameras in its OpenGL convention, with the true intrinsics and times in seconds.
All of its training targets start at time 0, so a later freeze lies outside its training distribution.

\looseness=-1 When we ran the baselines, PE-Field 4D~\cite{bai2026pefield4d} had released weights but no inference code and UCM~\cite{xu2026ucm} no code, so neither is run.

\paragraph{Correction.}
\looseness=-1 In \maintab{tab:recipeabl}{6}, the \camtime time-map cell of the row ``20k steps (Spacetimer-Nano)'' is a typo: it should read $\approx$ (not significant) instead of \R{r0666}.
This changes no conclusion of the \mainname.
Training Spacetimer-Nano for 20k instead of 5k steps still improves five of the ten benchmarks significantly, all of them on real footage (N3DV, NVIDIA, DyCheck, Vista4D-Eval and DAVIS).

\section{More results}
\label{sec:supp-gallery}

\looseness=-1 \Cref{fig:supp-timemaps} shows five of the seven time maps on DAVIS.
\Crefrange{fig:gal-flamingo}{fig:gal-moto} show four DAVIS~\cite{ponttuset2017davis} videos, laid out as in \mainfig{fig:teaser}{1}; the zoom factor of the zoom-out row varies per video.
\Cref{fig:supp-hero} shows frames of more clips at 720p.

\clearpage

\begin{figure*}[p]
\centering\scriptsize
\setlength{\tabcolsep}{0pt}\renewcommand{\arraystretch}{0.5}
\begin{tabular}{@{}p{0.135\textwidth}@{}c@{\hspace{1pt}}c@{\hspace{1pt}}c@{\hspace{1pt}}c@{\hspace{1pt}}c@{}}
 & input & \multicolumn{4}{c}{output} \\[2pt]
Multi-angle edit & \raisebox{-0.5\height}{\includegraphics[width=0.165\textwidth]{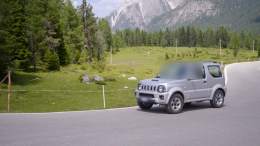}} & \raisebox{-0.5\height}{\includegraphics[width=0.165\textwidth]{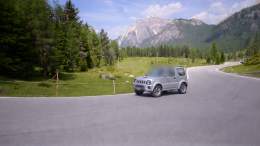}} & \raisebox{-0.5\height}{\includegraphics[width=0.165\textwidth]{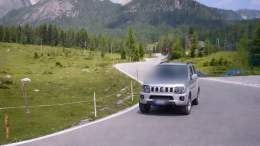}} & \raisebox{-0.5\height}{\includegraphics[width=0.165\textwidth]{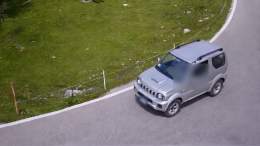}} & \raisebox{-0.5\height}{\includegraphics[width=0.165\textwidth]{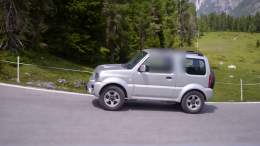}} \\[1pt]
Split screen & \raisebox{-0.5\height}{\includegraphics[width=0.165\textwidth]{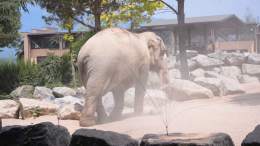}} & \raisebox{-0.5\height}{\includegraphics[width=0.165\textwidth]{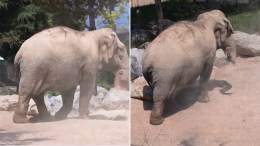}} & \raisebox{-0.5\height}{\includegraphics[width=0.165\textwidth]{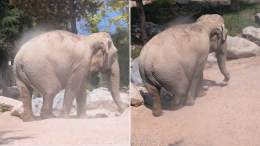}} & \raisebox{-0.5\height}{\includegraphics[width=0.165\textwidth]{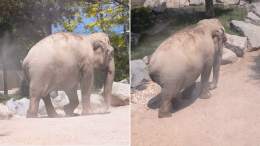}} & \raisebox{-0.5\height}{\includegraphics[width=0.165\textwidth]{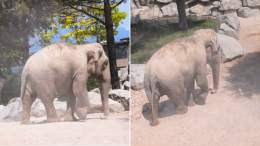}} \\[1pt]
Step zoom-out & \raisebox{-0.5\height}{\includegraphics[width=0.165\textwidth]{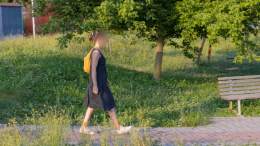}} & \raisebox{-0.5\height}{\includegraphics[width=0.165\textwidth]{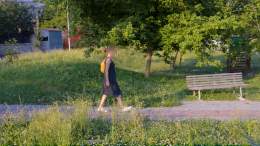}} & \raisebox{-0.5\height}{\includegraphics[width=0.165\textwidth]{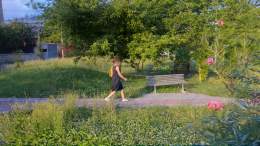}} & \raisebox{-0.5\height}{\includegraphics[width=0.165\textwidth]{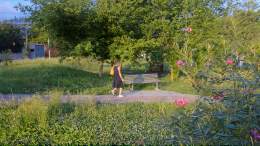}} & \raisebox{-0.5\height}{\includegraphics[width=0.165\textwidth]{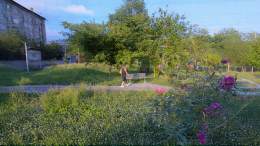}} \\[1pt]
Hype cam & \raisebox{-0.5\height}{\includegraphics[width=0.165\textwidth]{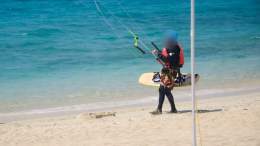}} & \raisebox{-0.5\height}{\includegraphics[width=0.165\textwidth]{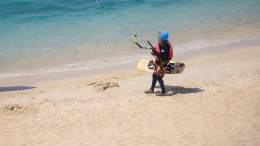}} & \raisebox{-0.5\height}{\includegraphics[width=0.165\textwidth]{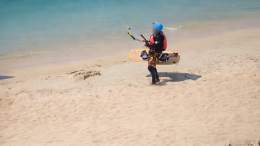}} & \raisebox{-0.5\height}{\includegraphics[width=0.165\textwidth]{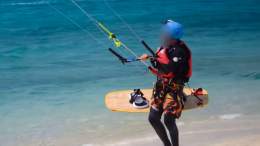}} & \raisebox{-0.5\height}{\includegraphics[width=0.165\textwidth]{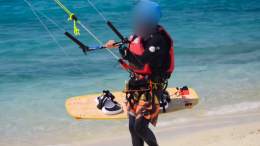}} \\[1pt]
Side view & \raisebox{-0.5\height}{\includegraphics[width=0.165\textwidth]{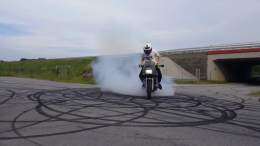}} & \raisebox{-0.5\height}{\includegraphics[width=0.165\textwidth]{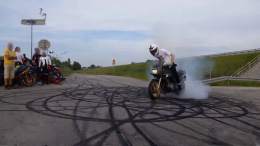}} & \raisebox{-0.5\height}{\includegraphics[width=0.165\textwidth]{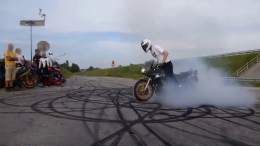}} & \raisebox{-0.5\height}{\includegraphics[width=0.165\textwidth]{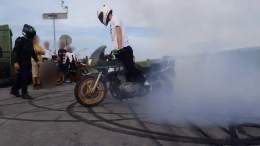}} & \raisebox{-0.5\height}{\includegraphics[width=0.165\textwidth]{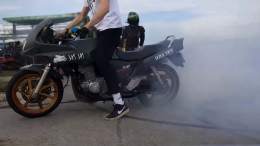}} \\[1pt]
Top-down view & \raisebox{-0.5\height}{\includegraphics[width=0.165\textwidth]{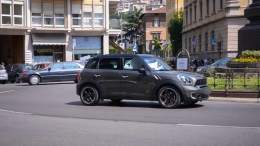}} & \raisebox{-0.5\height}{\includegraphics[width=0.165\textwidth]{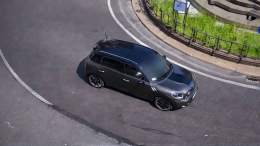}} & \raisebox{-0.5\height}{\includegraphics[width=0.165\textwidth]{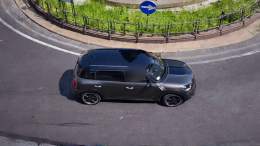}} & \raisebox{-0.5\height}{\includegraphics[width=0.165\textwidth]{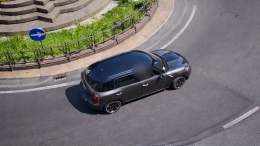}} & \raisebox{-0.5\height}{\includegraphics[width=0.165\textwidth]{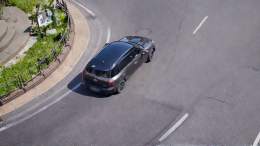}} \\[1pt]
Drone pull-back & \raisebox{-0.5\height}{\includegraphics[width=0.165\textwidth]{figures/supp/cine/31.jpg}} & \raisebox{-0.5\height}{\includegraphics[width=0.165\textwidth]{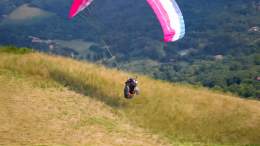}} & \raisebox{-0.5\height}{\includegraphics[width=0.165\textwidth]{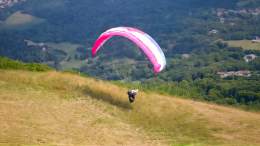}} & \raisebox{-0.5\height}{\includegraphics[width=0.165\textwidth]{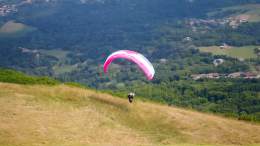}} & \raisebox{-0.5\height}{\includegraphics[width=0.165\textwidth]{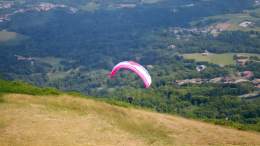}} \\[1pt]
Close-up & \raisebox{-0.5\height}{\includegraphics[width=0.165\textwidth]{figures/supp/cine/36.jpg}} & \raisebox{-0.5\height}{\includegraphics[width=0.165\textwidth]{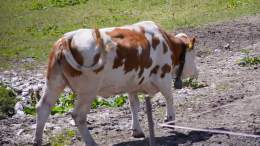}} & \raisebox{-0.5\height}{\includegraphics[width=0.165\textwidth]{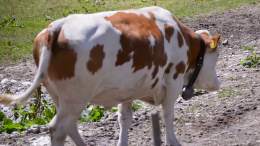}} & \raisebox{-0.5\height}{\includegraphics[width=0.165\textwidth]{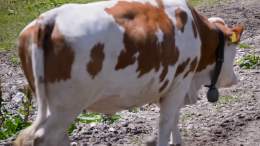}} & \raisebox{-0.5\height}{\includegraphics[width=0.165\textwidth]{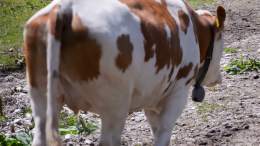}} \\[1pt]
Dolly-out & \raisebox{-0.5\height}{\includegraphics[width=0.165\textwidth]{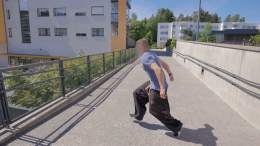}} & \raisebox{-0.5\height}{\includegraphics[width=0.165\textwidth]{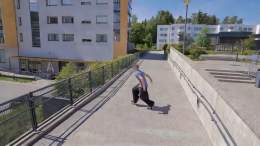}} & \raisebox{-0.5\height}{\includegraphics[width=0.165\textwidth]{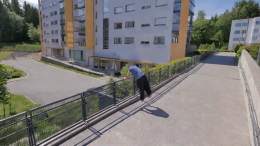}} & \raisebox{-0.5\height}{\includegraphics[width=0.165\textwidth]{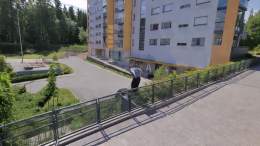}} & \raisebox{-0.5\height}{\includegraphics[width=0.165\textwidth]{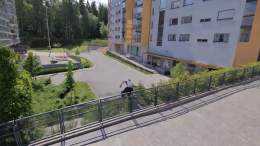}} \\[1pt]
Eraser + orbit & \raisebox{-0.5\height}{\includegraphics[width=0.165\textwidth]{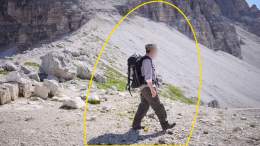}} & \raisebox{-0.5\height}{\includegraphics[width=0.165\textwidth]{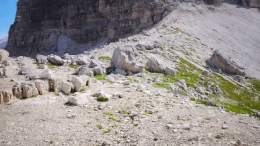}} & \raisebox{-0.5\height}{\includegraphics[width=0.165\textwidth]{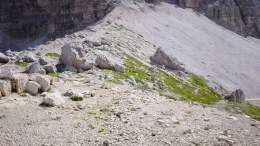}} & \raisebox{-0.5\height}{\includegraphics[width=0.165\textwidth]{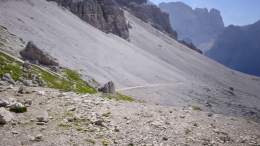}} & \raisebox{-0.5\height}{\includegraphics[width=0.165\textwidth]{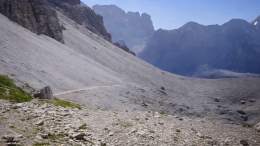}} \\
\end{tabular}
\caption{\textbf{Applications without retraining or fine-tuning} on DAVIS~\cite{ponttuset2017davis} videos (720p).
Spacetimer makes every row; only its inputs change.
Multi-angle edit: a wide, a front and a high camera at the same moment, then a slow-motion replay.
Split screen: the side and the high camera side by side.
The other rows show four frames of one generation each.
Last row: the video eraser with an orbit; the outline in the input marks the erased hiker and his shadow.
Faces and license plates are blurred.}
\label{fig:supp-cine}
\end{figure*}

\begin{figure*}[p]
\centering\footnotesize
\setlength{\tabcolsep}{1pt}\renewcommand{\arraystretch}{0.6}
\begin{tabular}{@{}cccc@{}}
Input (left view) & Disocclusions to fill & Spacetimer, right view & Anaglyph (red-cyan) \\
\includegraphics[width=0.244\textwidth]{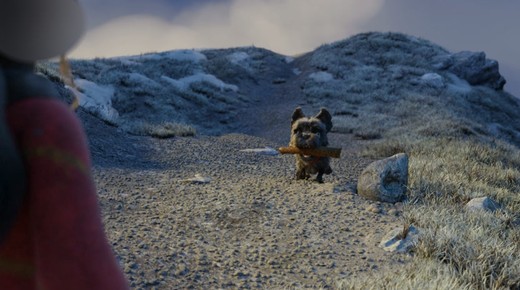} & \includegraphics[width=0.244\textwidth]{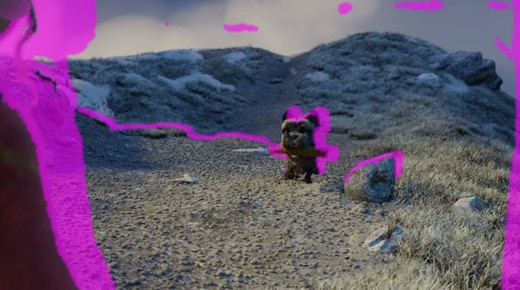} & \includegraphics[width=0.244\textwidth]{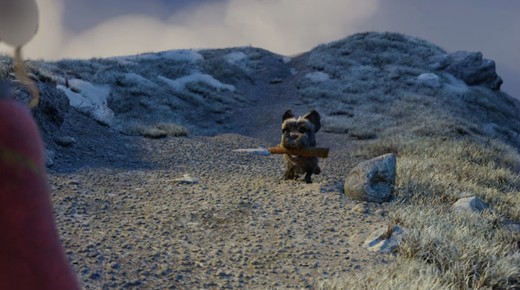} & \includegraphics[width=0.244\textwidth]{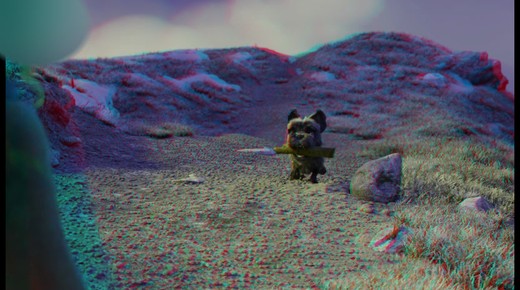} \\
\includegraphics[width=0.244\textwidth]{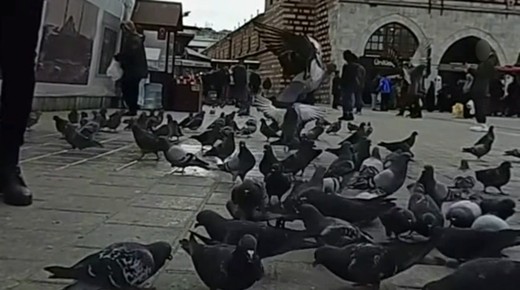} & \includegraphics[width=0.244\textwidth]{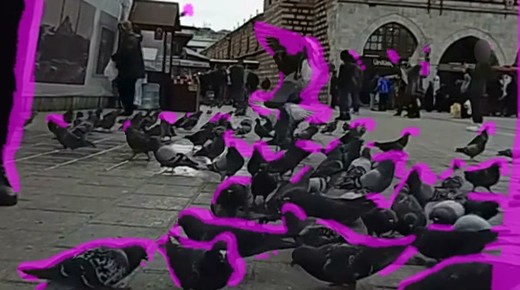} & \includegraphics[width=0.244\textwidth]{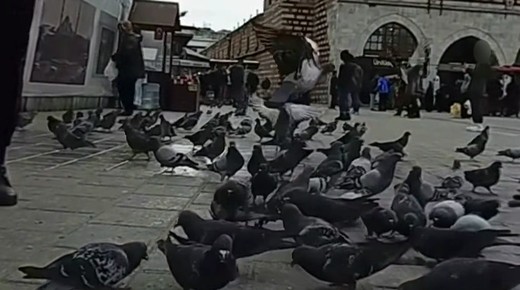} & \includegraphics[width=0.244\textwidth]{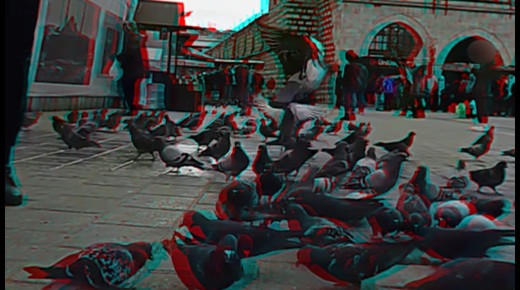} \\
\end{tabular}
\caption{\textbf{Stereo conversion with Spacetimer, without retraining or fine-tuning} (a middle output frame; faces blurred).
Spring~\cite{mehl2023spring} (first row) and Stereo4D~\cite{jin2025stereo4d} (second row): the input view warped into the other eye leaves disocclusions (magenta) that Spacetimer fills.
Spacetimer never sees the warped view: it receives token positions for a camera shifted by the stereo baseline.
These positions are continuous, so disparities below one token survive.
The scored right view keeps the warped pixels and uses Spacetimer's output in the disocclusions, blended over 4 pixels.
\maintab{tab:appsmain}{7} holds the numbers.}
\label{fig:supp-apps}
\end{figure*}

\begin{figure*}[p]
\centering\scriptsize
\setlength{\tabcolsep}{0pt}\renewcommand{\arraystretch}{0.5}
\begin{tabular}{@{}c@{\hspace{1pt}}c@{\hspace{1pt}}c@{\hspace{1pt}}c@{\hspace{1pt}}c@{}}
\includegraphics[width=0.1955\textwidth]{figures/supp/reveal/01.jpg} & \includegraphics[width=0.1955\textwidth]{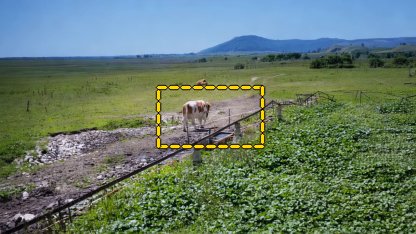} & \includegraphics[width=0.1955\textwidth]{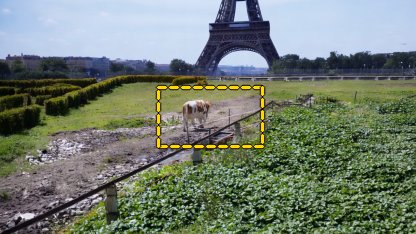} & \includegraphics[width=0.1955\textwidth]{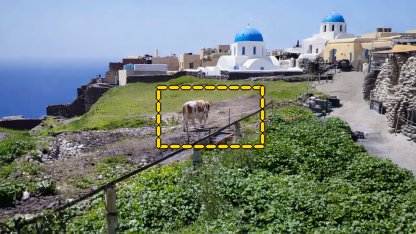} & \includegraphics[width=0.1955\textwidth]{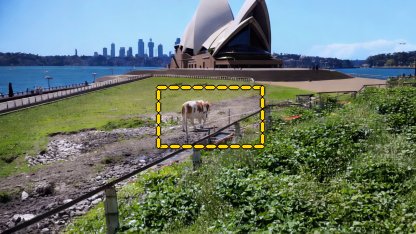} \\
input frame & original caption & Paris & Santorini & Sydney \\[3pt]
\includegraphics[width=0.1955\textwidth]{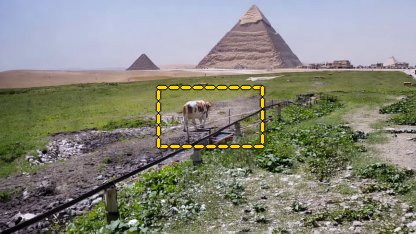} & \includegraphics[width=0.1955\textwidth]{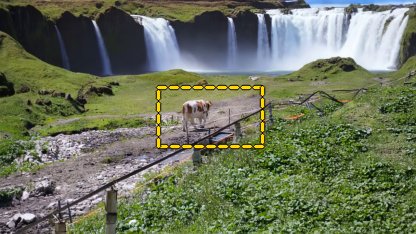} & \includegraphics[width=0.1955\textwidth]{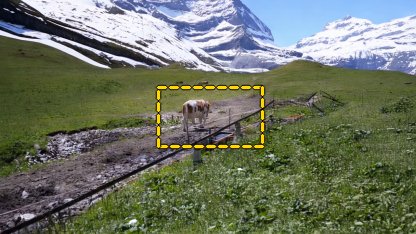} & \includegraphics[width=0.1955\textwidth]{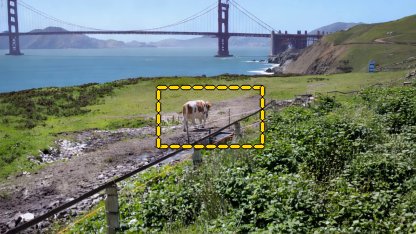} & \includegraphics[width=0.1955\textwidth]{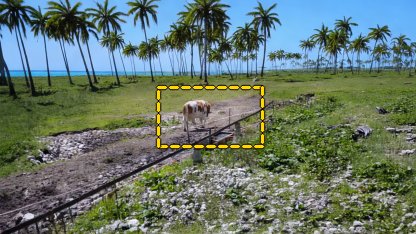} \\
Giza & Iceland & Swiss Alps & San Francisco & tropical island \\
\end{tabular}
\caption{\textbf{Prompt-steered reveals}: one 4$\times$ zoom-out request on a DAVIS~\cite{ponttuset2017davis} video, with the original caption (``A cow walks across a grassy field.'') and with captions that name a place, such as ``A cow walks in front of the Eiffel Tower in Paris.''
The dashed box marks the region that the input frame shows; outside it, the content is new.
Spacetimer runs without retraining or fine-tuning; only the caption changes.
Last output frame, 720p.}
\label{fig:supp-reveal}
\end{figure*}

\begin{figure*}[p]
\centering\scriptsize
\setlength{\tabcolsep}{0pt}\renewcommand{\arraystretch}{0.5}
\begin{tabular}{@{}c@{\hspace{1pt}}c@{\hspace{1pt}}c@{\hspace{1pt}}c@{\hspace{1pt}}c@{\hspace{1pt}}c@{}}
\includegraphics[width=0.1635\textwidth]{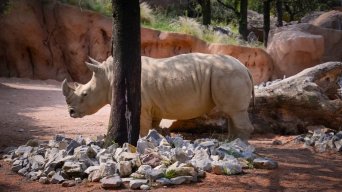} & \includegraphics[width=0.1635\textwidth]{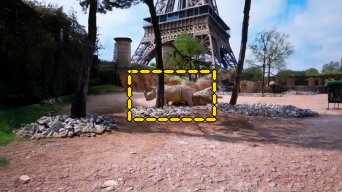} & \includegraphics[width=0.1635\textwidth]{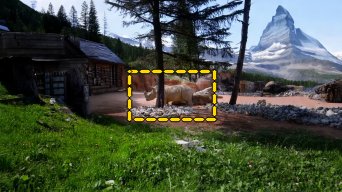} & \includegraphics[width=0.1635\textwidth]{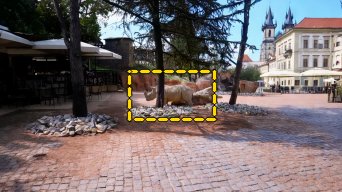} & \includegraphics[width=0.1635\textwidth]{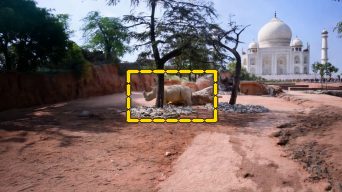} & \includegraphics[width=0.1635\textwidth]{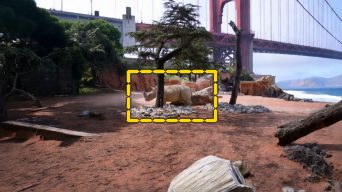} \\
input frame (rhino) & Paris & Zermatt & Prague & Taj Mahal & San Francisco \\[3pt]
\includegraphics[width=0.1635\textwidth]{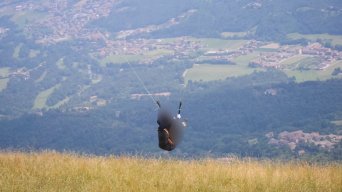} & \includegraphics[width=0.1635\textwidth]{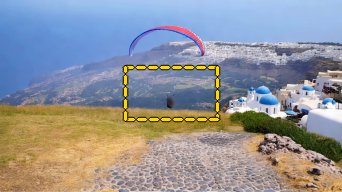} & \includegraphics[width=0.1635\textwidth]{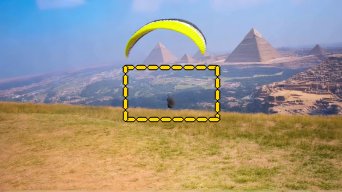} & \includegraphics[width=0.1635\textwidth]{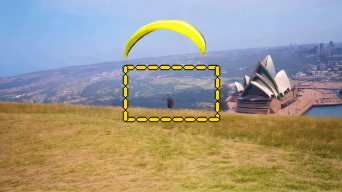} & \includegraphics[width=0.1635\textwidth]{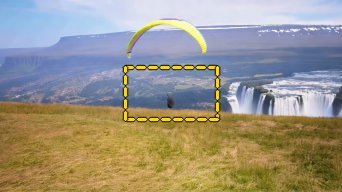} & \includegraphics[width=0.1635\textwidth]{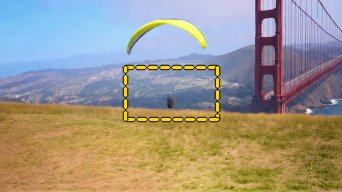} \\
input frame (paraglider) & Santorini & Giza & Sydney & Iceland & San Francisco \\[3pt]
\includegraphics[width=0.1635\textwidth]{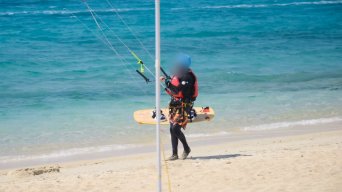} & \includegraphics[width=0.1635\textwidth]{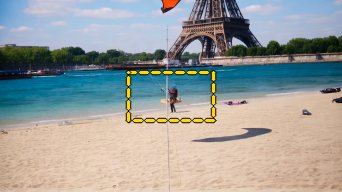} & \includegraphics[width=0.1635\textwidth]{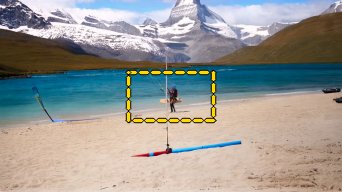} & \includegraphics[width=0.1635\textwidth]{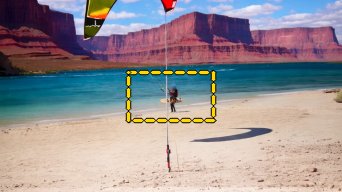} & \includegraphics[width=0.1635\textwidth]{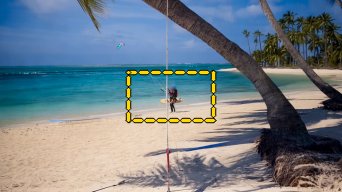} & \includegraphics[width=0.1635\textwidth]{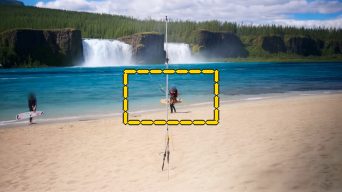} \\
input frame (kite flyer) & Paris & Zermatt & Grand Canyon & tropical island & Iceland \\
\end{tabular}
\caption{\textbf{More prompt-steered reveals}: one 4$\times$ zoom-out request per DAVIS~\cite{ponttuset2017davis} video, with captions that name a place.
The dashed box marks the region that the input frame shows.
As in \cref{fig:supp-reveal}, Spacetimer runs without retraining or fine-tuning.
720p; faces blurred.}
\label{fig:supp-teleport}
\end{figure*}

\begin{figure*}[p]
\centering\scriptsize
\setlength{\tabcolsep}{0pt}\renewcommand{\arraystretch}{0.5}
\begin{tabular}{@{}c@{\hspace{1pt}}c@{\hspace{1pt}}c@{\hspace{1pt}}c@{\hspace{1pt}}c@{}}
generated (held-out frame) & 3D rendering, same camera & 10° above the camera path & 20° above the camera path & 15° past the end of the arc \\[2pt]
\includegraphics[width=0.1955\textwidth]{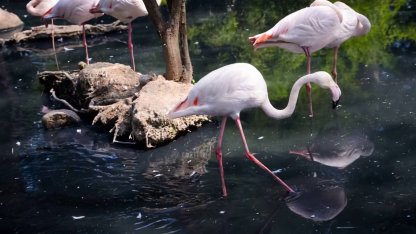} & \includegraphics[width=0.1955\textwidth]{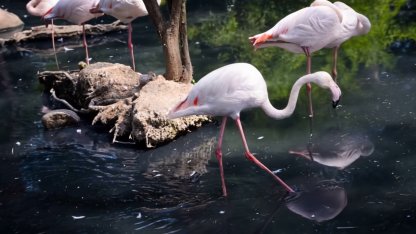} & \includegraphics[width=0.1955\textwidth]{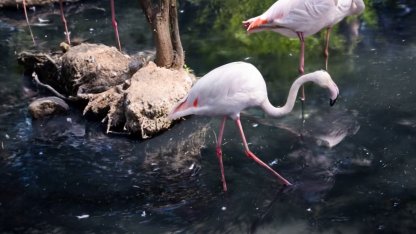} & \includegraphics[width=0.1955\textwidth]{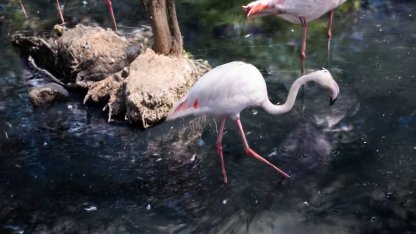} & \includegraphics[width=0.1955\textwidth]{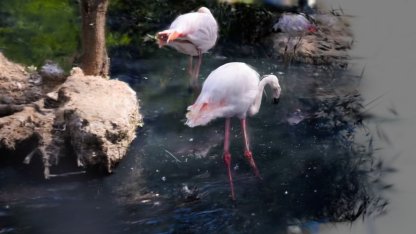} \\[1pt]
\includegraphics[width=0.1955\textwidth]{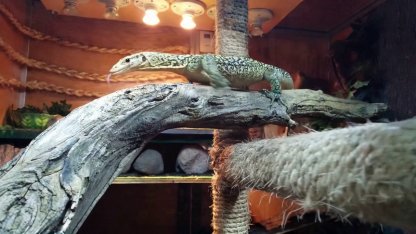} & \includegraphics[width=0.1955\textwidth]{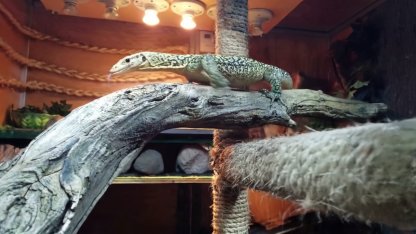} & \includegraphics[width=0.1955\textwidth]{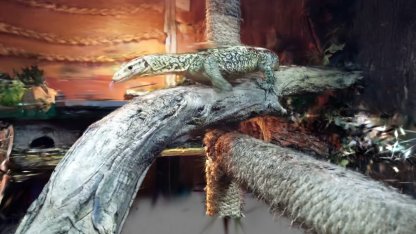} & \includegraphics[width=0.1955\textwidth]{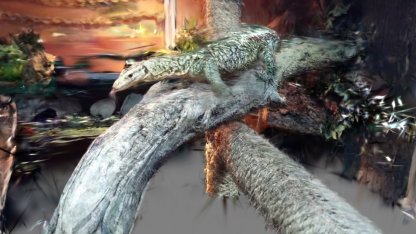} & \includegraphics[width=0.1955\textwidth]{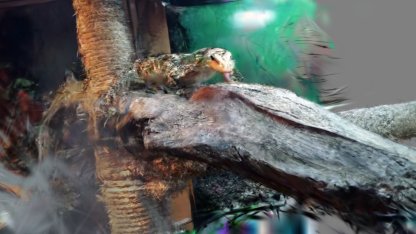} \\
\end{tabular}
\caption{\textbf{Renderings of the 3D fits} of \cref{tab:supp-3d} for the flamingo (top) and the monitor lizard (bottom), on the camera path and beyond it.
The two raised views, 10° and 20° above the path, look from the source camera's direction.
Gray: regions that no generated frame shows.}
\label{fig:supp-holo}
\end{figure*}

\begin{figure*}[t]
\centering\scriptsize
\setlength{\tabcolsep}{0pt}\renewcommand{\arraystretch}{0.5}
\begin{tabular}{@{}c@{\hspace{1pt}}c@{\hspace{1pt}}c@{}}
Reshoot-Anything$^{\diamond}$ & Holo4D$^{\diamond}$ & Spacetimer (ours) \\[2pt]
\raisebox{-0.5\height}{\includegraphics[width=0.25\textwidth]{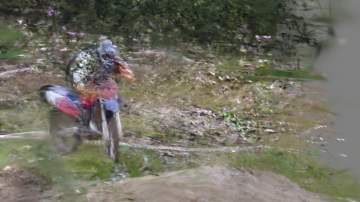}} & \raisebox{-0.5\height}{\includegraphics[width=0.25\textwidth]{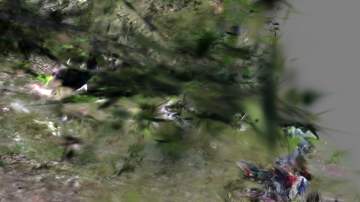}} & \raisebox{-0.5\height}{\includegraphics[width=0.25\textwidth]{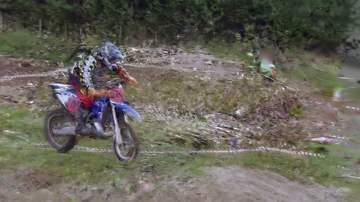}} \\
\end{tabular}
\caption{\textbf{Three methods' 3D fits seen from one new camera}: each method's own bullet-time generation for the motocross request of \cref{tab:supp-3d} is fitted in the same way and rendered 20° above the camera path, closer to the subject. Reshoot-Anything's fit doubles the rider and Holo4D's falls apart; Spacetimer's stays solid. A fit ghosts where a method's frames disagree with one static scene. Gray: regions that no generated frame shows. $^{\diamond}$: camera-only model given the frozen frame repeated.}
\label{fig:supp-holo-cmp}
\end{figure*}

\begin{figure*}[p]
\centering
\includegraphics[width=\textwidth]{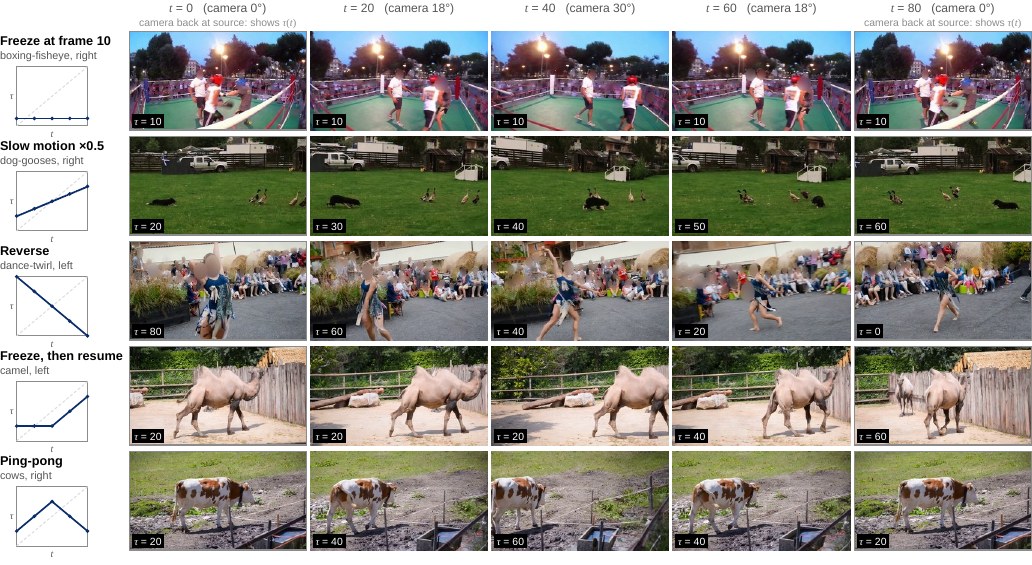}
\caption{\textbf{Time maps on DAVIS} with Spacetimer under the test cases' camera paths (a 30° orbit to the left or right and back); each frame is labeled with its source instant $\tau(t)$.}
\label{fig:supp-timemaps}
\end{figure*}

\begin{figure*}[p]
\centering
\includegraphics[width=\textwidth]{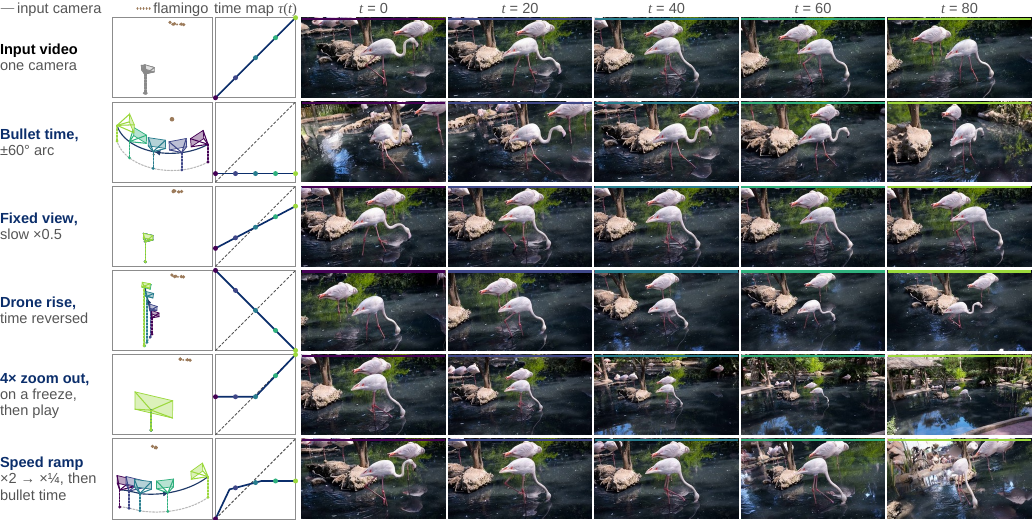}
\caption{\textbf{Five reshoots of one input video} (top row), each a single generation of Spacetimer with its camera path and time map, without retraining or fine-tuning.
Left: a top view of the input camera (gray), the subject's path (dotted) and the requested cameras, colored by output time like the bar above each frame; and the time map $\tau(t)$ (dashed: identity).}
\label{fig:gal-flamingo}
\end{figure*}

\begin{figure*}[p]
\centering
\includegraphics[width=\textwidth]{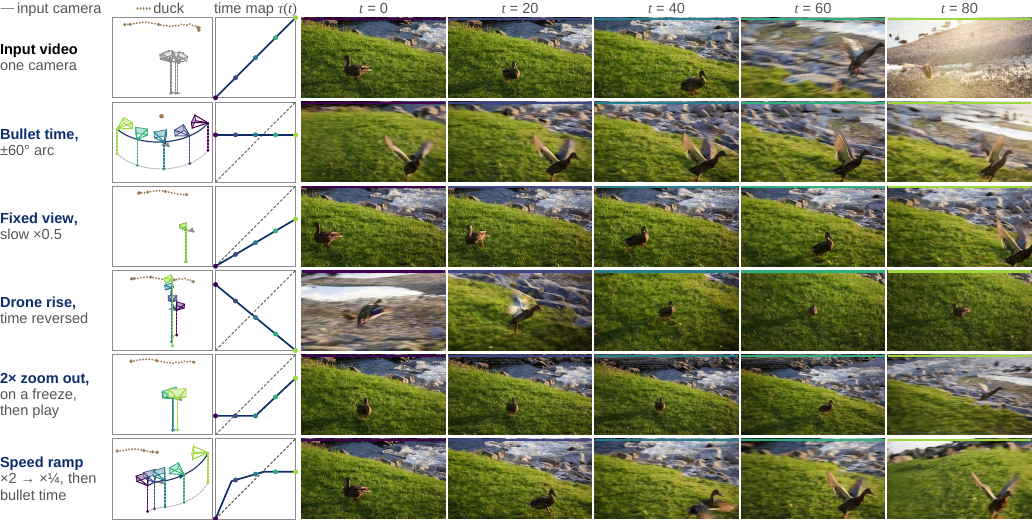}
\caption{\textbf{Five reshoots of a duck taking off}, as in \cref{fig:gal-flamingo}.}
\label{fig:gal-mallard}
\end{figure*}

\begin{figure*}[p]
\centering
\includegraphics[width=\textwidth]{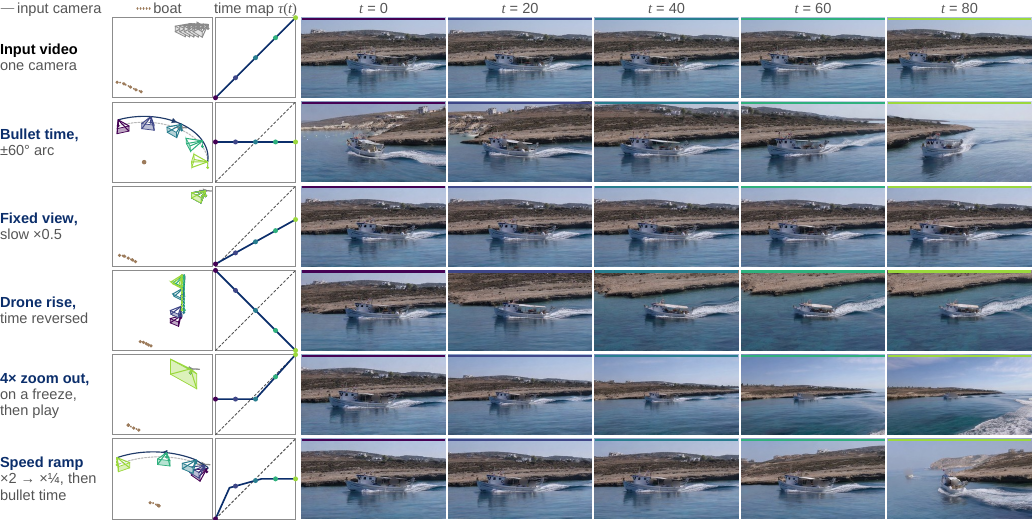}
\caption{\textbf{Five reshoots of a boat along a coast}, as in \cref{fig:gal-flamingo}.}
\label{fig:gal-boat}
\end{figure*}

\begin{figure*}[p]
\centering
\includegraphics[width=\textwidth]{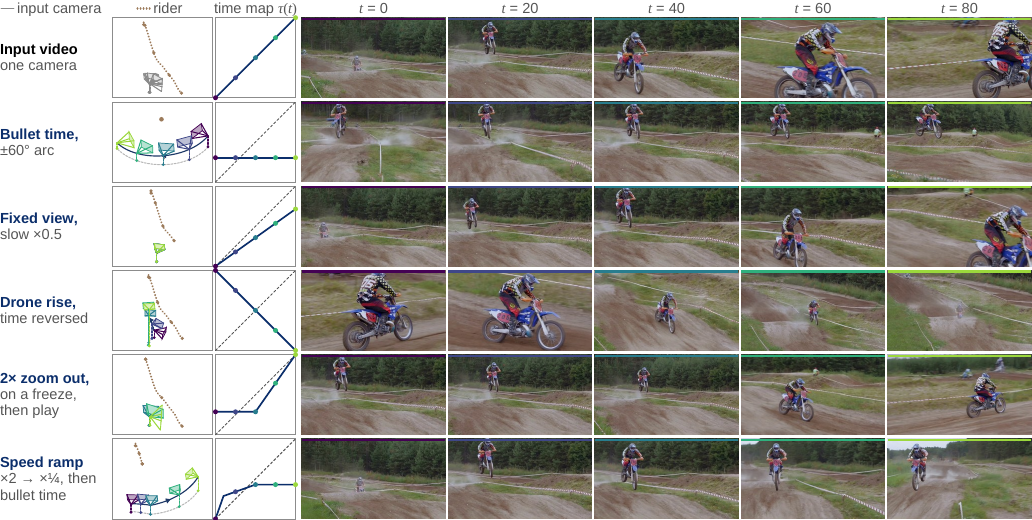}
\caption{\textbf{Five reshoots of a motocross rider}, as in \cref{fig:gal-flamingo}.}
\label{fig:gal-moto}
\end{figure*}

\begin{figure*}[p]
\centering\scriptsize
\setlength{\tabcolsep}{0.7pt}\renewcommand{\arraystretch}{0.4}
\begin{tabular}{@{}l@{\hspace{3pt}}ccccc@{}}
& $t=0$ & $t=20$ & $t=40$ & $t=60$ & $t=80$ \\[2pt]
\parbox[c]{0.098\textwidth}{\raggedright Vertical arc from below toward $+$85°, on a freeze} & \raisebox{-0.5\height}{\includegraphics[width=0.177\textwidth]{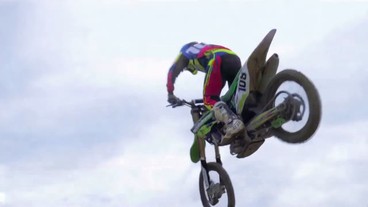}} & \raisebox{-0.5\height}{\includegraphics[width=0.177\textwidth]{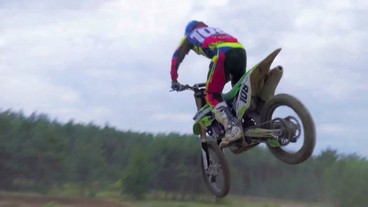}} & \raisebox{-0.5\height}{\includegraphics[width=0.177\textwidth]{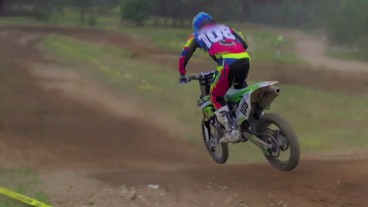}} & \raisebox{-0.5\height}{\includegraphics[width=0.177\textwidth]{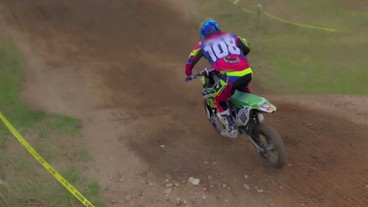}} & \raisebox{-0.5\height}{\includegraphics[width=0.177\textwidth]{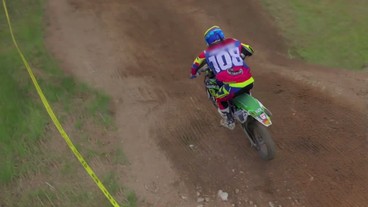}} \\
\parbox[c]{0.098\textwidth}{\raggedright Bullet time, $\pm$45° arc} & \raisebox{-0.5\height}{\includegraphics[width=0.177\textwidth]{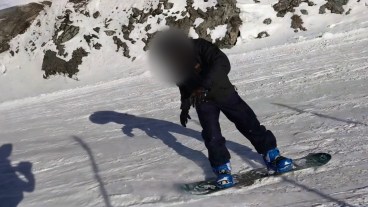}} & \raisebox{-0.5\height}{\includegraphics[width=0.177\textwidth]{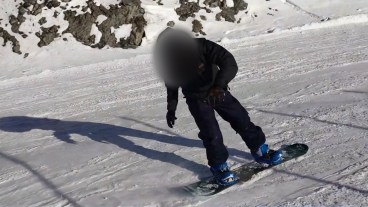}} & \raisebox{-0.5\height}{\includegraphics[width=0.177\textwidth]{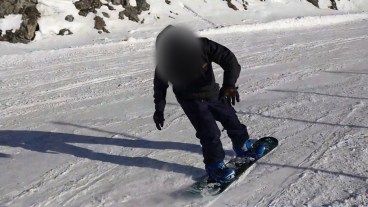}} & \raisebox{-0.5\height}{\includegraphics[width=0.177\textwidth]{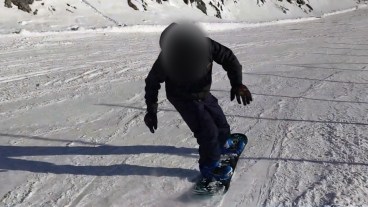}} & \raisebox{-0.5\height}{\includegraphics[width=0.177\textwidth]{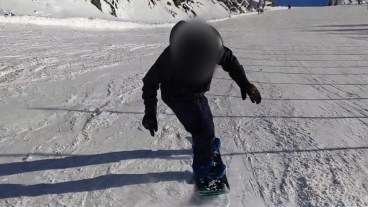}} \\
\parbox[c]{0.098\textwidth}{\raggedright Bullet time, $\pm$60° arc} & \raisebox{-0.5\height}{\includegraphics[width=0.177\textwidth]{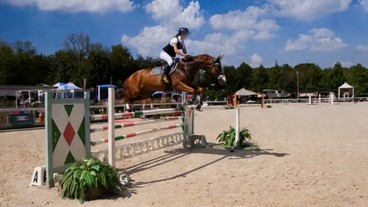}} & \raisebox{-0.5\height}{\includegraphics[width=0.177\textwidth]{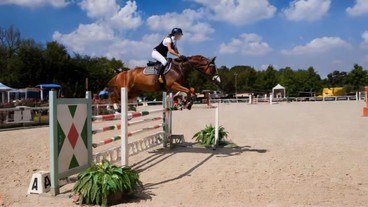}} & \raisebox{-0.5\height}{\includegraphics[width=0.177\textwidth]{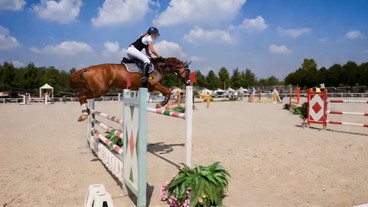}} & \raisebox{-0.5\height}{\includegraphics[width=0.177\textwidth]{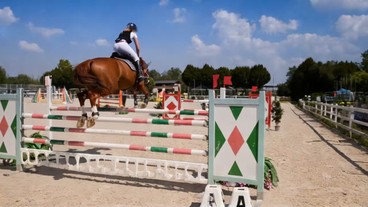}} & \raisebox{-0.5\height}{\includegraphics[width=0.177\textwidth]{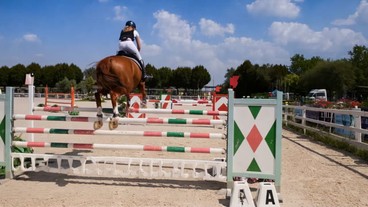}} \\
\parbox[c]{0.098\textwidth}{\raggedright Bullet time, $\pm$60° arc} & \raisebox{-0.5\height}{\includegraphics[width=0.177\textwidth]{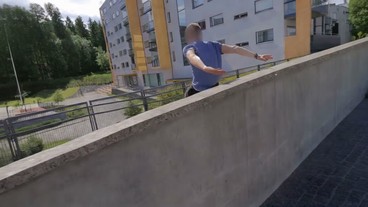}} & \raisebox{-0.5\height}{\includegraphics[width=0.177\textwidth]{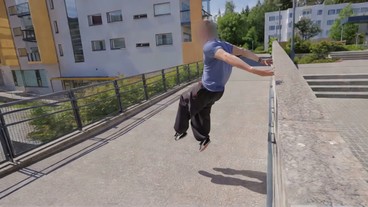}} & \raisebox{-0.5\height}{\includegraphics[width=0.177\textwidth]{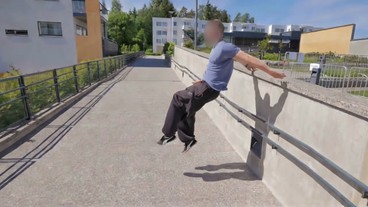}} & \raisebox{-0.5\height}{\includegraphics[width=0.177\textwidth]{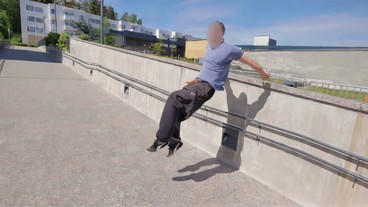}} & \raisebox{-0.5\height}{\includegraphics[width=0.177\textwidth]{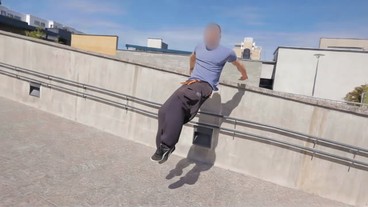}} \\
\parbox[c]{0.098\textwidth}{\raggedright Speed ramp $\times$2 to $\times$\textonequarter, then a 60° orbit on a freeze} & \raisebox{-0.5\height}{\includegraphics[width=0.177\textwidth]{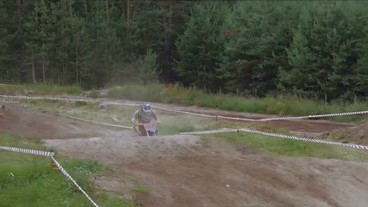}} & \raisebox{-0.5\height}{\includegraphics[width=0.177\textwidth]{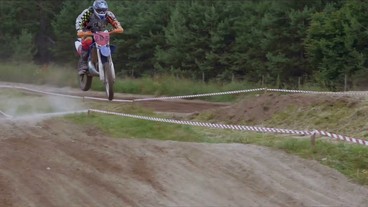}} & \raisebox{-0.5\height}{\includegraphics[width=0.177\textwidth]{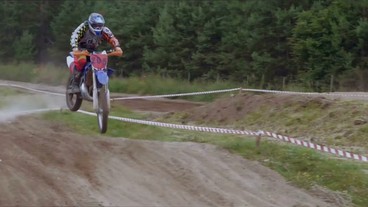}} & \raisebox{-0.5\height}{\includegraphics[width=0.177\textwidth]{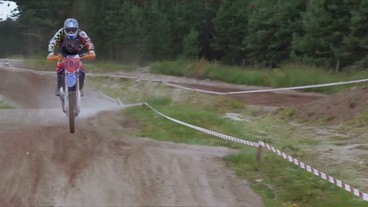}} & \raisebox{-0.5\height}{\includegraphics[width=0.177\textwidth]{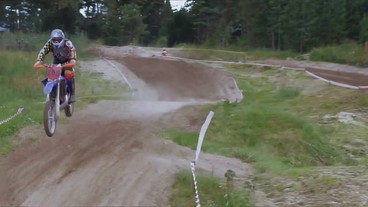}} \\
\parbox[c]{0.098\textwidth}{\raggedright Slow motion, then a freeze while the camera cranes overhead} & \raisebox{-0.5\height}{\includegraphics[width=0.177\textwidth]{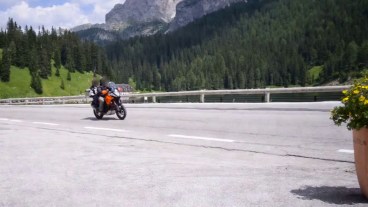}} & \raisebox{-0.5\height}{\includegraphics[width=0.177\textwidth]{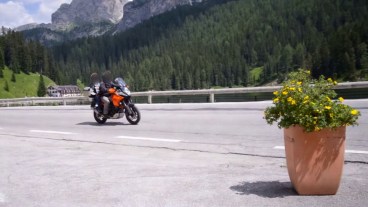}} & \raisebox{-0.5\height}{\includegraphics[width=0.177\textwidth]{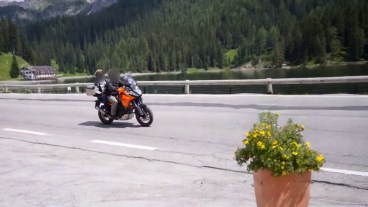}} & \raisebox{-0.5\height}{\includegraphics[width=0.177\textwidth]{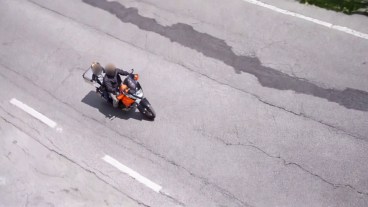}} & \raisebox{-0.5\height}{\includegraphics[width=0.177\textwidth]{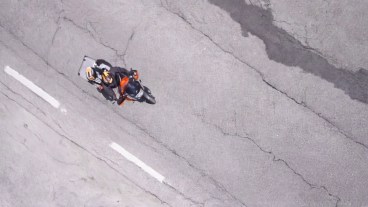}} \\
\parbox[c]{0.098\textwidth}{\raggedright Dolly zoom $\times$3.6 on a freeze, then play} & \raisebox{-0.5\height}{\includegraphics[width=0.177\textwidth]{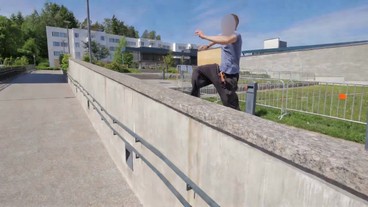}} & \raisebox{-0.5\height}{\includegraphics[width=0.177\textwidth]{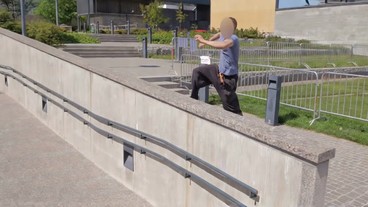}} & \raisebox{-0.5\height}{\includegraphics[width=0.177\textwidth]{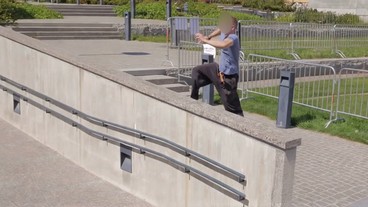}} & \raisebox{-0.5\height}{\includegraphics[width=0.177\textwidth]{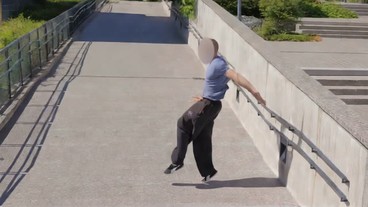}} & \raisebox{-0.5\height}{\includegraphics[width=0.177\textwidth]{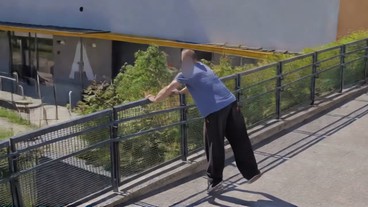}} \\
\parbox[c]{0.098\textwidth}{\raggedright Camera rise on a freeze} & \raisebox{-0.5\height}{\includegraphics[width=0.177\textwidth]{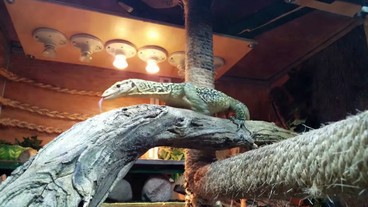}} & \raisebox{-0.5\height}{\includegraphics[width=0.177\textwidth]{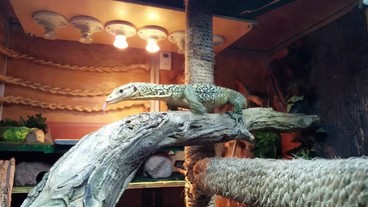}} & \raisebox{-0.5\height}{\includegraphics[width=0.177\textwidth]{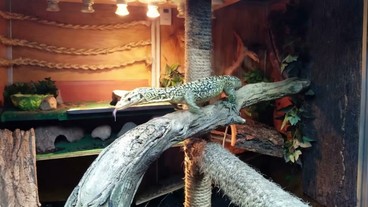}} & \raisebox{-0.5\height}{\includegraphics[width=0.177\textwidth]{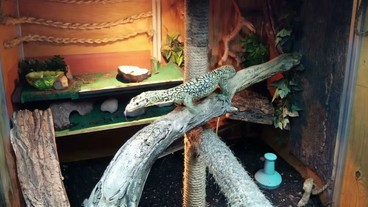}} & \raisebox{-0.5\height}{\includegraphics[width=0.177\textwidth]{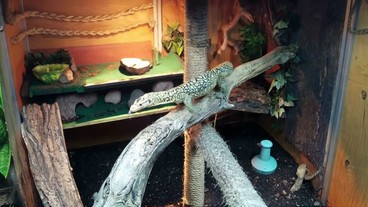}} \\
\parbox[c]{0.098\textwidth}{\raggedright 4$\times$ zoom-out over the clip; on a freeze, then play} & \raisebox{-0.5\height}{\includegraphics[width=0.177\textwidth]{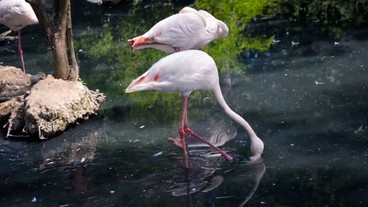}} & \raisebox{-0.5\height}{\includegraphics[width=0.177\textwidth]{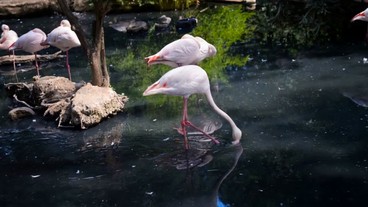}} & \raisebox{-0.5\height}{\includegraphics[width=0.177\textwidth]{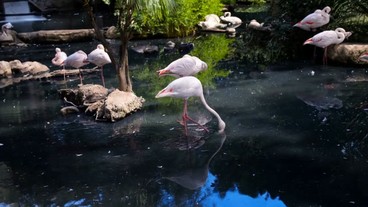}} & \raisebox{-0.5\height}{\includegraphics[width=0.177\textwidth]{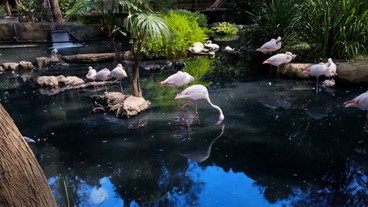}} & \raisebox{-0.5\height}{\includegraphics[width=0.177\textwidth]{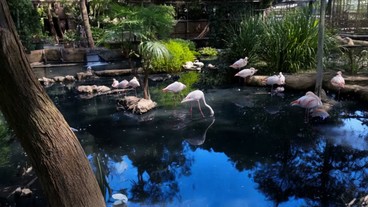}} \\
\parbox[c]{0.098\textwidth}{\raggedright Ping-pong in time while the camera orbits} & \raisebox{-0.5\height}{\includegraphics[width=0.177\textwidth]{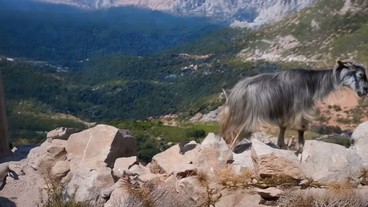}} & \raisebox{-0.5\height}{\includegraphics[width=0.177\textwidth]{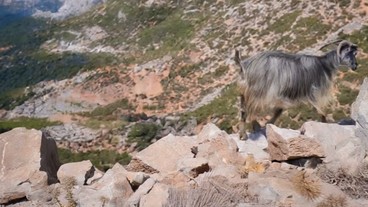}} & \raisebox{-0.5\height}{\includegraphics[width=0.177\textwidth]{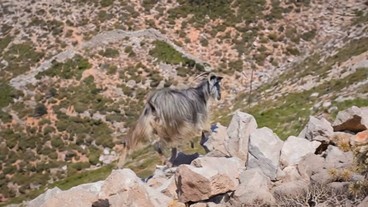}} & \raisebox{-0.5\height}{\includegraphics[width=0.177\textwidth]{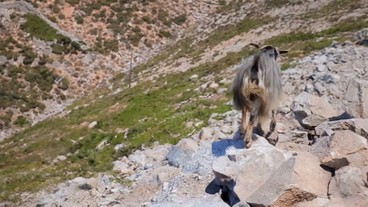}} & \raisebox{-0.5\height}{\includegraphics[width=0.177\textwidth]{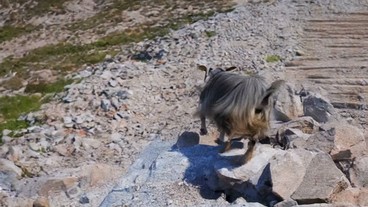}} \\
\parbox[c]{0.098\textwidth}{\raggedright Freeze, then resume, while the camera orbits} & \raisebox{-0.5\height}{\includegraphics[width=0.177\textwidth]{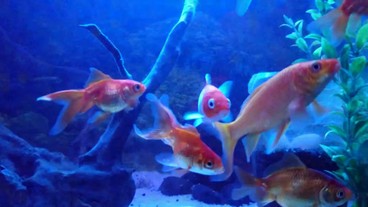}} & \raisebox{-0.5\height}{\includegraphics[width=0.177\textwidth]{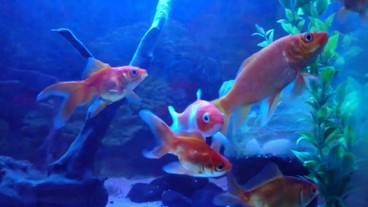}} & \raisebox{-0.5\height}{\includegraphics[width=0.177\textwidth]{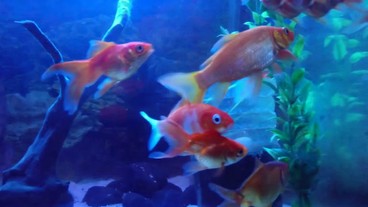}} & \raisebox{-0.5\height}{\includegraphics[width=0.177\textwidth]{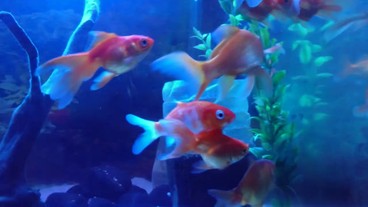}} & \raisebox{-0.5\height}{\includegraphics[width=0.177\textwidth]{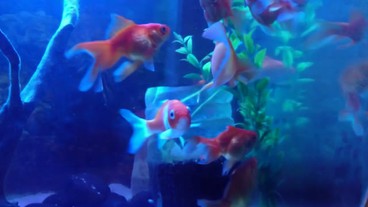}} \\
\end{tabular}
\normalsize
\caption{\textbf{Frames of more clips}: Spacetimer generates them at 720p without retraining or fine-tuning, one generation per clip (columns: output frame $t$ of 81).
Row labels give the requested camera path and time map; in bullet time, the camera sweeps through the labeled arc while time stands still.
Dolly zoom $\times$3.6: the camera pulls back to 3.6 times the subject distance while the focal length grows by the same factor.}
\label{fig:supp-hero}
\end{figure*}

\end{document}